\documentclass[english, 10pt]{article}
\usepackage{arxiv}

\usepackage[utf8]{inputenc} 
\usepackage[T1]{fontenc} 
\usepackage[numbers]{natbib} 
\usepackage[english]{babel} 

\usepackage{amssymb, amsmath, amsfonts, mathrsfs, latexsym, newlfont}
 
\usepackage{marvosym}

\usepackage{hyperref}
\usepackage{cleveref}
\usepackage{float} 
\usepackage{wrapfig} 
\usepackage{subcaption} 
\usepackage[dvipsnames]{xcolor} 
\usepackage{graphicx} 
\usepackage[all]{xy} 
\usepackage{algorithm}
\usepackage{algpseudocode}
\usepackage{pdflscape} 
\usepackage{pdfpages} 
\usepackage{needspace} 
\usepackage{array} 
\usepackage{booktabs} 
\usepackage{arydshln} 
\usepackage{longtable}
\usepackage{multirow} 
\usepackage{soul} 

\usepackage{authblk}

\AddToHook{cmd/appendix/before}{
    \crefalias{section}{appendix}
    \crefalias{subsection}{subappendix}
}

\hypersetup{
    colorlinks=true,
    linkcolor={blue!60!black},
    citecolor={blue!60!black},
    urlcolor={blue!60!black},
    pdftitle={COM-IA}
}	

\usepackage{enumerate}
\usepackage{etaremune}
\usepackage[shortlabels]{enumitem}
	\setlist[itemize]{itemsep=0.1cm, topsep=0.2cm, label=\textbullet}
	\setlist[enumerate]{itemsep=0.1cm, topsep=0.2cm, label=\arabic*., leftmargin=*, align=right}

\usepackage{amsthm} 
	\numberwithin{equation}{section} 
	\theoremstyle{plain}
		\newtheorem{theo}{Theorem}[section]

		\newtheorem{rmk}[theo]{Remark}
			\crefname{rmk}{remark}{remarks}
			\Crefname{rmk}{Remark}{Remarks}
		\newtheorem{note}[theo]{Note}

\newcommand{\paren}[1]{\left( #1 \right)}

\newcommand{\acc}[1]{\left\{ #1 \right\}}
\newcommand{\argmin}{\mathrm{Argmin}}
\newcommand{\abs}[1]{\left\lvert #1 \right\rvert} 

\title{Image segmentation under weak supervision with DNNs: \\New Augmentation Strategy for \\ Analyzing digitized Historical Documents}
\renewcommand{\shorttitle}{Image segmentation under weak supervision with DNNs}
\date{}

\usepackage{authblk}

\newbox{\orcid}\sbox{\orcid}{\includegraphics[scale=0.06]{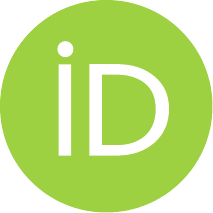}} 
\author[1,2]{\href{https://orcid.org/0000-0002-1463-5088}{\usebox{\orcid}\hspace{1mm}Rubén Martos}}
\author[1]{\href{https://orcid.org/0000-0002-9545-590X}{\usebox{\orcid}\hspace{1mm}Alain Celisse}}
\author[2]{\href{https://orcid.org/0000-0002-6706-1102}{\usebox{\orcid}\hspace{1mm}Stéphane Lamassé}}

\affil[1]{Université Paris 1 Panthéon-Sorbonne, CNRS, UR 4543, SAMM, Paris, France}
\affil[2]{Université Paris 1 Panthéon-Sorbonne, CNRS, UMR 8589, LaMOP, Paris, France}

\begin{document}

\maketitle

\begin{abstract}
This paper introduces an Informed Data Augmentation (IDA) framework for training deep neural networks under severe annotation constraints in the context of Statistical Codicology. Based on a YOLO instance segmentation architecture, the proposed methodology combines a modular library of object-aware transformations with a progressive three-phase data augmentation strategy, incorporating exhaustive augmentation, importance sampling, and entropy-driven diversification to address both data scarcity and class imbalance. A custom early-stopping criterion is further introduced to account for the specific requirements of the segmentation task. Experimental analyses investigate training dynamics, the contribution of the successive augmentation phases, and the resulting segmentation performance. Finally, the trained model is applied to a collection of twelve medieval Castilian legal manuscripts to extract quantitative descriptors of document layout, supporting systematic and comparative codicological analysis.
\end{abstract}


\newpage
\tableofcontents


\section{Introduction}

\paragraph{Image segmentation and Deep Neural Network}

The present work addresses the image segmentation problem \cite{lei2022image}. This challenging task has 
become a classical problem in computer vision.
It consists in dividing a digital image into different parts, some of them corresponding to objects of interest that require further analysis. 
It is out of the scope of the present paper to review all existing image segmentation strategies and we refer interested readers to \cite{al2024image} which reviews most of them.

Among image segmentation strategies, the main focus here is given to the "You Only Look Once" (YOLO) algorithm that relies on a Deep Neural Network (DNN)-based architecture introduced by \citep{YOLO_OriginalPaper}. 
As other DNN-based strategies, YOLO aims at learning the between-objects changes from a large number of labeled examples. In this respect it strongly contrasts with former image segmentation state-of-the-art strategies rather modeling  the types of changes used for distinguishing objects from one another.

Although alternative DNN-based architectures such as the Convolution Neural Networks (CNNs) have been introduced in the literature (see the famous U-Net example \cite{benchari2026u} which reaches state-of-the-art performance for biomedical images), it turns out that 
YOLO now outperforms numerous competitors in several domains such as medecine \cite{marchal2026comparing} or remote sensing imagery \cite{raza2026chronological} to name but a few. Another motivation for using YOLO owes to its computational efficiency, which is a strong asset for object detection with autonomous vehicles \cite{omodaratan2026advances} for instance.
We refer interested readers to \cite{raza2026chronological} for reviewing variants of YOLO recently developed to tackle segmentation tasks in various contexts.

\paragraph{Codicology perspective on digitized manuscripts}

The main concern of the present work is the extraction of specific features from digitized documents with a Statistical Codicology perspective \cite{maniaci2021trends}.
One goal of Statistical Codicology is to learn the documents layouts as a means to uncover meaningful trends related to historical periods. This departs from the Handwritten Character Recognition (HTR) purpose \cite{garrido2025handwritten} where only the text is to be extracted for further analysis.
To the best of our knowledge, the usual codicology practice suffers two limitations. Either scientists provide a precise (quantitative) layout description (which requires a lot of human resources) but for a limited number of documents, or they mainly report global descriptors of the documents (for instance, the paper thickness, the number of holes, the watermarks occurrences) for a large number of them.
The present work strongly differs from the usual codicology practice in two respects: Firstly, the present purpose is to detect, label, and segment several classes of refined objects (descriptors) on each document. Secondly, this systematic enumeration of the refined descriptors has to be made for a huge amount of documents compared to what has been made until now.

\paragraph{Very weak supervision, imbalance, and massive data}

One first specificity of the present data results from the high cost required for labeling documents: A high-level historical expertise is necessary for labeling and precisely localizing objects of interest. This difficulty is amplified by the large number of refined objects we consider here. Therefore assuming a sufficient number of annotated documents for training DNN architectures seems unrealistic, which results in a very weak supervised setting. 
A second specificity one needs to overcome is the strong imbalance between the classes of objects we try to segment. On each digitized document, there could be one dozen pilcrows whereas only a few watersheds can be observed.
All of this makes it necessary to re-balance classes of relevant objects from one another by means of a new specific data augmentation process which remains applicable in the codicology perspective under very weak supervision.

\paragraph{Data augmentation and self-supervised learning}

Although it remains a widely open question in the codicology context, training DNNs under weak supervision is not a new problem in its own. 
For instance, the self-supervised learning \cite{zhang2025survey} strategies have been designed to overcome the lack of labeled data by alleviating underlying structures across the data in the input space. Among them contrastive learning \cite{hu2024comprehensive} distinguishes between positive and negative examples of an observation from a similarity measure on the input space. This idea has been exploited for instance in the money laundering context by \cite{guavsneau2025representation}.
In computer vision \cite{le2020contrastive}, positive examples are created for each observation from a set of random transformations applied to already labeled images.

The weak supervision problem is overcome by means of a data augmentation strategy, which exploits the specific structure of the digitized documents (layout).
Similarly, the present work borrows ideas from the contrastive self-supervised learning strategies by defining a set of random transformations applied to each annotated digitized document. This set of admissible transformations has to be specific of the ancient documents layout.

\paragraph{Contributions and Overview.}

The main contribution of this work is an informed data augmentation (IDA) framework designed to address the severe annotation constraints encountered in the codicological analysis of digitized manuscripts. The framework combines three complementary components: (i) a modular library of object-aware transformations that preserve and update instance annotations while introducing domain-specific visual variability; (ii) a progressive dataset construction strategy based on importance sampling and entropy-driven diversification, aiming at balancing and enriching the generated training data; and (iii) a custom early-stopping criterion adapted to segmentation performance and the specific requirements of the task. The proposed methodology is evaluated on a collection of medieval legal manuscripts, demonstrating its potential to improve segmentation performance from a very limited set of manually annotated documents.

The remainder of the paper is organized as follows. Section~\ref{sec_ProblemSetting} introduces the problem setting, including the statistical framework, a codicological perspective on the task, and the research context. Section~\ref{sec_AugStrategy} presents the proposed IDA strategy, describing the transformation families and the three successive augmentation phases. Section~\ref{sec_TrainingMethodo} details the training methodology, including the class-balanced partitioning procedure, the training configuration, and the monitoring and early-stopping mechanisms. Section~\ref{sec_ExpStudy} presents the experimental study, from the construction of the initial annotated dataset and the analysis of training dynamics to the assessment of model performance and the comparison between augmentation phases. Section~\ref{sec_Application} illustrates the application of the trained model to a collection of medieval legal manuscripts. Finally, Section~\ref{sec_Conclusion} concludes the paper and discusses perspectives for future work.

\section{Problem Setting}\label{sec_ProblemSetting}

The methodology developed in this work addresses computer-vision problems arising, for instance, in the analysis of digitized historical documents, where a large collection of images is available but only a small subset can be manually annotated (weak supervision). The underlying challenge is therefore not merely to train a visual recognition model, but to construct a sufficiently informative training resource from a severely limited amount of supervised data. 
Although the methodology is formulated at a general level, its development and evaluation are grounded in the analysis of medieval manuscripts, where the annotating process requires substantial domain-specific expertise. In particular, producing manual annotations is both expensive and highly time-consuming.

The problem is considered from a purely visual and geometric perspective. The objective is to detect (recognize), identify (label), and spatially localise (segment) relevant visual objects (called objects) within document images. 
The methodology does not rely on Optical Character Recognition (OCR) or Handwritten Text Recognition (HTR), nor does it attempt to recover the textual content of the detected regions. Semantic interpretation of the text is therefore deliberately kept aside from the geometric detection problem.

\subsection{Statistical framework}
\label{sec.Statistical.framework}

\paragraph{Describing the data structure}
Let $\mathcal{X}_{\mathrm{train}}$ denote a collection of digitized documents (images) available for constructing a training dataset, and let $\mathcal{X}_{\mathrm{target}}$ denote a separate collection of target images to which the resulting model is intended to be applied. The two collections are assumed to be disjoint, $\mathcal{X}_{\mathrm{train}}\cap\mathcal{X}_{\mathrm{target}}=\varnothing$. 
The training collection $\mathcal{X}_{\mathrm{train}}$ is ideally representative of the target collection in terms of the diversity of visual configurations and the types of objects to be segmented.
In probabilistic terms, the two collections should be considered as being drawn from the same underlying (unknown) probability distribution $P$.
Nevertheless one main difference between the \emph{train} and \emph{target} collections is that the train collection images have been annotated by experts.
By contrast the target collection $\mathcal{X}_{\mathrm{target}}$ contains a large number of images (compared to $\mathcal{X}_{\mathrm{train}}$) belonging to a historical corpus exhibiting a wide variety of page layouts, writing systems, graphic elements, and other visual configurations. But none of these images have been annotated. 

Let $\mathcal{C}= \{C_1,\ldots,C_K\}$ denote the set of $K$ labels corresponding to $K$ classes of objects to be detected. 
For a given image, two different situations can arise: There can be a unique class and potentially several instances (objects) from this class. 
There can be several classes with (at least) one object for each class\footnote{The problem can thus be viewed as a \emph{multi-class} instance-detection (or instance-segmentation) problem \cite{tsoumakas2007multi} rather than as a single-label classification problem.}.
In the codicological setting considered in this work, these classes include, for example, \texttt{main\_text}, \texttt{marginal\_annotation}, \texttt{rubric}, and \texttt{pilcrow}, as illustrated in Figure~\ref{fig_codicological_observation}.

Let $\mathcal{X}_{\mathrm{train}}=\{I_1,\ldots,I_{N_{\mathrm{train}}}\}$ denote the set of $N_{\mathrm{train}}$ images.
In an ideal fully supervised setting, every image in $\mathcal{X}_{\mathrm{train}}$ would be associated with its corresponding ground-truth annotation. In historical-document analysis, however, obtaining such a fully annotated dataset is generally impractical, and only a small subset of the available training material can realistically be annotated manually.
Therefore let $\mathcal{I}_0\subset \{1,\ldots, N_{\mathrm{train}}\}$ denote a subset of $n:=|\mathcal{I}_0|$ training observations that have been manually annotated (which justifies $n\ll N_{\mathrm{train}}$).
For each image $I_i$ in this set ($i\in \mathcal{I}_0$), let $\mathcal{A}_i = \left\{(R_{ij},c_{ij})\right\}_{j=1}^{m_i}$ denote its ground-truth annotations, where $m_i$ is the total number of annotated instances within image $I_i$, $R_{ij}$ stands for the spatial region occupied by the $j$-th object\footnote{Depending on the requirements of the application, the region $R_{ij}$ can be represented by a bounding box or by a polygonal region. The formulation therefore encompasses both object-detection and instance-segmentation settings.}, and $c_{ij}\in\mathcal{C}$ is its class label.

Let us further introduce the set of annotated images and their corresponding annotations 
\begin{align}\label{eq.labeled.dataset.training}
    \mathcal{S}_0 := \left\{(I_i,\mathcal{A}_i)\right\}_{i\in\mathcal{I}_0},
\end{align}
The set $\mathcal{S}_0$ constitutes the initial fully supervised dataset of cardinality $n\ll N_{\mathrm{train}}$. 
From $\mathcal{S}_0$ an augmentation dataset is subsequently constructed following an augmentation scheme detailed along Section~\ref{sec_AugStrategy}. This augmentation dataset serves as a training dataset $\mathcal{S}$ with $|\mathcal{S}|=N_{\mathrm{train}}$.\footnote{In particular, only $n$ images from the original training collection $\mathcal{X}_{\mathrm{train}}$ are manually annotated; the remaining training samples in $\mathcal{S}$ are generated from this initial supervised information through the proposed data-construction strategy. Hence $\mathcal{S}\neq\mathcal{X}_{\mathrm{train}}$.}

\paragraph{Learning problem}

The learning problem consists in choosing a predictor $\hat f = f_{\hat \theta}$ in a model $\mathcal{F} = \{ f_\theta \mid \theta \in \Theta\}$, where $\mathcal{F}$ denotes the set of candidate predictors parametrized by $\theta \in\Theta \subset \mathbb{R}^d$, the set of learnable parameters of the model, that is the weights adjusted along the training to minimize the prediction loss (see \Cref{sec_EarlyStopping} for further details). 
Let us notice that such a predictor, for every $\theta\in \Theta$, satisfies 
\begin{eqnarray*}
    f_\theta:  \quad & \mathcal{X}_{\mathrm{target}}  \longrightarrow &  \bigcup_{m\geq 0} \paren{\mathcal{R}^m \times \mathcal{C}^m} ,\\
      \quad & I \qquad \mapsto & f_\theta(I) = \mathcal{A}_I^\theta = \paren{R^\theta(I),c^\theta(I)},
\end{eqnarray*}
where $c^\theta(I) \in\mathcal{C}^{m^\theta(I)}$ is a vector of class labels with $m^\theta(I) \in\mathbb{N}$ coordinates, and $R^\theta(I)$ denotes the corresponding set of $m^\theta(I)$ segmented regions.
In the above expression, $\mathcal{A}^\theta_I$ denotes the set of predicted annotations for image $I$, while $\mathcal{R}$ stands for the set of possible bounding regions within the document.

\medskip

Ideally we are looking for $\theta \in\Theta $ minimizing the prediction error given by
\begin{align*}
\mathcal{R}isk(\theta) = \mathbb{E}_{I\sim P} \left[\mathcal{L}\bigl(f_{\theta}(I),\mathcal{A}_I\bigr)\right],
\end{align*} 
where the loss $\mathcal{L}(\cdot,\cdot)$ (to be specified later) quantifies the discrepancy between the true annotation $\mathcal{A}_I$ of image $I$ and the corresponding prediction $f_\theta(I)$. 

Since we do not have access to the true $\mathcal{R}isk$ (which depends on the true unknown distribution $P$), we replace the above minimization problem by minimizing the empirical risk that is given by
\begin{align*}
    \widehat{\mathcal{R}}_{\mathcal{S}_0}(\theta) = \frac{1}{n}\overset{}{\underset{k \in \mathcal{I}_0}{\sum}}\mathcal{L}\bigl(f_{\theta}(I_k),\mathcal{A}_k\bigr),
\end{align*}
where $\mathcal{S}_0$ has been defined in Eq.~\eqref{eq.labeled.dataset.training}.
This writes as
\begin{align}
    \widehat \theta_{\mathcal{S}_0} \in\argmin_{\theta\in\Theta} \acc{\widehat{\mathcal{R}}_{\mathcal{S}_0}(\theta)} .
\end{align}
The resulting predictor is $\widehat f_{\mathcal{S}_0} = f_{\widehat \theta_{\mathcal{S}_0}}$.

For any predictor $\widehat f$, the notation $\widehat{\mathcal{A}}_I$ represents the set of annotations for image $I$ predicted by $\widehat f$.
In particular, for any image $i \in \acc{1,\ldots,N_{\mathrm{target}}}$, $\hat{m}_i$ is the estimated number of objects within the image, while $\widehat c_{ij}\in\mathcal{C}$ 
denotes the predicted label for object $j\in \acc{1,\ldots,\hat{m}_i}$ and the corresponding predicted region is $\widehat R_{ij}$.

\paragraph{Weak supervision challenge}
Since $n = \abs{\mathcal{S}_0} \ll N_{\mathrm{train}}$, the above empirical risk $\widehat \theta_{\mathcal{S}_0}(\cdot)$ is estimated from a severely limited number of annotated samples (\emph{weak supervision}), which can provide an incomplete representation of the variability present in the underlying document domain. Such a limited supervision increases the risk of overfitting and poor generalization to new images. 
The proposed methodology therefore seeks to construct a sufficiently informative training dataset $\mathcal{S}$ from the small initial supervised dataset $\mathcal{S}_0$ in order to improve the generalization performance to the (potentially huge number of) unseen images in $\mathcal{X}_{\mathrm{target}}$.
This dataset is made of $N_{\mathrm{train}}$ images with the constraint that $N_{\mathrm{train}}\gg n$.  
A first challenge is then to design such a large dataset (allowing to properly generalize to new images) from a severely limited number of manually annotated images\footnote{For the corpus considered in this study, the target collection contains $N_{\mathrm{target}}=1373$ images, whereas the initial manually annotated sample contains only $n=22$ images. The latter therefore represents only a small fraction of the available visual material.}.

\paragraph{Strong class imbalance challenge}
From the panel of~\Cref{fig_codicological_observation} below, it also clearly appears that the number of instances of each class can strongly vary from one class to an other on each image (see the different colors). For instance, at least 6 pilcrows appear on this image (see the light pink marks), whereas only 1 page number is observed (dark pink mark) and 2 symbols (blue marks) have been reported.

All of this illustrate the second challenge addressed in the present work, that is re-balancing the different considered classes $\mathcal{C}$ since very strong differences across them can induce strong biases in the final predicted annotation.

\subsection{A Codicological Observation}

\begin{figure}[H]
\centering

	\begin{subfigure}[t]{0.49\textwidth}
		\centering
		\includegraphics[width=\linewidth]{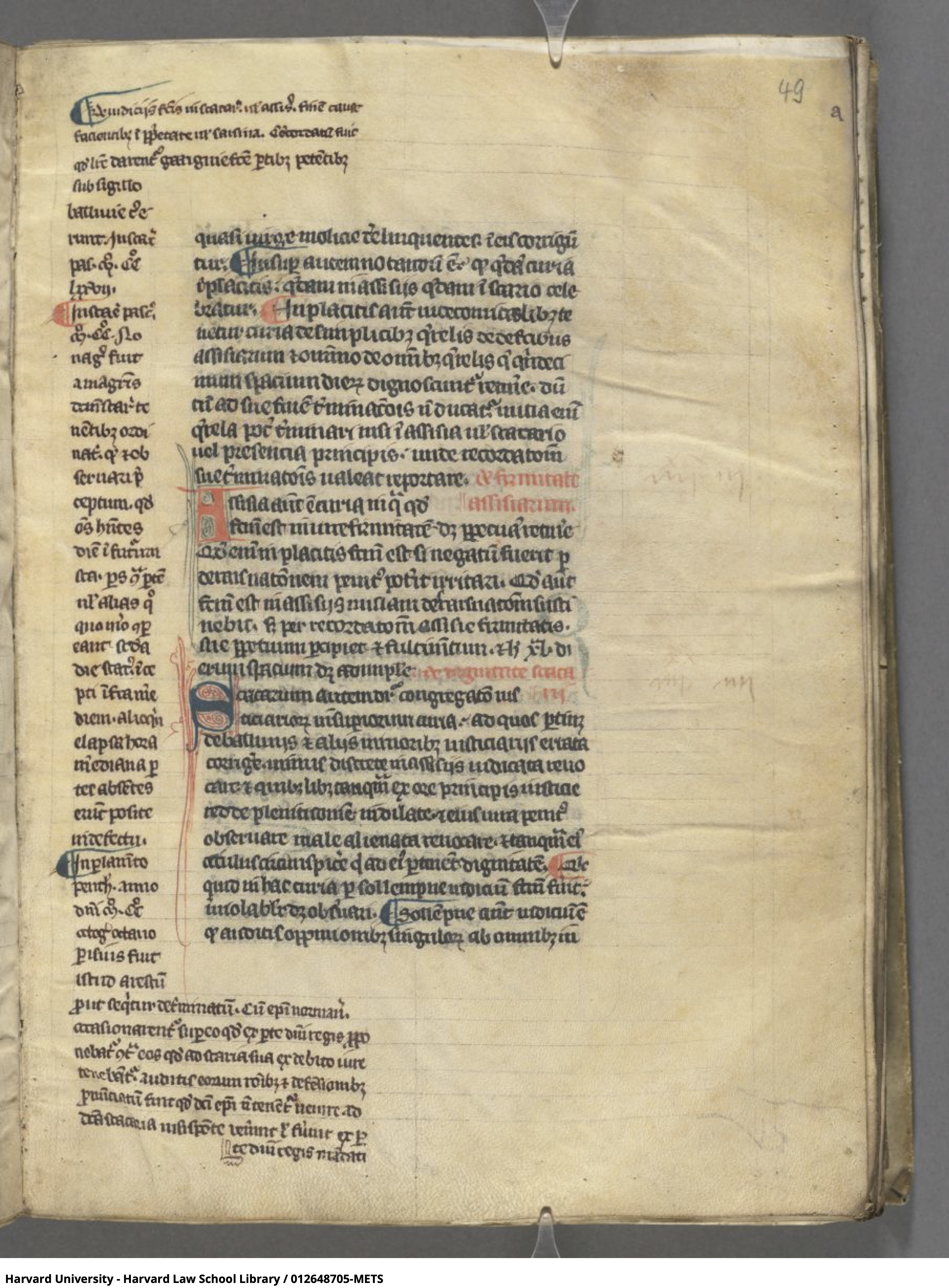}
		\caption{\small\textit{Original image}}
	\end{subfigure}
	\hfill
	\begin{subfigure}[t]{0.49\textwidth}
		\centering
		\includegraphics[width=\linewidth]{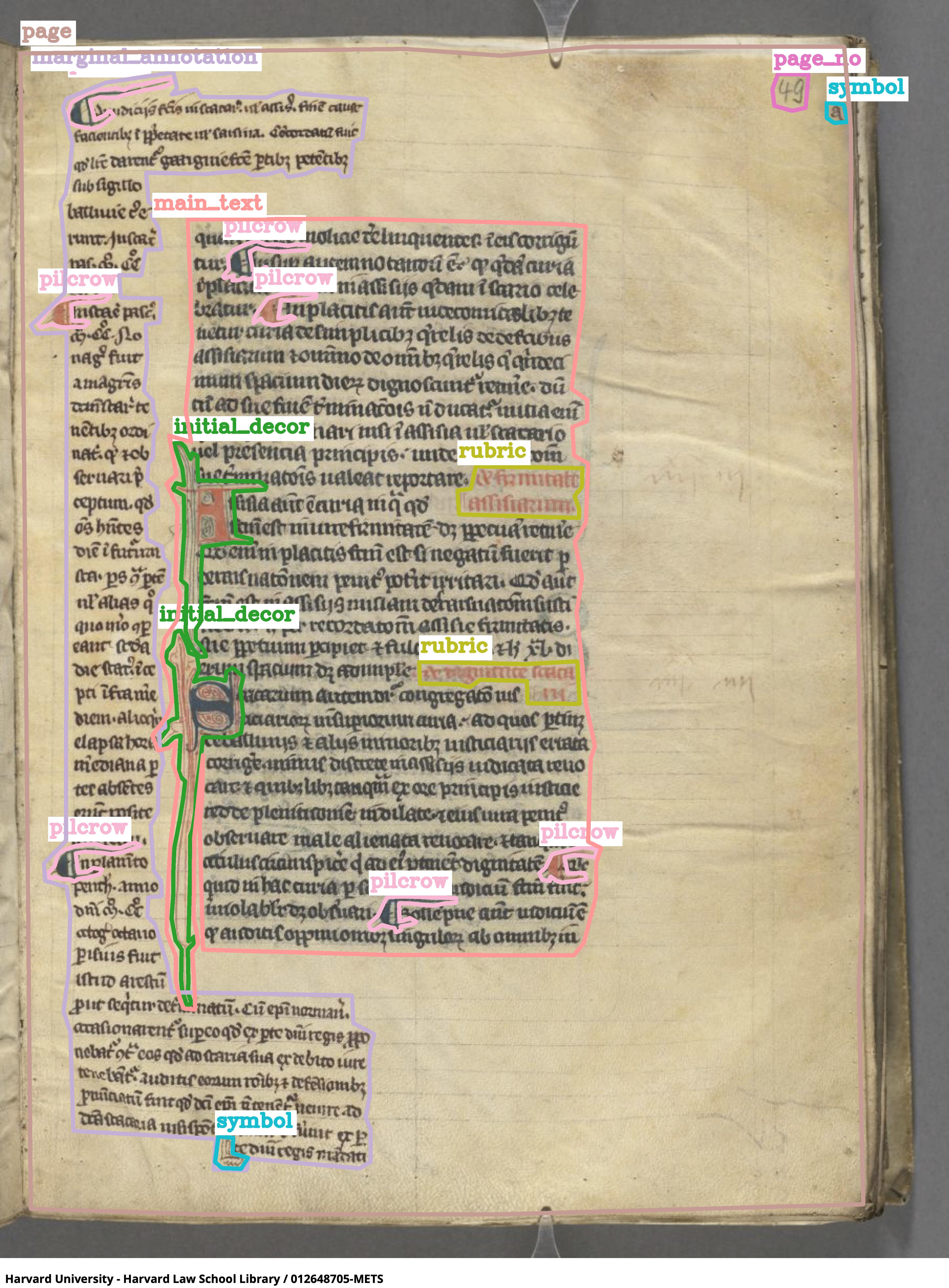}
		\caption{\small\textit{Manually annotated image}}
	\end{subfigure}

\caption{\small\textit{Example of a digitized medieval manuscript folio and its manual codicological annotation. The annotated regions indicate the visual objects considered relevant for the present analysis.}}
\label{fig_codicological_observation}
\end{figure}

The abstract framework described along Section~\ref{sec.Statistical.framework} can be illustrated by considering the image of a single digitized medieval manuscript folio (see Figure~\ref{fig_codicological_observation}). 
Let $I$ denote the original scanned image of such a folio (Left panel of~\Cref{fig_codicological_observation}). A human annotator produces the corresponding set $\mathcal{A}_I$ of annotations  (Right panel of~\Cref{fig_codicological_observation}) by visually identifying the objects (\emph{detection} and \emph{labeling}) that are relevant for the intended analysis, and also delineating their spatial extent (\emph{segmentation}).
The resulting annotation therefore provides both categorical and geometric information (represented by polygonal regions): the class specifies the type of visual element being considered, while the polygon specifies its location and spatial extent on the folio. 
The objective of the computer-vision model is to automatically output this information on new folios it has never seen before.

The annotation of such documents is not a purely visual labeling task. Depending on the corpus and the intended analysis, the relevant objects leading to the set $\mathcal{C}$ of class labels can include glosses, interlinear notes, initials, pilcrows, rubrics, reference marks, or other graphic and paratextual elements. 
Some of these objects can be identified from their visual appearance alone, whereas others require knowledge of manuscript conventions and of the relationships between different components of the page. 
Consequently, reliable annotation requires a high-level historical and codicological expertise rather than generic image-labeling skills. 
This requirement constitutes a major practical limitation on the amount of supervised data that can realistically be produced. 
Furthermore manual annotation must not only identify the relevant classes but also delineate their spatial extent, sometimes in situations where the boundaries between neighboring elements are difficult to determine. 
The cost of supervision therefore increases with both the number of folios and the structural complexity of the documents\footnote{Moreover, the visual complexity of historical manuscripts can vary considerably from one manuscript to another.}. 

The physical condition of the document can introduce stains, fading, damage, distortions, or other visual artefacts which will make the segmentation task from digitized document even more difficult. 
Several layers of writing or annotation can also coexist on the same folio, while the limited space available for marginal or interlinear commentary can result in densely packed or overlapping regions. 
In some cases, the distinction between neighboring textual or graphical elements can therefore be ambiguous even for a human expert. 
All these characteristics make the exhaustive manual annotation particularly demanding. 
\newpage

\subsection{Research Context}

\paragraph{Computer vision for historical documents.}
Computer vision has been increasingly applied to document images, with deep-learning approaches addressing a variety of structural analysis tasks. Oliveira et al.~\cite{oliveiraseguinkaplan2018dhsegment} proposed \emph{dhSegment}, a generic convolutional architecture for historical document processing that can be adapted to tasks including page extraction, baseline detection, layout analysis, and illustration extraction. Similarly, Xu et al.~\cite{ijcai2018p147} proposed a fully convolutional approach for multi-task layout analysis of historical handwritten documents, jointly addressing page segmentation, text-line segmentation, and baseline detection, and evaluated their method on the challenging medieval manuscripts of DIVA-HisDB. More recently, De Nardin et al.~\cite{De_Nardin_2024_WACV} addressed document layout segmentation in ancient Arabic manuscripts using a one-shot learning framework, motivated in particular by the difficulty and cost of producing precisely manually annotated training data. 

These approaches nevertheless address objectives that differ from ours, primarily focusing on page-level or region-level layout analysis, or on the segmentation of relatively broad document regions. They do not directly address the fine-grained multi-class segmentation of individual codicological objects that characterizes the present problem, for which both the diversity of object classes and the precise spatial geometry of individual instances are central.

\paragraph{From document layout to codicological structure.}
Document analysis approaches typically focus either on the segmentation of document regions or on the recovery of textual content through OCR or HTR. 
Our objective is complementary: we aim at characterizing the organization of the manuscript page at the level of refined individual codicological and paratextual objects. 
The set of classes $\mathcal{C}$ of objects of interest can include: marginal and interlinear annotations, initials, pilcrows, rubrics, reference marks, and other visually identifiable elements. 
Their analysis therefore requires \emph{multi-class} instance localization and segmentation, with the spatial geometry of each instance being an essential part of the annotation. 
This constitutes a key specificity of the present work compared with existing approaches to historical-document analysis.

\paragraph{The limited-supervision challenge.}
Modern object-detection and segmentation architectures, including the YOLO family, are well suited to this formulation and have already been applied to historical-document layout analysis. The YOLO family was originally introduced as a unified approach to object detection in natural images \cite{YOLO_OriginalPaper}, and subsequent versions have also been successfully applied to historical-document layout analysis. For example, recent work has compared several YOLO versions for layout detection in historical Brazilian newspapers, using a manually annotated dataset specifically created for this purpose~\cite{BrazilianNewspapers}. We therefore adopt a YOLO-based object detection and segmentation model as the underlying visual analysis framework. The choice of YOLO is thus motivated by its suitability for multi-class instance localisation and segmentation. 

The methodological challenge addressed here lies instead in the training-data regime. Historical and medieval documents contain highly specific visual classes whose annotation often requires specialised domain knowledge. 
Consequently, only a small number of pages can realistically be annotated in detail. As also observed in the one-shot setting of De Nardin et al.~\cite{De_Nardin_2024_WACV}, the cost of producing precise ground truth constitutes a fundamental limitation for the application of supervised learning to ancient manuscripts.

\paragraph{Contribution: New sequential data augmentation for constructing the training dataset.}
The above limitation is addressed here by treating data augmentation 
as a controlled sequential process for constructing the training dataset. 
We first gather a small but representative set $\mathcal{S}_0$ of manually annotated pages, selected to capture the structural complexity and diversity of the visual configurations encountered in the target corpus, including variations in writing styles, symbols, decorative and graphical elements\footnote{In the present study, the initial supervised dataset comprises only a few dozen pages.}. 
Rather than increasing the amount of manually annotated data proportionally, we \emph{automatically} and \emph{iteratively} expand this initial set through object-aware transformations. 
From a set of predefined and object-aware transformations, individual annotated objects are automatically extracted, transformed, and reintegrated into the surrounding document context, while their geometric annotations are transformed  and propagated accordingly. 
While increasing the diversity of the annotated examples at our disposal for training, one main merit of this automatic process is to allow new images (and their associated annotations) to be generated \emph{without requiring any additional manual annotation}. 
This constitutes a first answer to overcome the weak-supervision challenge.

The proposed strategy further differs from conventional augmentation schemes in that increasing the dataset cardinality is not the sole objective. 
The sequential augmentation process is also used to control the between-class diversity of the resulting training set, then avoiding any systematic over-representation of particular classes (or transformation types). 
The augmentation process therefore monitors the distribution of classes and transformations. Depending on the optimized underlying criterion, it can preferentially generate under-represented combinations. 
In this sense, augmentation becomes an iterative data-construction mechanism: the current training set provides the examples from which subsequent augmentation steps are automatically carried out, while the composition of the dataset is explicitly controlled throughout the process. 
The objective is to automatically design a large, diverse, and structurally consistent training dataset $\mathcal{S}$ from a very small initial set of expert annotations.

\paragraph{Generality of the approach.}
Although the methodology is presently assessed from medieval legal manuscripts, its formulation and validity is not intrinsically tied to this particular corpus. 
It could apply whenever an image analysis task involves visually identifiable object classes, spatial annotations, while a limited initial expert-annotated examples are available. 

For instance, the present methodology can complement existing computer-vision approaches for historical documents analysis by addressing a preliminary practical question: How to construct an informative training dataset when the availability of expert annotations is severely limited?

\section{Informed Data Augmentation (IDA) Strategy }\label{sec_AugStrategy}

The full informed data augmentation strategy is organized into three successive phases. 
Starting from a very small manually annotated dataset $\mathcal{S}_0$, the training dataset is iteratively expanded as follows: 
\begin{itemize}
    \item Phase~I constructs an enriched training dataset by systematically applying all predefined admissible object-aware transformations (see Section~\ref{sec.transformations}) to the annotated documents. This exhaustive and deterministic procedure generates a preliminary augmented dataset that can be used to train the first segmentation model.

    \item Phase~II iteratively diversifies this preliminary dataset by balancing the application of object-specific transformations using an importance sampling mechanism together with an entropy-driven criterion. 
    At each iteration, depending on the density of the different classes, the importance sampling weights are updated to avoid the over-representation of a few particular classes. 

    \item Phase~III ends the augmentation process by introducing global image perturbations for enhancing the automatic annotation robustness against difficult (but realistic) acquisition conditions such as illumination changes, blurring, degradations (holes), or scanning artefacts.

\end{itemize}

\subsection{Aware Transformation Families (ATF)}\label{sec.transformations}
The new informed data augmentation strategy relies on a collection of object-aware transformations designed to reproduce the principal sources of variability encountered in the target image domain. 
The objective is to generate realistic samples that remain compatible with the original annotations while progressively enlarging the training dataset. 
Rather than assembling arbitrary image perturbations, the transformation set is conceived as a modular collection whose specific components can be adapted to the objects, structures, and sources of variability to preserve the semantic consistency of the annotated objects. 

The transformations are divided into two complementary families.

\begin{enumerate}[A)]
    \item \textit{Local transformations:} They are applied only to individual annotated objects while leaving the remainder of the manuscript page unchanged. 
    Local transformations capture object-level variability.
    
	\item \textit{Global transformations:} They affect the entire image and simulate variations arising from the image acquisition, processing, or preservation. 
    Global transformations capture document-level variability.
\end{enumerate}

This distinction plays a central role throughout the new IDA strategy. 
Successively combining the two families leads to a better approximation to the image distribution in the target dataset $\mathcal{X}_{\mathrm{target}}$. 
All technical details about the transformations instantiated along the present study are provided in \Cref{appen_Transformations}.

\subsection{The three phases of the IDA strategy}

Our new informed data-augmentation process iteratively increases the cardinality of the training dataset along the three phases introduced at the beginning of Section~\ref{sec_AugStrategy}. Each expansion serves a distinct objective: establishing a sufficiently rich initial dataset (Phase 1: Pure exploration), sequential importance sampling to rebalance classes with one another while keeping a high diversity level (Phase 2: Balanced diversification), and finally improving robustness to image-level perturbations (Phase 3: Robustness). 
The three phases therefore form a sequential pipeline in which the output of each stage provides the input to the next one.

\subsubsection{Phase I -- Pure exploration from the initial Dataset}

The objective of Phase I is to overcome the too small cardinality of the annotated dataset $\mathcal{S}_0$ compared to what is needed for training a DNN.
This small cardinality induces an insufficient exploration of the unknown support of the probability distribution $P$, which would result in a poor prediction performance.
Phase I alleviates this difficulty by considering object-aware transformations that can be applied to every annotated object for exploring its assumed variability.

To be more specific, starting from a small set of manually annotated images (each image with its own objects), the available local transformations are systematically applied to all annotated objects within each image as long as the transformation is compatible with this object (which justifies the \emph{object-aware} adjective). 
This phase exhaustively and deterministically explores the admissible combinations of objects and transformations, thereby expanding the range of plausible documents from the initial dataset. 
In this respect Phase I performs a first deterministic exploration of the support of the unknown distribution $P$.
Doing so, it truly increases the cardinality of the training dataset. But more than that, this exploration step outputs a richer starting point useful for a first training of the predictor.

For any image $I\in\mathcal{S}_0$, let $\mathcal{O}(I)$ denote the set of annotated objects in the image $I$. 
For each object $x\in\mathcal{O}(I)$, let $T_{\mathrm{loc}}(x)\subseteq T_{\mathrm{loc}}$ be the subset of the local transformations that are admissible for that object $x$, where $T_{\mathrm{loc}}$ denotes the set of all local transformations that can be applied to an object from any class $C_k \in\mathcal{C}$ ($1\leq k\leq K$).
Given that any admissible object--transformation combination produces one additional training image, it results that the number of augmented samples generated along Phase I is then
\begin{align*}
  N_{1} = \sum_{I\in\mathcal{S}_0} \sum_{x\in\mathcal{O}(I)} |T_{\mathrm{loc}}(x)|,  
\end{align*}
which results in a Phase~I dataset with cardinality $|\mathcal{S}_1| := |\mathcal{S}_0|+N_1$, reflecting a crucial dependence on the compatibility rules defining which transformations can be applied to which objects.\footnote{In our experiments, the initial training set consists of 22 manually annotated manuscript pages. After Phase I, the exploration results in several hundreds of training images.}

Algorithmically, Phase~I simply iterates over all images of the initial dataset, all annotated object instances in each image, and all transformations that are admissible for the considered class. Each transformation produces a new training sample together with the corresponding updated annotation, thereby preserving the consistency between the augmented image and its segmentation labels.
This process is detailed by \Cref{alg_phase1}.
\begin{algorithm}[H]
\caption{Exhaustive Local Augmentation}\label{alg_phase1}
\begin{algorithmic}[1]

	\Require Annotated dataset $\mathcal{S}$ (e.g. $\mathcal{S}_0$), optional object--transformation matrix, $Q$ (cf. \Cref{sec_Phase2}).
	\Ensure \emph{Phase I dataset}, $\mathcal{S}_{1}$

	\State Initialize the \emph{Phase I dataset}, $\mathcal{S}_1\gets\mathcal{S}$
	\ForAll{images $I\in \mathcal{S}$}
		\ForAll{objects $x\in \mathcal{O}(I)$}
			\ForAll{admissible transformations $t\in T_{\mathrm{loc}}(x)$}
				\State Apply $t$ to object $x$.
				\State Update the segmentation annotation.
				\State Add the generated sample to the dataset $\mathcal{S}_1$.
				\If{$Q$ is provided}
					\State Increment the entry $Q_{x,t}$.
				\EndIf
			\EndFor
		\EndFor
	\EndFor

	\State \Return $\mathcal{S}_1$, (and the updated $Q$, if provided)

\end{algorithmic}
\end{algorithm}
Once all admissible transformations have been applied as described above, the resulting samples are gathered into a single annotated dataset $\mathcal{S}_1$ that constitutes the input of Phase~II. 
From now on, we refer to this dataset as the \emph{Phase~I dataset}.

\subsubsection{Phase II -- Balanced diversification and Importance Sampling}\label{sec_Phase2}

While Phase~I guarantees that every admissible local transformation is applied at least once, it does not control how the resulting augmentations are distributed across object classes and transformations. 
Consequently, some object--transformation combinations can become overly represented whereas others remain poorly explored. 
Simply generating additional augmentation data by uniformly sampling at random would increase the cardinality of the dataset without balancing the object--transformation combinations, potentially resulting in a biased learning algorithm.
Phase~II addresses this concern by using importance sampling \cite{johnson2018training,rongon2025iaug} where the sampling weights involve the density of admissible object--transformation combinations. Our mechanism progressively favors under-represented combinations (without completely discarding other combinations).

Starting from the Phase~I dataset, new samples are iteratively generated, with each iteration operating on the dataset resulting from the previous one. 
This sequential formulation allows transformations to be applied not only to the original observations but also to previously augmented samples, thereby progressively exploring compositions of transformations and increasing the range of variations represented in the training data.

The objective of Phase~II is therefore to allocate the available augmentation budget so as to obtain a sufficiently diverse and balanced exploration of the support of the unknown distribution $P$. 
At each iteration, three decisions must be made: 
\begin{enumerate}[i.]
	\item which images should be considered,
	\item which object classes should be augmented,
	\item and which transformations should be applied to the selected objects.
\end{enumerate}

In addition, a stopping criterion is required to determine when further augmentation provides insufficient diversification relative to the additional dataset size.
In order to quantify the degree of exploration achieved along this process, we make use of an \emph{object--transformation count matrix}, $Q \in \mathbb{N}^{K\times \abs{T_{\mathrm{loc}}}}$, with rows corresponding to the object classes in $\mathcal{C}$, and columns corresponding to local transformations (since $T_{\mathrm{loc}}$ denotes the set of available local transformations). 
Each coefficient $q_{ij}$ records the number of times transformation $j$ has been applied to object class $i$ along the augmentation process. 
Let us emphasize that forbidden object--transformation pairs are represented by zero values and are excluded from all subsequent computations.

The matrix plays a dual role throughout Phase~II: it is used to guide subsequent sampling decisions (through the sampling weight update), and it also provides the statistical information required to quantify the degree of exploration at the running iteration (which helps determining whether the process should continue).
Given an object class $i$, the admissible entries of the corresponding row of $Q$ define an empirical probability distribution over admissible transformations, that is
\begin{align*}
    p_{ij} := \frac{q_{ij}}{\overset{n_i}{\underset{k=1}{\sum}}q_{ik}},\quad \forall j=1,\ldots, |T_{\mathrm{loc}}|,
\end{align*}
where $n_i$ is the number of admissible transformations for class $i$. 
This distribution is used to define the \emph{Shannon entropy} associated with object class $i$, denoted by $H_i$, that is  
\begin{align*}
  H_i := -\sum_{j=1}^{n_i}p_{ij}\log p_{ij} \leq \log n_i,  
\end{align*}
while the global exploration score is defined as $H(Q):=\overset{K}{\underset{i=1}{\sum}}H_i \leq \overset{K}{\underset{i=1}{\sum}} \log n_i$. 
Based on classical results about the Shannon entropy, the larger the value of $H(Q)$, the more evenly the examples are spread across the columns and rows, then indicating a balanced exploration of the admissible transformations across the object classes.
The entropy criterion therefore provides a quantitative measure of the exploration achieved by the iterative data augmentation process. 
Mathematical details concerning its definition, maximum attainable value, and normalization are given in \Cref{appen_EntropyDetails}.

The entropy criterion alone, however, does not determine how the augmentation process should evolve. A complementary adaptive sampling mechanism is therefore used to progressively direct the augmentation budget towards poorly explored regions of the object--transformation space. Rather than selecting object classes and transformations uniformly at random, the proposed procedure assigns larger sampling probabilities to under-represented classes, transformations, and object--transformation combinations. These probabilities are updated after each iteration according to the running count matrix $Q$.
More precisely, the sampling mechanism combines two complementary notions of under-representation.
\begin{enumerate}[a)]
	\item First, object classes or transformations that have received relatively few augmentations are favored.
	\item Second, object--transformation pairs that have been explored only a few times receive larger weights. This is controlled through the \emph{pair-rarity factor} defined by
	
	$$\rho_{ij} := \frac{1}{(q_{ij}+1)^{\alpha}},\quad \forall i=1,\ldots, K, \quad \forall j=1,\ldots,|T_{\mathrm{loc}}|,$$
	
	for some $\alpha > 0$.\footnote{In our implementation, $\alpha=0.5$.}
\end{enumerate}
The resulting procedure performs a random targeted exploration of the data augmentation space. The detailed mathematical formulation of this \emph{importance sampling} strategy is given in \Cref{appen_AdaptiveSampling}.

The iterative procedure is summarized in \Cref{alg_phase2}. 
\begin{algorithm}[H]
\caption{Entropy-Guided Adaptive Augmentation}\label{alg_phase2}
\begin{algorithmic}[1]

	\Require Annotated dataset $\mathcal{S}$ (e.g. $\mathcal{S}_1$ from \Cref{alg_phase1}).
	\Ensure \emph{Phase II dataset}, $\mathcal{S}_2$

	\State Initialize the \emph{Phase II dataset}, $\mathcal{S}_2\gets \mathcal{S}$.
	\State Initialize the object--transformation matrix, $Q$.
	\State Predefine a target value of $H(Q)$, $H_{\text{target}}$, as a fraction of the maximum attainable entropy.
	\State Predefine a maximum data size, $N_{\max}$.

	\Repeat

		\State Randomly select a subset of images of $\mathcal{S}_2$.
		\State Sample object classes according to the adaptive class weights.
    	\State Sample admissible transformations according to the adaptive transformation weights.
		\State Apply the selected transformations and update the annotations: \Cref{alg_phase1}.
		\State Add the generated samples to $\mathcal{S}_2$.
		\State Update $Q$ and compute $H(Q)$.
		\State Compute the coverage ratio $\text{Cov}(Q)$ of admissible object--transformation pairs.
		\State Compute the relative entropy variation $\Delta H/H$.

	\Until{$\text{Cov}(M)\ge0.75$ \textbf{and} $H(M)\ge H_{\text{target}}$ \textbf{and} $\Delta H/H<\varepsilon$, \textbf{or} $|\mathcal{S}_2|\ge N_{\max}$}

	\State \Return $\mathcal{S}_2$.

\end{algorithmic}
\end{algorithm}
At each iteration, a subset of the current dataset is selected, object classes and admissible transformations are sampled according to the adaptive weighting mechanism, and the corresponding local augmentations are generated. The resulting samples are incorporated into the working dataset, after which the matrix $Q$, its coverage ratio, and its entropy are updated. The process terminates once the desired level of coverage and diversification has been reached, provided that the entropy has sufficiently stabilized, or when the predefined maximum dataset size is reached. The resulting samples are gathered into a single dataset that constitutes the input of Phase~III. We refer to this dataset as the \emph{Phase~II dataset}.

\subsubsection{Phase III -- Robustness Enhancement}

The first two phases focus on expanding and diversifying the dataset through object-aware local transformations. Although these augmentations substantially increase the diversity of the annotated objects, they do not account for the variability introduced during the acquisition and digitization of historical manuscripts. Variations in illumination, scanning conditions, page degradation, or bleed-through phenomena affect the entire document rather than isolated objects.

The objective of Phase~III is rather to enhance the robustness of the segmentation model by exposing it to realistic image-level perturbations. Let us emphasize that these image-level transformations preserve the consistency of the annotations\footnote{Geometric transformations modify both the image and the geometry of the annotations, whereas photometric transformations affect only the image appearance and leave the annotations unchanged.}. 
These perturbations can be seen as transformations applied to the Phase~II dataset. This process is described by \Cref{alg_phase3}.
\begin{algorithm}[H]
\caption{Global Image Augmentation}\label{alg_phase3}
\begin{algorithmic}[1]

	\Require Annotated dataset $\mathcal{S}$ (e.g. $\mathcal{S}_2$ from \Cref{alg_phase2})
	\Ensure \emph{Phase III dataset}, $\mathcal{S}_3$.

	\State Initialize \emph{Phase III dataset}, $\mathcal{S}_3\gets \mathcal{S}$.
	\State Randomly select a subset $\mathcal{I}\subseteq\mathcal{S}$.

	\ForAll{images $I\in\mathcal{I}$}

		\State Apply a randomly sampled \texttt{Albumentations}\footnotemark\ transformation pipeline.
		
		\If{domain-specific global transformations are enabled}
			\State Apply the selected domain-specific transformations.
		\EndIf
		
		\State Update the corresponding annotations.
		\State Add the generated sample to $\mathcal{S}_3$.

	\EndFor

	\State \Return $\mathcal{S}_3$.

\end{algorithmic}
\end{algorithm}
\footnotetext{We refer to \Cref{sec_GlobTrans} for details about the global transformations included in the collection of aware transformations.}
We refer to the dataset produced at the end of this stage as the \emph{Phase III dataset}. The output of this final stage constitutes the dataset used for training the final segmentation model.

\section{Training Methodology}\label{sec_TrainingMethodo}

The proposed training methodology combines the three-stage IDA strategy detailed along Section~\ref{sec_AugStrategy}.
The overall workflow is summarized as follows.

Starting from the initial annotated dataset $\mathcal{S}_0$, a balanced training--validation partition is constructed and used to learn a segmentation model\footnote{In the experiments reported in this work, the segmentation model used at each stage is the pre-trained \texttt{YOLO11l-seg} architecture.}. 
The same training and evaluation protocol is applied to the successive datasets produced by the three augmentation phases. 
%

This iterative training strategy has two main purposes. First, it provides distinct evaluation points at which the contribution of each augmentation phase can be assessed. Second, it separates the successive stages of data generation and model training, making it possible to analyze the effect of each augmentation stage without requiring a single model to be continuously fine-tuned throughout the entire process.

\subsection{Training Protocol}

The proposed training protocol itself is not intrinsically tied to a particular segmentation model. 
Nevertheless,  all the experiments reported in Section~\ref{sec_Application} are using the pre-trained \texttt{YOLO11l-seg} model fine-tuned on the annotated medieval manuscript datasets (and more precisely the open-source \emph{Ultralytics} implementation). 
To be more specific, the training procedure follows the sequential IDA process described along Section~\ref{sec_AugStrategy}: At the end of each augmentation phase, the segmentation model is trained on the corresponding dataset. 
The resulting successive models provide three evaluation points, each associated with a different stage of the IDA process.

\subsubsection{Class-Balanced Partitioning (CBP) of the data.}

Before training, each dataset $\mathcal{S}= \mathcal{S}_i$ with $i\in\acc{0,1,2,3}$ is partitioned into two (disjoint) subsets: a training set of cardinality approximately $ |\mathcal{S}_{\mathrm{train}}|\approx \rho|\mathcal{S}|$ (with $\rho\in(0,1)$), and a validation bset $|\mathcal{S}_{\mathrm{val}}| \approx (1-\rho)|\mathcal{S}|$.\footnote{In our implementation, $\rho=0.6$ corresponding to a $60\%$--$40\%$ training--validation split.}.

Rather than relying on a purely random split, a class-balanced partitioning (CBP) strategy is used. This procedure is conceptually related to stratified sampling, and more specifically to partitioning strategies for multi-label datasets \cite{Sechidis2011}, since each image may contain instances belonging to several object classes simultaneously. However, rather than implementing a standard stratification algorithm, CBP relies on a \emph{greedy} assignment heuristic designed to promote similar object-class distributions, in terms of annotated instance counts, across the training and validation subsets. This is particularly relevant in highly imbalanced settings, where some object classes occur much less frequently than others. The validation set obtained from this CBP procedure therefore yields a more controlled basis for comparing model performance across the different augmentation phases.

The CBP procedure is summarized in \Cref{alg_BalancedSplitting}. 
Images are iteratively assigned to the training or validation sets according to their contribution to the object-class distributions, while respecting the prescribed training ratio $\rho$.
Once the partition has been created, the discrepancy between the resulting class distributions is quantified using the Jensen--Shannon divergence (JS) \cite{Lin1991}, which we briefly recall here. Let $p_{\mathrm{train}}$ and $p_{\mathrm{val}}$ denote the normalized distributions of annotated class instances of the two subsets, and let $m=(p_{\mathrm{train}}+p_{\mathrm{val}})/2$. The JS divergence is defined as
$$
\operatorname{JS}(p_{\mathrm{train}},p_{\mathrm{val}})
=\frac{1}{2}\operatorname{KL}(p_{\mathrm{train}}||m)
+\frac{1}{2}\operatorname{KL}(p_{\mathrm{val}}||m),
$$
where $\operatorname{KL}$ denotes the Kullback--Leibler divergence. The JS divergence is used as a quantitative diagnostic to assess the extent to which the CBP procedure achieves comparable class-instance distributions across the training and validation subsets. Normalized class-frequency histograms are also generated to provide a visual comparison of the two subsets.

\begin{algorithm}[H]
\caption{Class-Balanced Partitioning (CBP)}\label{alg_BalancedSplitting}
\begin{algorithmic}[1]

	\Require Annotated dataset $\mathcal{S}$, training ratio $\rho$.
	\Ensure $\mathcal{S}_{\mathrm{train}}$, $\mathcal{S}_{\mathrm{val}}$.

	\State Extract the object classes of all annotated instances in each image.
	\State Randomly shuffle the image list.
	\State Initialise class-instance counters for both subsets, $n_{\mathrm{train}}$ and $n_{\mathrm{val}}$.

	\For{each image $I\in \mathcal{S}$}

		\State Compute the class scores:
        $$
        s_{\mathrm{train}}(I)=
        \sum_{c\in \mathcal{C}}m_{I, c}n_{\mathrm{train}}(c),
        \qquad
        s_{\mathrm{val}}(I)=
        \sum_{c\in \mathcal{C}}m_{I, c}n_{\mathrm{val}}(c),
        $$
		where $m_{I, c}$ denotes the number of annotated instances of the class $c\in\mathcal{C}$ within image $I$.
		\State Assign $I$ to the subset with the smaller score, subject to the remaining size constraints.
		\State Update the class-instance counters of the selected subset.

	\EndFor

	\State Compute JS divergence between the class distributions of $\mathcal{S}_{\mathrm{train}}$ and $\mathcal{S}_{\mathrm{val}}$.
	\State Generate normalized class-frequency histograms for both subsets.

\end{algorithmic}
\end{algorithm}

The resulting training and validation datasets are automatically exported using the directory structure expected by the selected training framework, namely

\begin{center}
\texttt{images/train}, \quad
\texttt{images/val}, \quad
\texttt{labels/train}, \quad
\texttt{labels/val}.
\end{center}

This organisation allows the complete training procedure to be executed automatically after each augmentation phase without additional manual intervention.

\subsubsection{Training configuration: Hyperparameter tuning.}

Several preliminary experiments were conducted to identify an effective training configuration, that is to choose reliable hyperparameter values. We refer to \Cref{appen_TrainingHyperparam} for more details.
The final configuration (choice of hyperparameters) adopted throughout all experiments is summarized in \Cref{tab_TrainingConfig}. Unless otherwise stated, all remaining hyperparameters were left to the default values recommended by the Ultralytics implementation.

\begin{table}[H]
\centering
\caption{\small\textit{Training configuration adopted throughout the experiments.}}\label{tab_TrainingConfig}
\renewcommand{\arraystretch}{1.15}
\begin{tabular}{rl}
	\toprule

	\textbf{Parameter} & \textbf{Value} \\
	\midrule

	Framework & Ultralytics YOLO11 \\
	Model & \texttt{YOLO11l-seg} (pre-trained) \\
	Learning strategy & Transfer learning \\
	Task & Instance segmentation \\
	Training/Validation split & $60\% / 40\%$ \\
	Image size & 640 pixels \\
	Batch size & 3 \\
	Device & NVIDIA GPU (4 GB VRAM) \\
	\hdashline
	Remaining hyperparameters & Default Ultralytics values \\

	\bottomrule
\end{tabular}
\end{table}

\subsection{Monitoring Model Training}

Training a deep segmentation model requires systematic monitoring in order to distinguish meaningful performance trends from random fluctuations and potential overfitting. For this purpose, the standard YOLO training procedure is extended through a callback-based\footnote{The \emph{callback mechanism} provided by the Ultralytics framework allows custom operations to be executed automatically at predefined stages of the training process without modifying the underlying optimisation procedure. The same monitoring can, in principle, be adapted to other training frameworks providing equivalent callback mechanisms.} monitoring framework that provides epoch-level tracking of the evolution of the model throughout training.
The monitoring framework fulfils three complementary objectives:

\begin{enumerate}[i.]
    \item recording the evolution of validation metrics throughout training in order to identify unstable classes, delayed convergence, and potential clues of overfitting;
    \item automatically determining an appropriate stopping epoch according to a predefined stopping criterion to be specified in \Cref{sec_EarlyStopping};
    \item exporting quantitative results and visualisations of the training process for subsequent analysis.
\end{enumerate}

\subsubsection{Recording Metrics describing the Training Evolution}

At the end of each epoch, the monitoring system retrieves the validation statistics produced by YOLO and stores them in a structured format. Both detection and segmentation performances are recorded, including Precision (P), Recall (R), F$_1$-score, $\mathrm{mAP}_{50}$ and $\mathrm{mAP}_{50-95}$.

Metrics are stored separately for each object class and each epoch, allowing a detailed temporal analysis of the learning process. After training, the recorded measurements are exported to CSV files together with automatically generated plots illustrating both global and per-class performance evolution. Precise mathematical definitions of the monitored metrics, as well as the performance curves used in the subsequent analysis, are provided in \Cref{appen_PerformMetrics}.

\subsubsection{Custom Early Stopping Criterion}\label{sec_EarlyStopping}

Since the present work focuses on instance segmentation under limited supervision, we introduce a custom early stopping criterion specifically designed to monitor segmentation performance. Rather than relying exclusively on a single aggregate metric, our criterion combines complementary information derived from the validation segmentation loss and the resulting predictions. In particular, it accounts for the evolution of the validation loss during training while also considering Precision and Recall, in order to favour checkpoints that provide a suitable balance between the quality of the segmentation predictions and the detection of relevant objects. The criterion is designed to progressively adapt its monitoring strategy as training evolves, as detailed below.

Since our problem is a multi-class instance-segmentation task, one has to consider \emph{global metrics} of the model from class-wise ones in order to provide an overall assessment of the optimization process. These are taken from the global summary (\texttt{all}) provided by the Ultralytics validation procedure. For notational clarity, we write $P\equiv P_{\mathrm{all}}$ and $R\equiv R_{\mathrm{all}}$ for these global metrics throughout this section. Their precise definitions are given in \Cref{rmk_GlobalSummUltralytics}.

\paragraph{Ultralytics' native early stopping criterion.} The standard Ultralytics training procedure provides an early stopping mechanism based on a validation \emph{fitness score}. For the framework version (namely \href{https://github.com/ultralytics/ultralytics/tree/v8.4.23}{Ultralytics-v8.4.23}) used in the present work, the fitness score is computed from the validation metrics as a weighted combination of Precision (P), Recall (R), $\mathrm{mAP}_{50}$, and $\mathrm{mAP}_{50-95}$:
$$\texttt{fitness} = w_P P + w_R R + w_{50}\,\mathrm{mAP}_{50} + w_{50-95}\,\mathrm{mAP}_{50-95},$$
with weights $(w_P, w_R, w_{50}, w_{50-95})=(0,0,0,1)$ (cf. \href{https://github.com/ultralytics/ultralytics/blob/v8.4.23/ultralytics/utils/metrics.py}{Ultralytics-metrics} and \href{https://github.com/ultralytics/ultralytics/blob/v8.4.23/ultralytics/engine/trainer.py}{Ultralytics-trainer}.). Consequently, the native early stopping mechanism is driven \emph{exclusively} by $\mathrm{mAP}_{50-95}$, selecting the checkpoint associated with the highest validation value of this metric.
\paragraph{Validation segmentation loss.} The training loss for an instance-segmentation task is composed of four terms:
\begin{equation}\label{eq_train_loss}
	\mathcal{L}_{\mathrm{train}} = \lambda_{\mathrm{box}}L_{\mathrm{box}} + \lambda_{\mathrm{seg}}L_{\mathrm{seg}} + \lambda_{\mathrm{cls}}L_{\mathrm{cls}} + \lambda_{\mathrm{dfl}}L_{\mathrm{dfl}},
\end{equation}
where $L_{\mathrm{box}}$, $L_{\mathrm{seg}}$, $L_{\mathrm{cls}}$, and $L_{\mathrm{dfl}}$ denote the bounding-box regression loss, the instance-mask segmentation loss, the classification loss, and the Distribution Focal Loss (DFL), respectively (cf. \href{https://github.com/ultralytics/ultralytics/blob/v8.4.23/ultralytics/utils/loss.py}{Ultralytics-loss}). The coefficients $\lambda_{\mathrm{box}}$, $\lambda_{\mathrm{seg}}$, $\lambda_{\mathrm{cls}}$, and $\lambda_{\mathrm{dfl}}$ control their respective contributions to the total training loss.

In addition to the training loss, the learning procedure provides a validation loss, which is analogous to \Cref{eq_train_loss}:
\begin{equation}\label{eq_val_loss}
	\mathcal{L}_{\mathrm{val}} = \lambda^{\mathrm{val}}_{\mathrm{box}}L^{\mathrm{val}}_{\mathrm{box}} + \lambda^{\mathrm{val}}_{\mathrm{seg}}L^{\mathrm{val}}_{\mathrm{seg}} + \lambda^{\mathrm{val}}_{\mathrm{cls}}L^{\mathrm{val}}_{\mathrm{cls}} + \lambda^{\mathrm{val}}_{\mathrm{dfl}}L^{\mathrm{val}}_{\mathrm{dfl}},
\end{equation}

Particularly, the validation segmentation loss $L_{\mathrm{seg}}^{\mathrm{val}}$ is based on Binary Cross-Entropy (BCE) between the predicted mask logits and the corresponding ground-truth masks within the Ultralytics implementation used in this work (cf. \href{https://github.com/ultralytics/ultralytics/blob/v8.4.23/ultralytics/utils/loss.py}{Ultralytics-loss} for the actual implementation). In the following, we use $L_{\mathrm{seg}}^{\mathrm{val}}$ as a continuous measure of agreement between the predicted and annotated masks, whose evolution provides one of the signals guiding the checkpoint selection procedure.

\paragraph{Composite validation objective.} The validation segmentation loss and the global prediction-level metrics $P$ and $R$ measure complementary aspects of model performance. While $L_{\mathrm{seg}}^{\mathrm{val}}$ provides a continuous measure of agreement between predicted and annotated masks, Precision and Recall evaluate the model's ability to correctly identify annotated instances while limiting spurious detections and missed objects, respectively. Optimising either type of criterion in isolation may therefore favour a different aspect of segmentation performance. This motivates the use of a composite validation objective combining a segmentation-loss term with a detection-performance criterion.

We define the composite validation score used for checkpoint selection as
\begin{equation*}\label{eq_composite_objective}
	\texttt{F}(\theta) := L_{\mathrm{seg}}^{\mathrm{val}}(\theta)\ + \alpha\left[\lambda_P(1-P(\theta))+\lambda_R(1-R(\theta))\right],
\end{equation*}
where $\alpha>0$ controls the relative contribution of the detection-performance criterion, while $\lambda_P,\lambda_R\geq 0$ determine the relative importance assigned to the Precision- and Recall-related error terms, respectively. The quantities $1-P$ and $1-R$ provide complementary indicators of false-positive and false-negative detection errors. Lower values of $\texttt{F}$ therefore favour checkpoints exhibiting both a lower validation segmentation loss and higher Precision and Recall.

\subparagraph{Adaptation to application requirements.} The composite objective can also be adapted to the specific requirements of a given application. For instance, when missed detections are substantially more costly than spurious detections, a larger value of $\lambda_R$ may be appropriate, whereas applications in which false-positive detections are particularly undesirable may motivate a larger value of $\lambda_P$.\footnote{In the present work, we use $\lambda_P=\lambda_R=1$, which assigns equal importance to both types of detection error. This reflects the objectives of the codicological application, in which correctly identifying annotated manuscript elements while limiting spurious detections are considered complementary requirements.}

\paragraph{Checkpoint selection and stopping rule.}
To avoid premature stopping during the initial stages of training, the custom criterion is not evaluated during a predefined warm-up period. After this period, the composite score is computed at each epoch and compared with the best score previously observed, so that at epoch $t$, we put
\begin{equation}\label{eq_composite_objective_t}
    F_t := L_{\mathrm{seg}}^{\mathrm{val}}(\theta)_t + \alpha_t \left[\lambda_P(1-P(\theta)_t) + \lambda_R(1-R(\theta)_t)\right].
\end{equation}

Whenever a lower score is achieved, the corresponding model checkpoint is retained as the best-performing model according to the custom criterion, and the counter of consecutive epochs without improvement is reset. Otherwise, this counter is incremented. Training is stopped when the number of consecutive epochs without improvement reaches the predefined patience value.

\subparagraph{Adaptive weighting through the stagnation factor.} Rather than keeping $\alpha$ fixed throughout training, we allow its value to increase as the optimisation process approaches stagnation.

Let $L_{t-1}^{\star} := \underset{0<j<t}{\min} L_{\mathrm{seg},j}^{\mathrm{val}}$ denote the best validation segmentation loss observed before epoch $t$ (with $L_{0}^{\star} := L_{\mathrm{seg},1}^{\mathrm{val}}$). We define the relative improvement at epoch $t$ as
\begin{equation*}\label{eq_relative_improvement}
    r_t := \frac{L_{t-1}^{\star} - L_{\mathrm{seg},t}^{\mathrm{val}}}{L_{t-1}^{\star} + \epsilon},
\end{equation*}
where $\epsilon > 0$ is introduced to avoid division by zero. The stagnation factor is subsequently defined as
\begin{equation*}\label{eq_stagnation_factor}
    s_t := 1-\max(0,r_t)\in [0,1].
\end{equation*}

This formulation yields a stagnation factor equal to one whenever the validation segmentation loss does not improve upon its previous best value, and decreases proportionally to the relative improvement otherwise. The weight $\alpha_t$ is then updated according to
\begin{equation*}\label{eq_adaptive_alpha}
    \alpha_t := \alpha_{\mathrm{init}}+ \left(\alpha_{\mathrm{max}}-\alpha_{\mathrm{init}}\right)s_t,
\end{equation*}
where $\alpha_{\mathrm{init}}$ and $\alpha_{\mathrm{max}}$ respectively denote the lower and upper bounds of the weighting coefficient\footnote{In the experiments reported here, we use $\alpha_{\mathrm{init}}=0.1$ and $\alpha_{\max}=0.9$.}. Consequently, when the segmentation loss improves, the contribution of precision and recall to the composite score defined in \Cref{eq_composite_objective_t} is reduced. Conversely, when the segmentation loss stagnates or deteriorates relative to its previous best value, the weight increases towards $\alpha_{\mathrm{max}}$, giving greater importance to detection performance.

\section{Experimental Study}\label{sec_ExpStudy}

This section presents the resulting experimental study, covering both the construction and characterization of the annotated dataset as well as the evaluation of the proposed methodology. 

The initial dataset is first described along with the morphology-oriented object taxonomy in \Cref{sec_InitDataset}. 
Then the learning dynamics of the segmentation model is analyzed, followed by its overall performance. 
For the sake of clarity, the analyses presented along \Cref{sec_TrainDynamics} and \Cref{sec_ModelPerformance} are restricted to the model output at the end of the IDA \emph{Phase III}. This model provides a representative example of the training behavior observed throughout the iterative learning process (while avoiding unnecessary repetition of similar learning curves for the previous phases). The influence of the successive IDA phases is instead investigated separately in \Cref{sec_ImpactAugStrategy}, where the models obtained after each augmentation phase are compared quantitatively in terms of both training dynamics and final detection performance.

\subsection{Construction of the Initial Annotated Dataset}\label{sec_InitDataset}

The initial dataset is constructed by selecting a small number of representative pages from a variety of medieval manuscripts belonging to different domains, including legal, literary, scientific and liturgical sources. This heterogeneous selection is intended to expose the detector to a broad range of layouts, writing styles and graphical structures during training. All selected pages are manually annotated by experts. We refer to \Cref{appen_AnnotProtocol} for more details about our annotation protocol. Furthermore, no image preprocessing is performed prior to annotation. The original digitized images are used directly throughout the entire workflow in order to evaluate the proposed methodology under realistic acquisition conditions.

The resulting initial annotated dataset intentionally remains very small, comprising only 27 annotated folios distributed across 22 scanned images. 
In the application considered in this study (cf. \Cref{sec_Application}), the corpus comprises 1373 folios. Rather than representing a limitation, this setting constitutes the central motivation for the present IDA strategy, whose objective is precisely to construct a sufficiently large and diverse final training dataset starting from such a small (but realistic!) amount of annotated data.

\paragraph{Morphology-Oriented Object Taxonomy.}\label{sec_ObjectTaxonomy} The object taxonomy is designed according to morphological and spatial criteria rather than purely historical or semantic distinctions. This choice reflects the fact that object detection models rely primarily on visual appearance and geometric regularities, whereas many codicological distinctions require contextual or semantic interpretation that cannot be inferred reliably from the image alone. Accordingly, the proposed taxonomy focuses on observable structural characteristics, leaving semantic interpretation to subsequent stages of the codicological analysis.

The taxonomy comprises 18 codicological object classes covering the main textual, decorative, reference and administrative elements encountered in medieval manuscripts:

\begin{center}
\begin{tabular}{llll}
	\texttt{chapter\_no} & \texttt{foot\_note} & \texttt{image} & \texttt{initial}\\ 
	\texttt{initial\_decor} & \texttt{interlinear\_note} & \texttt{letter\_tail} & \texttt{main\_text} \\
	\texttt{manicule} & \texttt{marginal\_annotation} & \texttt{marginal\_note} & *\texttt{page} \\
	\texttt{page\_no} & \texttt{pilcrow} & \texttt{ref\_brace} & \texttt{ref\_mark}\\ 
	\texttt{rubric} & \texttt{stamp} & \texttt{symbol} &
\end{tabular}
\end{center}

An additional auxiliary class, \texttt{page}, is introduced to segment the page surface within each digitized image. This provides a spatial reference for subsequent codicological analyses, particularly when processing double-page images and computing page-level or folio-level statistics. Although not a codicological object class in itself, \texttt{page} provides useful structural information that can support the interpretation and post-processing of the model's predictions (cf. \Cref{sec_Application}).

The definition of these object classes relies on a \emph{morphological class splitting strategy}, whereby visually heterogeneous categories are divided into more homogeneous classes to reduce intra-class variability and facilitate model training (cf. \cite{Liu2020ObjectDetectionSurvey}, \cite{OhnBar2014VisualSubcategories}).

For instance, enlarged capital letters and richly decorated initials (characterised by larger dimensions, more complex internal structures and greater colour variability) are distinguished as \texttt{initial} and \texttt{initial\_decor}, respectively. 
Similarly, glosses and marginalia are represented through four morphologically defined classes: \texttt{marginal\_annotation}, \texttt{marginal\_note}, \texttt{foot\_note} and \texttt{interlinear\_note}. This distinction is based primarily on their spatial distribution rather than their semantic interpretation. Interlinear annotations are annotated as independent instances according to their visible geometry, even when several neighbouring annotations form a coherent commentary.
Finally, \texttt{ref\_brace} and \texttt{ref\_mark} are distinguished according to their geometric characteristics. Reference braces typically extend alongside several text lines, whereas reference marks consist of smaller symbols located within the text or adjacent to marginal annotations.

\subsection{Training and Learning Dynamics}\label{sec_TrainDynamics}

\subsubsection{Training Behaviour}\label{sec_TrainBehaviour}

\begin{figure}[H]
    \centering
    \begin{minipage}[c]{0.47\textwidth}
		The evolution of the training and validation losses is shown in \Cref{fig_LossEvolutionPhase1}. The plots show the bounding box regression losses and the segmentation losses over 108 training epochs. Here, we have 
		\begin{equation*}
			L_{\mathrm{box}} \equiv \texttt{train/box\_loss},\ L^{\mathrm{val}}_{\mathrm{box}} \equiv \texttt{val/box\_loss},
		\end{equation*}
		\begin{equation*}
			L_{\mathrm{seg}} \equiv \texttt{train/seg\_loss},\ L^{\mathrm{val}}_{\mathrm{seg}} \equiv \texttt{val/seg\_loss},
		\end{equation*} 
		according to \Cref{eq_train_loss} and \Cref{eq_val_loss}. This training process incorporates the proposed early stopping mechanism as defined in \Cref{sec_EarlyStopping} (in terms of the composite objective \Cref{eq_composite_objective_t}) with a patience parameter set to 10. This results in an automatic stopping of the training at epoch 98.
		
		Both the bounding box regression loss (box loss) and the segmentation loss decrease sharply along the first training epochs, followed by a more gradual slow down until the end. 
        Importantly, the training and validation curves exhibit the same decreasing trend throughout the entire optimization process, with no apparent overfitting (which would result in an increase of the validation curves). 
        %
        %
        Furthermore, the smooth evolution of the losses (without strong oscillations) suggests that the optimization process remains stable at this scale.
    \end{minipage}
    \hfill
    \begin{minipage}[c]{0.48\textwidth}
        \centering
        \includegraphics[width=0.9\textwidth]{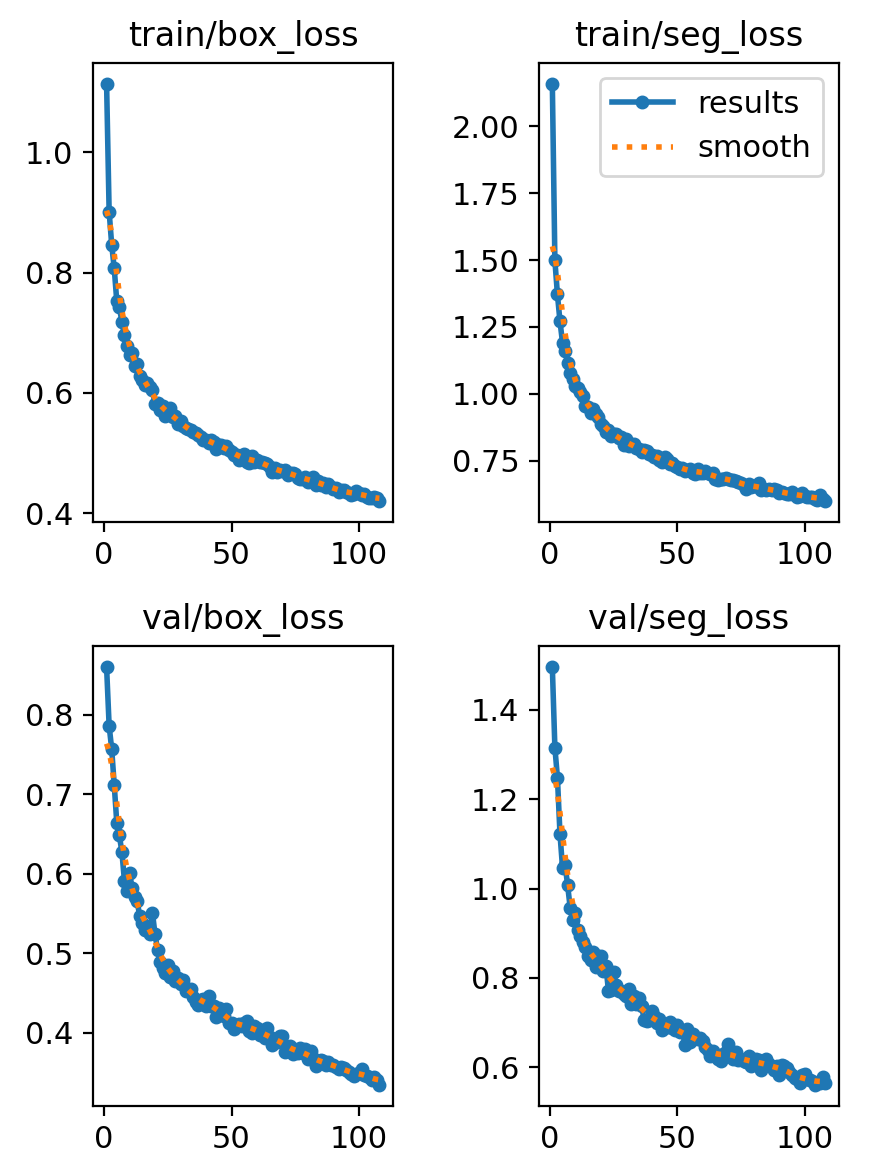}
        \caption{\small \textit{Evolution of the training and validation losses during model training (Phase III model).}}
        \label{fig_LossEvolutionPhase1}
    \end{minipage}
\end{figure}

\newpage
\begin{figure}[H]
    \centering
    \begin{minipage}[c]{0.62\textwidth}
		\centering
		\includegraphics[width=0.9\textwidth]{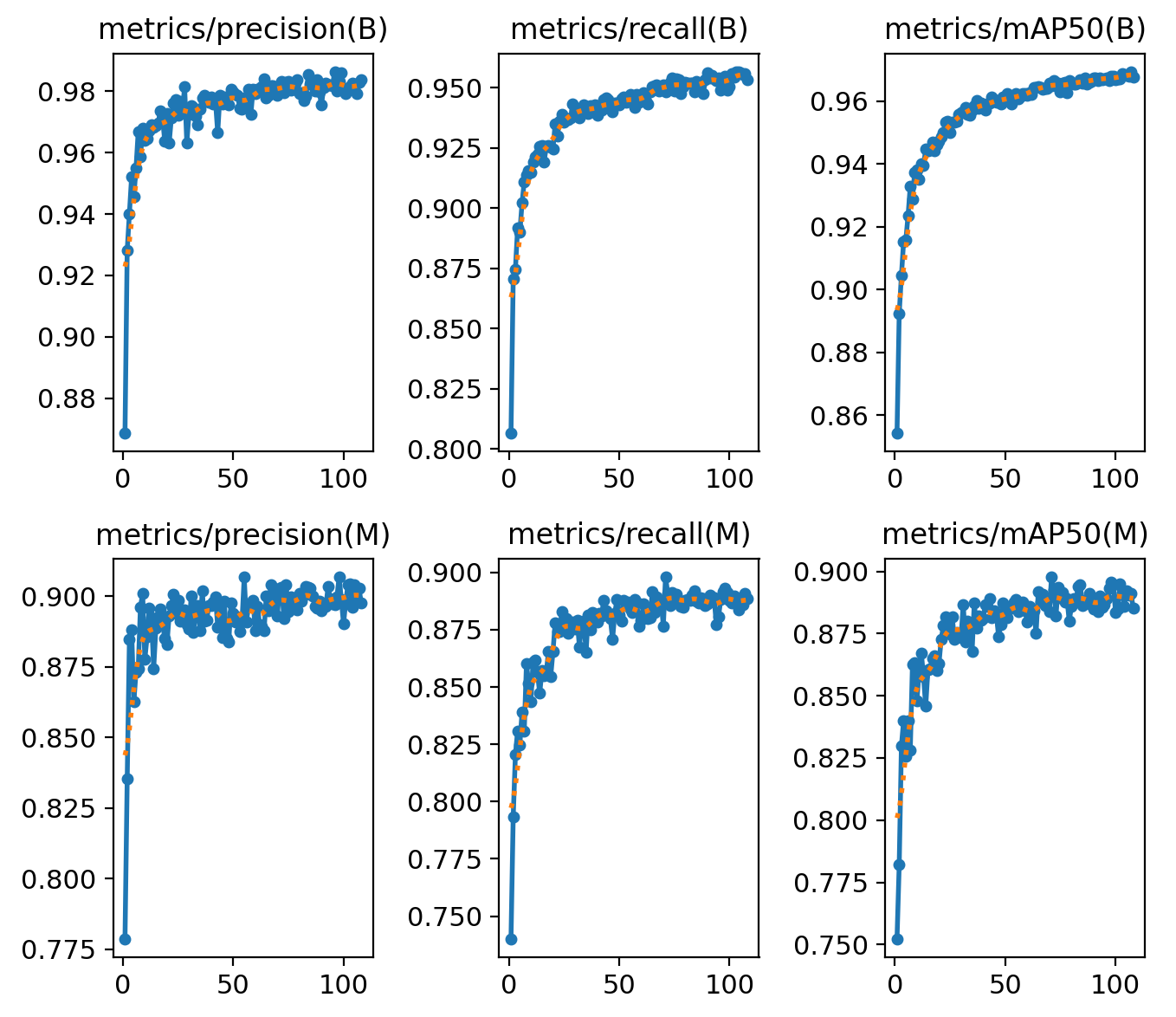}
		
		\caption{\small \textit{Evolution of the model performance metrics during training (Phase III model). Precision, Recall, and $\mathrm{mAP}_{50}$ are reported for both bounding box detection (B) and mask segmentation (M).}}
		\label{fig_MetricsEvolutionPhase1}
    \end{minipage}
    \hfill
    \begin{minipage}[c]{0.35\textwidth}
		From \Cref{fig_LossEvolutionPhase1}, one could worry about the fact that the validation curves still decrease fast at the stopping iteration/epoch, suggesting a potential bad specification of the automatic stopping iteration.
		However \Cref{fig_MetricsEvolutionPhase1} illustrates the evolution of the main evaluation metrics for both object detection and instance segmentation along the training process. 
		Precision and recall increase rapidly during approximately the first 20-30 epochs, indicating that the model quickly learns discriminative representations of the paratextual elements. After this initial learning phase, all metrics continue to improve at a slower rate before reaching a \emph{plateau}, suggesting that only marginal performance gains are obtained during the final training epochs (i.e. after the stopping epoch) while increasing the risk of overfitting.
    \end{minipage}
\end{figure}

\begin{figure}[H]
    \centering
    \begin{minipage}[t]{0.45\textwidth}
		\begin{table}[H]
		\centering
		\caption{\small\textit{Specific metric values for the Phase III model for both bounding box detection (B) and mask segmentation (M) at the stopping epoch.}}\label{tab_MetricValuesPhase1}
		\renewcommand{\arraystretch}{1.15}
		\begin{tabular}{ccc}
			\toprule

			\textbf{Metric} & \textbf{(B)-value} & \textbf{(M)-value}\\
			\midrule

			Precision & 0.9832 & 0.9068 \\
			\midrule

			Recall & 0.9547 & 0.8931 \\
			\midrule

			$\mathrm{mAP}_{50}$ & 0.9679 & 0.89555 \\
			\midrule

			$\mathrm{mAP}_{50-95}$ & 0.8938 & 0.667 \\

			\bottomrule
		\end{tabular}
		\end{table}
    \end{minipage}
    \hfill
    \begin{minipage}[t]{0.5\textwidth}
		\Cref{tab_MetricValuesPhase1} gathers the explicit values for the main metrics, both for object detection and instance segmentation, at the stopping epoch.\footnotemark

		The results for object detection based on bounding boxes (B) indicate excellent localization performances across a wide range of Intersection over Union (IoU) thresholds. The segmentation metrics (M) exhibit a similar learning trend, although their final values are consistently lower than those obtained for bounding box detection. This behavior is expected, as pixel-wise instance segmentation is inherently more challenging than object localization. Specfically to our study, this can be attributed to the high morphological variability of medieval manuscripts, as well as to degradation artifacts, irregular layouts, and the often ambiguous contours of handwritten paratextual components.
    \end{minipage}
\end{figure}
\footnotetext{Taken from the global summary (\texttt{all}) provided by the Ultralytics validation procedure.}

\subsubsection{Learning Curves for assessing the segmentation performances}

\begin{figure}[H]
    \centering
    \includegraphics[width=\textwidth]{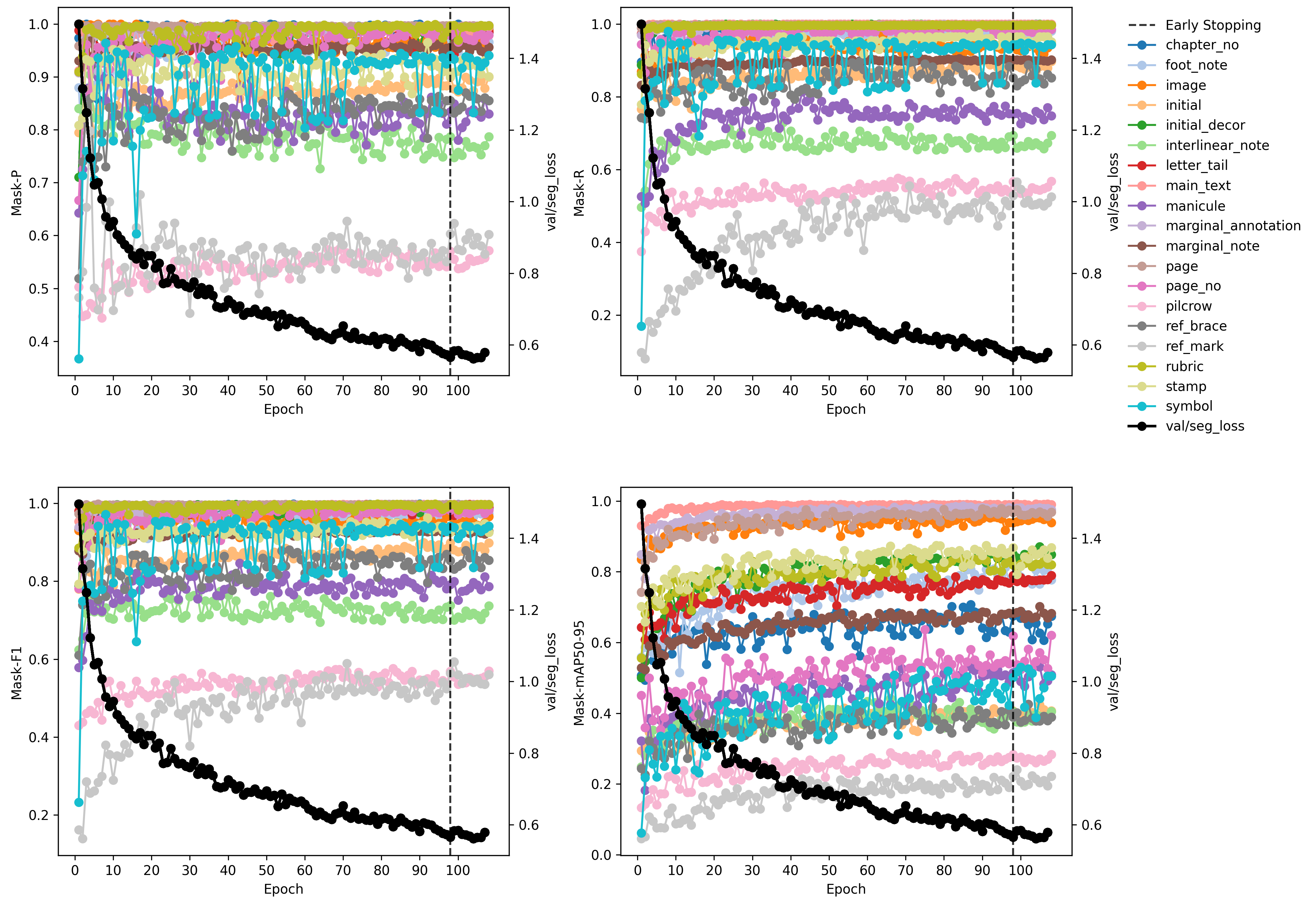}
    
	\caption{\small \textit{Evolution of the segmentation performance for each object class throughout training (Phase III model). The validation segmentation loss (\texttt{val/seg\_loss}, black curve, right axis) is superimposed to illustrate the relationship between optimization and segmentation performance. The vertical dashed line indicates the epoch at which early stopping was triggered. Notice that this point coincides with the onset of the plateau exhibited by both the loss functions and the validation metrics, providing empirical support for the stopping strategy introduced in \Cref{sec_EarlyStopping}.}}
    \label{fig_LearningEvolutionPhase1}
\end{figure}

\Cref{fig_LearningEvolutionPhase1} presents the evolution of the segmentation performance for each object class along the training. Four complementary metrics are reported, namely Mask Precision, Mask Recall, Mask F1-score and Mask $\mathrm{mAP}_{50-95}$, together with the validation segmentation loss. 

Overall, the results reveal a consistent learning process across classes, characterized by a rapid improvement during the initial training epochs followed by a progressive stabilization as the validation loss decreases.
Most classes enjoy a sharp improvement in their segmentation performances along approximately the first 15-20 epochs, coinciding with the period of greatest reduction of the validation loss value. 
Thereafter, performance improvements become progressively weaker, suggesting that the DNN has learned the most discriminative features and is approaching convergence (or at least a stable behavior).

A clear distinction emerges between visually discriminative classes and morphologically challenging ones. 
\sloppy
On the one hand, classes such as \texttt{image}, \texttt{initial}, \texttt{initial\_decor}, \texttt{letter\_tail}, \texttt{main\_text}, \texttt{marginal\_annotation}, \texttt{marginal\_note}, \texttt{page}, \texttt{rubric}, and \texttt{stamp} rapidly achieve precision, recall, and F1-scores close to or above 0.9, indicating that these classes can be reliably segmented. Moreover, classes such as \texttt{image}, \texttt{main\_text}, \texttt{marginal\_annotation}, and \texttt{page} exhibit Mask $\mathrm{mAP}_{50-95}$ values consistently high, demonstrating robust localization accuracy under increasingly strict Intersection over Union (IoU) thresholds.
On the other hand, classes including \texttt{interlinear\_note}, \texttt{manicule}, \texttt{page\_no}, \texttt{pilcrow}, \texttt{ref\_brace}, \texttt{ref\_mark}, \texttt{symbol} exhibit lower and more variable performance throughout training. These fluctuations are especially obvious in terms of precision and recall, where occasional drops are observed even after the overall convergence of the model.

These differences are consistent with the intrinsic characteristics of the dataset. Large and visually distinctive objects converge rapidly, whereas small, infrequent, or morphologically heterogeneous elements require substantially more training and exhibit a higher variability (cf. \Cref{rmk_mAP5095}). This behaviour further justifies the progressive augmentation strategy introduced in \Cref{sec_AugStrategy}, whose objective is precisely to improve the representation of these difficult classes. Moreover, this situation is also consistent with the class imbalance and ambiguous visual boundaries typically encountered in historical document analysis.

\subsection{Model Performance}\label{sec_ModelPerformance}

This section evaluates the detection and segmentation capabilities of the proposed model through a global performance assessment. Complementary class-wise analyses provide further insight into its behaviour across different object categories. These analyses are presented in \Cref{appen_ClassWiseAnalysis}.

\begin{figure}[H]
    \centering
    \includegraphics[width=0.8\textwidth]{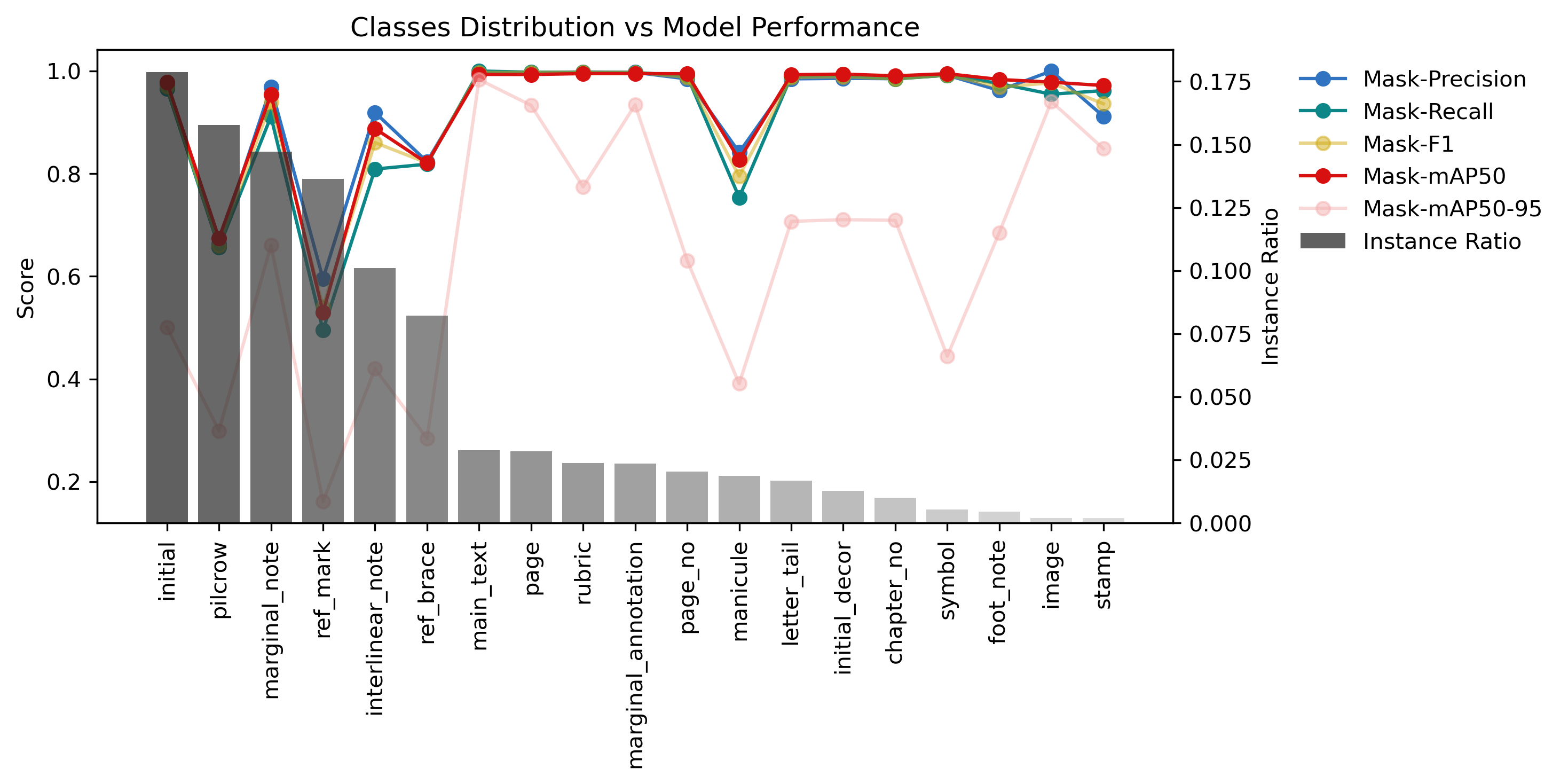}

    \caption{\small\textit{Relationship between class distribution and segmentation performance (Phase III model). The bar chart represents the relative frequency of each object class in the training dataset (instance ratio, right axis), while the overlaid curves report the corresponding segmentation metrics scores obtained on the validation set (reported at the confidence threshold $\texttt{conf}=0.1$}).}
    \label{fig_GlobalPerfomConfPhase3}
\end{figure}

\paragraph{Performance across object classes.} \Cref{fig_GlobalPerfomConfPhase3} compares the segmentation performance achieved for each object class with its relative frequency in the training dataset. Overall, the proposed model attains high performance across most classes despite the pronounced class imbalance. Precision, Recall, F1-score, and $\mathrm{mAP}_{50}$ remain close to one for the majority of the classes, indicating that the network successfully learns robust representations even from relatively scarce examples.

Interestingly, the relationship between class frequency and segmentation performance is not purely linear. While frequent classes such as \texttt{initial}, and \texttt{marginal\_note} achieve near-perfect results, several comparatively rare classes, including \texttt{main\_text}, \texttt{rubric}, and \texttt{chapter\_no}, are also segmented with high accuracy. This observation suggests that visual distinctiveness and structural consistency are at least as important as the number of available training instances.

Conversely, classes such as \texttt{interlinear\_note}, \texttt{manicule}, \texttt{pilcrow}, \texttt{ref\_brace}, and \texttt{ref\_mark} consistently obtain lower scores, particularly in terms of $\mathrm{mAP}_{50-95}$. These elements are often intrinsically challenging to detect and segment, as they tend to be small, visually heterogeneous, or weakly contrasted with the surrounding manuscript content, making accurate boundary delineation substantially more difficult. The comparatively lower performance of these classes is consistently observed across all the performance curves considered in the analysis.

\begin{figure}[H]
    \centering
    \includegraphics[width=1.1\textwidth]{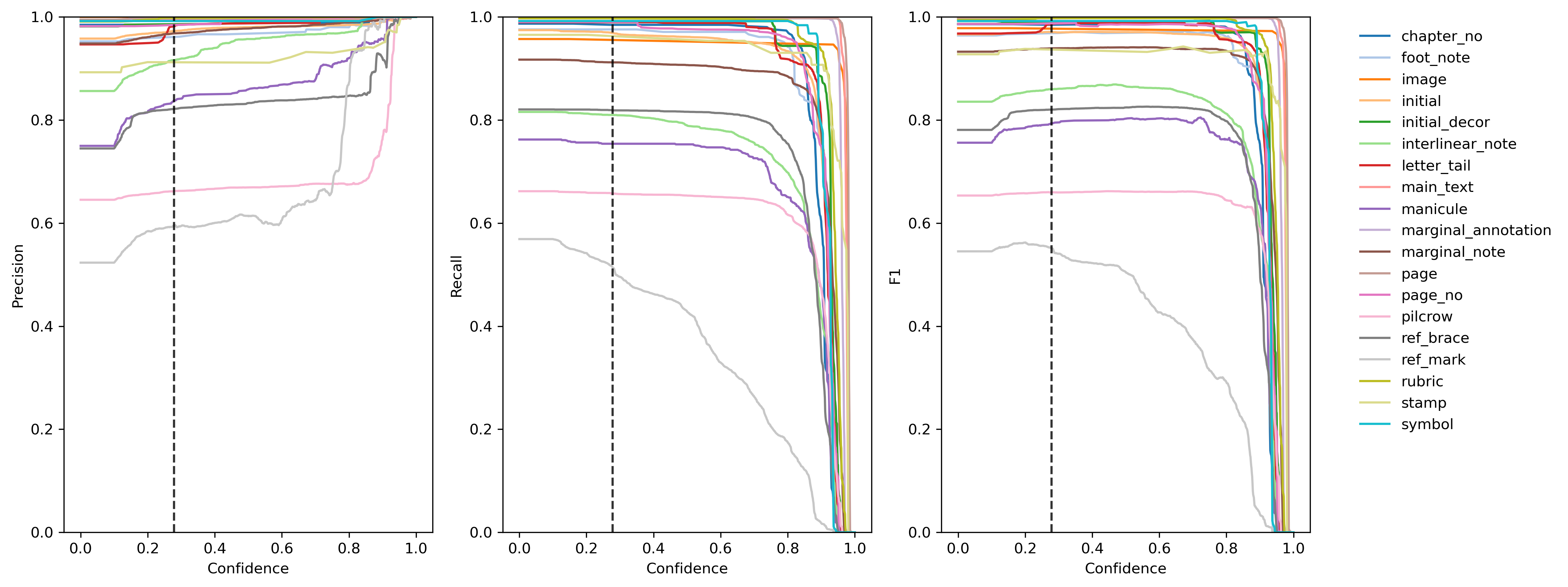}

    \caption{\small\textit{Validation segmentation metrics as a function of the confidence threshold for each object class (Phase III model). The vertical dashed line indicates a global operating confidence threshold.}}
    \label{fig_GlobalPerfomConfsPhase3}
\end{figure}

\paragraph{Sensitivity to the confidence threshold.} \Cref{fig_GlobalPerfomConfsPhase3} analyses the influence of the confidence threshold on the segmentation performance of each object class. Each predicted instance is assigned a \emph{confidence score} between 0 and 1, reflecting the model's classification score for that prediction. The confidence threshold specifies the minimum score required for a predicted instance to be retained during inference (see \Cref{eq_confidence_score} in \Cref{appen_PerformMetrics} for its precise definition). As expected, increasing this threshold progressively improves Precision while reducing Recall, reflecting the classical trade-off between false positive and false negative detections. Consequently, the F1-score reaches its maximum at an intermediate confidence level that provides the best compromise between both quantities.

\newpage

A global operating threshold is automatically selected as

$$\operatorname*{arg\,max}_{\texttt{conf}}\frac{1}{K}\overset{K}{\sum_{i=1}}\mathrm{F1}_i(\texttt{conf}),$$

where $K$ denotes the total number of object classes. Around this optimum, most classes exhibit relatively stable Precision, Recall, and F1-score values, indicating that the proposed model is well calibrated and remains robust to moderate variations of the confidence threshold. In contrast, the curves corresponding to \texttt{interlinear\_note}, \texttt{manicule}, \texttt{pilcrow}, \texttt{ref\_brace}, and \texttt{ref\_mark} remain consistently below those of the remaining classes over the entire confidence range.

\begin{figure}[H]
    \centering
    \includegraphics[width=0.75\textwidth]{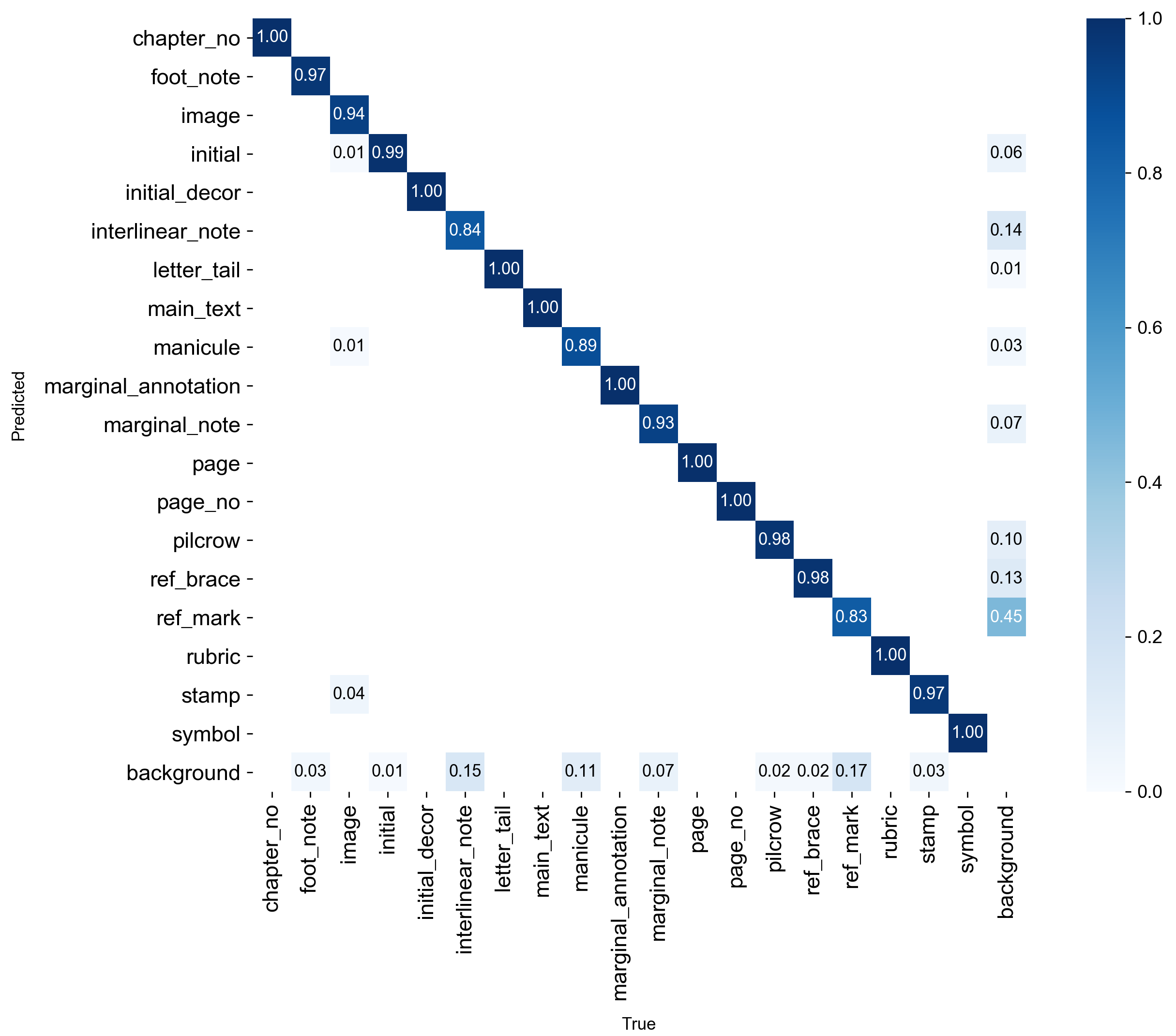}

    \caption{\small\textit{Normalized confusion matrix of the Phase III segmentation model. Columns correspond to ground-truth labels and rows to predicted labels. Values on the main diagonal represent correctly classified detections, whereas off-diagonal entries indicate class confusions. The auxiliary background row and column are included for evaluation purposes: the last row corresponds to false negatives (ground-truth objects that were not detected), while the last column represents false positives (detections with no matching ground-truth object). Results are reported at the confidence threshold $\texttt{conf}=0.1$.}}
    \label{fig_NormConfMatrixPhase3}
\end{figure}

\newpage
\paragraph{Analysis of prediction errors.} The normalized confusion matrix shown in \Cref{fig_NormConfMatrixPhase3} provides additional insight into the nature of the remaining prediction errors.

The strong concentration of values along the main diagonal demonstrates that, once detected, paratextual elements are almost always assigned to the correct object category. Consequently, inter-class confusion represents only a minor source of error, and the proposed model exhibits excellent discriminative capability across the different object classes. 
Instead, the dominant error sources correspond to missed detections and false positives. The class \texttt{ref\_mark} illustrates this behaviour particularly well: a substantial fraction of annotated instances remains undetected, whereas comparatively few detections are confused with other classes. Similar observations hold, although to a lesser extent, for \texttt{manicule}, \texttt{pilcrow} and \texttt{interlinear\_note}.

\subsection{Comparison between Augmentation Phases}\label{sec_ImpactAugStrategy}

This subsection investigates the contribution of each phase of the proposed IDA strategy by comparing the training dynamics and the final segmentation performance of the resulting models. A complementary class-wise analysis of the impact of progressive augmentation on representative object categories is provided in \Cref{appen_EvolutionRepresentativeClasses}.

\newpage
\paragraph{Evolution of the Training Process.}

\begin{figure}[H]
\begin{minipage}[c]{0.6\textwidth}
	\centering
	\includegraphics[width=\linewidth]{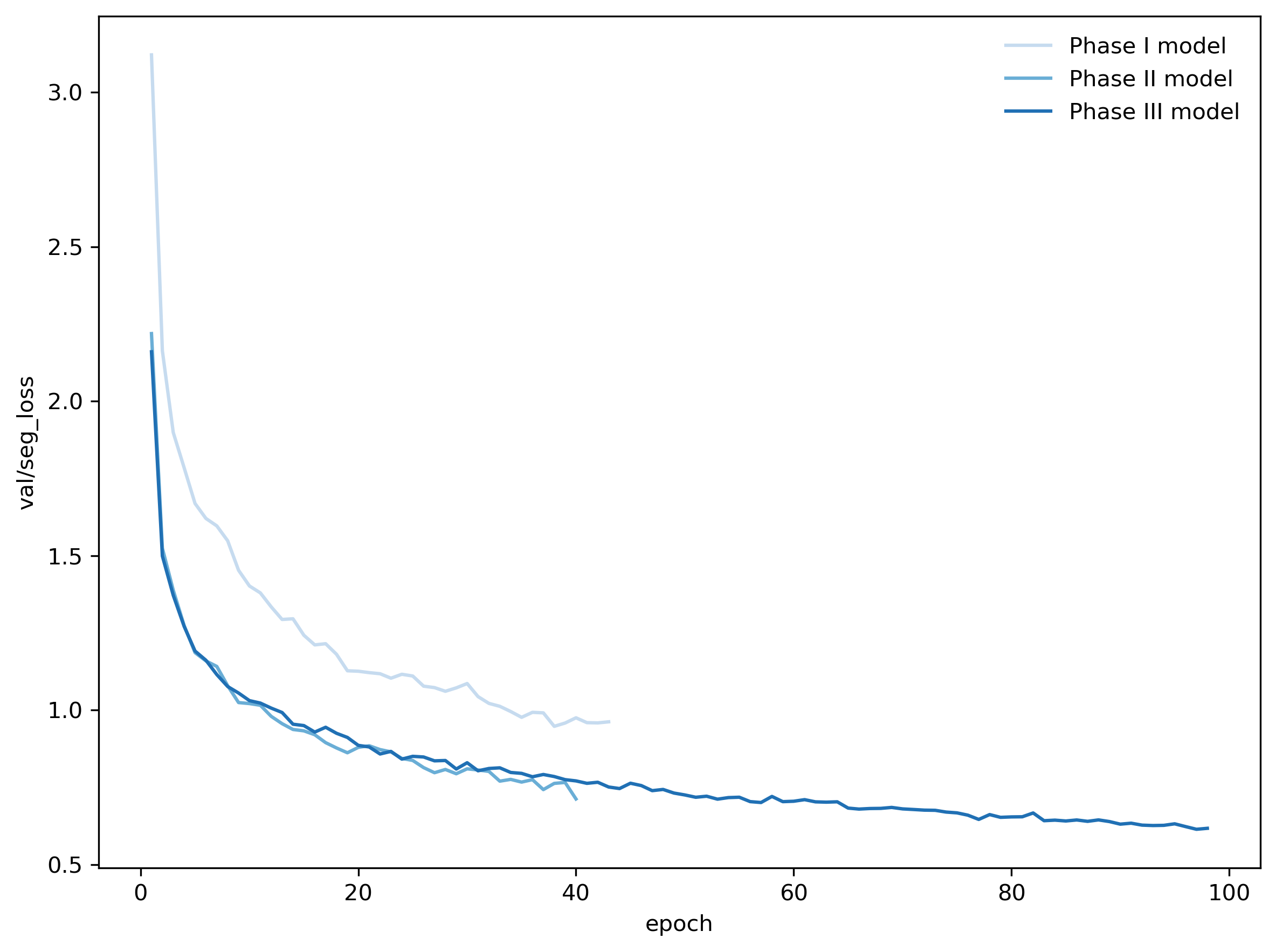}
	\caption{\small\textit{Comparison of validation segmentation loss curves across the phases of the progressive augmentation strategy.}\label{fig.comparison.learning.perf.phases}}
\end{minipage}
\hfill
\begin{minipage}[c]{0.35\textwidth}
	The evolution of the validation segmentation loss across the three training phases provides evidence of the progressive benefit of the proposed IDA strategy. Phase I (light blue curve) already substantially reduces the loss. 
    The diversity-driven expansion introduced in Phase II leads to a markedly lower loss (the corresponding curve is uniformly shifted downwards).  
    Phase III further improves the results by allowing to reach a lower loss value than the one reached at the end of Phase II. 
    Interestingly, the Phase III model continues to improve over a substantially longer training trajectory rather than reaching an early plateau. 
    The smooth evolution of the validation loss also suggests that this additional variability does not introduce substantial instability into the training process.
\end{minipage}
\end{figure}

\Cref{fig.comparison.learning.perf.phases} displays the validation segmentation loss values along the training process for the three phases.
Overall, the loss curves successively improve at each phase of the IDA strategy. 

\paragraph{Evolution of the segmentation Model Performance}

The final segmentation performance further supports the progressive benefit of the proposed IDA strategy.

\begin{figure}[H]
\begin{minipage}[c]{0.35\textwidth}
	 While Mask F1 and Mask $\mathrm{mAP}_{50}$ remain consistently high ($\approx 0.9$) across the three phases, Mask $\mathrm{mAP}_{50-95}$ exhibits a clearer and progressive improvement. This suggests that the successive augmentation phases have a limited effect on the overall precision-recall balance, which is already strong after Phase I, but progressively improve the spatial accuracy of the predicted masks. In particular, the increase in Mask $\mathrm{mAP}_{50-95}$ indicates that the additional visual diversity introduced in the later phases translates into more accurate segmentation across stricter IoU thresholds. Together with the decreasing validation segmentation loss, these results support the effectiveness of the progressive IDA strategy in improving the quality of the resulting segmentation outputs.
\end{minipage}
\hfill
\begin{minipage}[c]{0.6\textwidth}
	\centering
	\includegraphics[width=\linewidth]{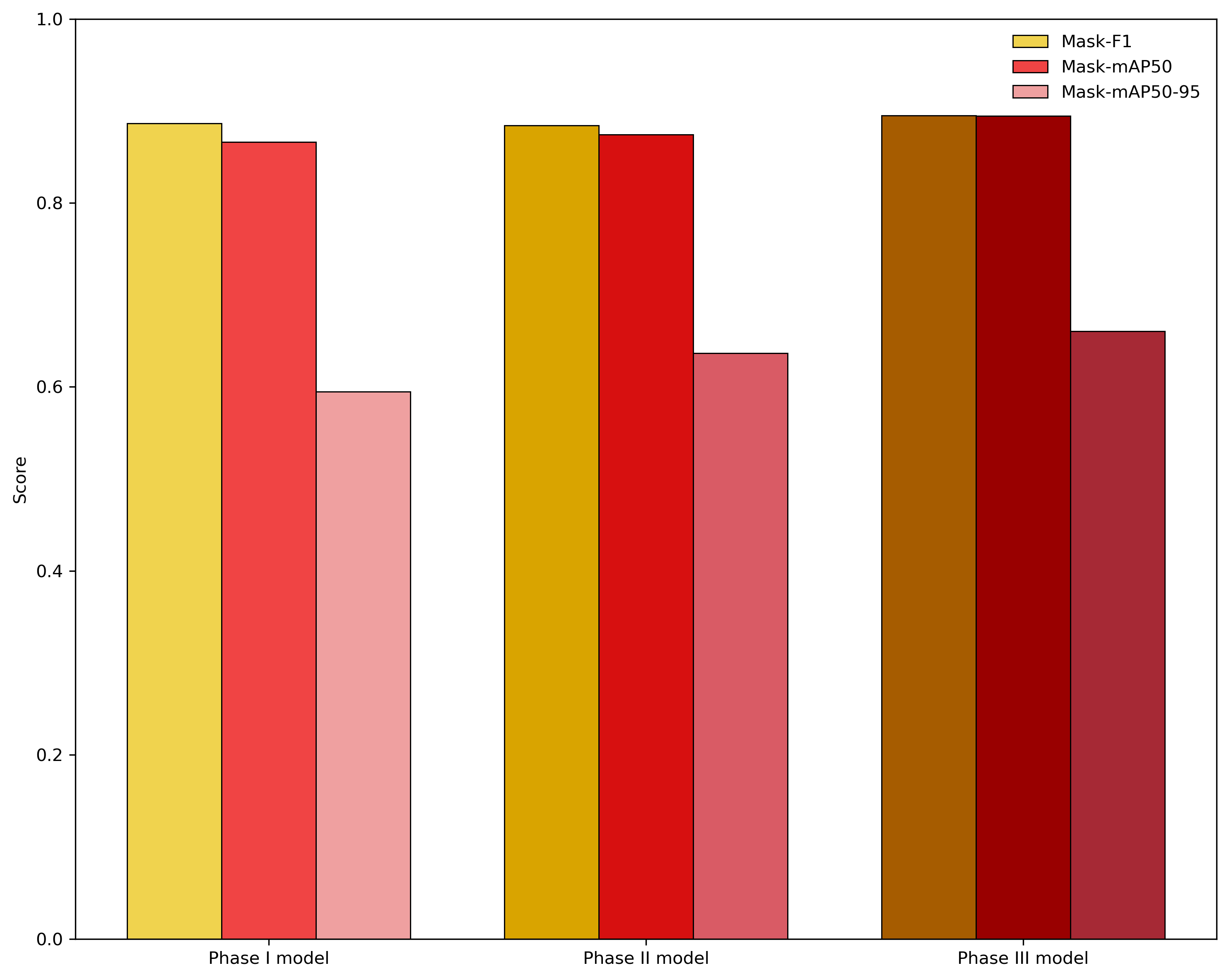}
	\caption{\small\textit{Comparison of the segmentation F1, $\mathrm{mAP}_{50}$, and $\mathrm{mAP}_{50-95}$ scores across the phases of the progressive augmentation strategy. The values are taken from the global summary (\texttt{all}) provided by the Ultralytics validation procedure.}}
\end{minipage}
\end{figure}

\section{Application to Medieval Legal Manuscripts}\label{sec_Application}

To illustrate the applicability of the proposed methodology, we consider a corpus made of \emph{legal} documents. The taxonomy introduced in \Cref{sec_ObjectTaxonomy} encompasses the vast majority of the paratextual elements relevant to the codicological analysis of the legal manuscripts considered here.
It is important to emphasize that the manuscript corpora analysed in this section are entirely distinct from the annotated datasets used for training (cf. \Cref{sec_InitDataset}). Indeed, the legal corpora constitutes an independent collection on which the trained model resultng from the IDA strategy is finally deployed. None of the legal documents considered at the present step were used along the annotation, augmentation, or training stages, which ensures a strict separation between model development and its practical application.

\paragraph{Description of the corpus.} The collection of manuscripts considered in \Cref{tab_LawCorpus} comprises a large collection of digitized pages exhibiting substantial variability in layout, handwriting styles, decorative elements, marginal annotations, and preservation conditions. This diversity provides a realistic testbed for evaluating the robustness and generalization ability of the proposed pipeline.

\begin{table}[H]
\centering
\scriptsize
\caption{\emph{\emph{Law-Corpus}: Medieval legal manuscript corpus used for the experimental evaluation.}}
\label{tab_LawCorpus}
\renewcommand{\arraystretch}{1.15}
\begin{tabular}{l l c c c}
	\toprule
	
	\multicolumn{1}{c}{\textbf{Manuscript}} &
	\multicolumn{1}{c}{\textbf{Repository}} &
	\textbf{Year} &
	\textbf{No. Folios} &
	\textbf{Colour/B\&W} \\
	\midrule

	\textit{Fuero\_Real\_Chanci}& Archivo de la Real Chancillería, Valladolid & 1255 & 22 & Colour \\
	
	\textit{Fuero\_Real\_UCM\_BH\_MSS\_345}& Biblioteca Histórica “Marqués de Valdecilla” (UCM), Madrid & 1255 & 182 & Colour \\

	\textit{Fuero\_Real\_BNE\_7798}& BNE, Madrid & 1255 & 162 & Colour \\

	\textit{Fuero\_Real\_Philadelphie\_Lewis\_E\_245}& Free Library of Philadelphia, Philadelphia & 1255 & 184 & Colour \\

	\textit{OA\_1351\_BNE\_Res\_9}& BNE, Madrid & 1351 & 87 & Colour \\

	\textit{OA\_1351\_BNE\_Vitr\_15\_7}& BNE, Madrid & 1351 & 68 & Colour \\

	\textit{Escorial\_1351\_z\_iii\_9}& RBME, El Escorial & 1351 & 131 & Colour \\

	\textit{Escorial\_y\_ii\_7}& RBME, El Escorial & 1348 & 192 & Colour \\

	\textit{OA\_1351\_bne\_19438}& BNE, Madrid & 1351 & 76 & Colour \\

	\textit{OA\_1351\_BNE\_6406}& BNE, Madrid & 1351 & 79 & Colour \\

	\textit{OA\_1351\_Salamanca\_2049}& Biblioteca General Histórica (USAL), Salamanca  & 1351 & 56 & Colour \\

	\textit{1351\_P7\_RAH\_9\_5633}& Real Academia de la Historia, Madrid & 1351 & 134 & Colour \\

	\bottomrule
\end{tabular}
\end{table}

\begin{figure}[H]
\centering
\textbf{The \texttt{marginal\_note} class}
\vspace{0.2cm}

	\begin{subfigure}[t]{0.48\textwidth}
		\centering
		\includegraphics[width=0.8\linewidth]{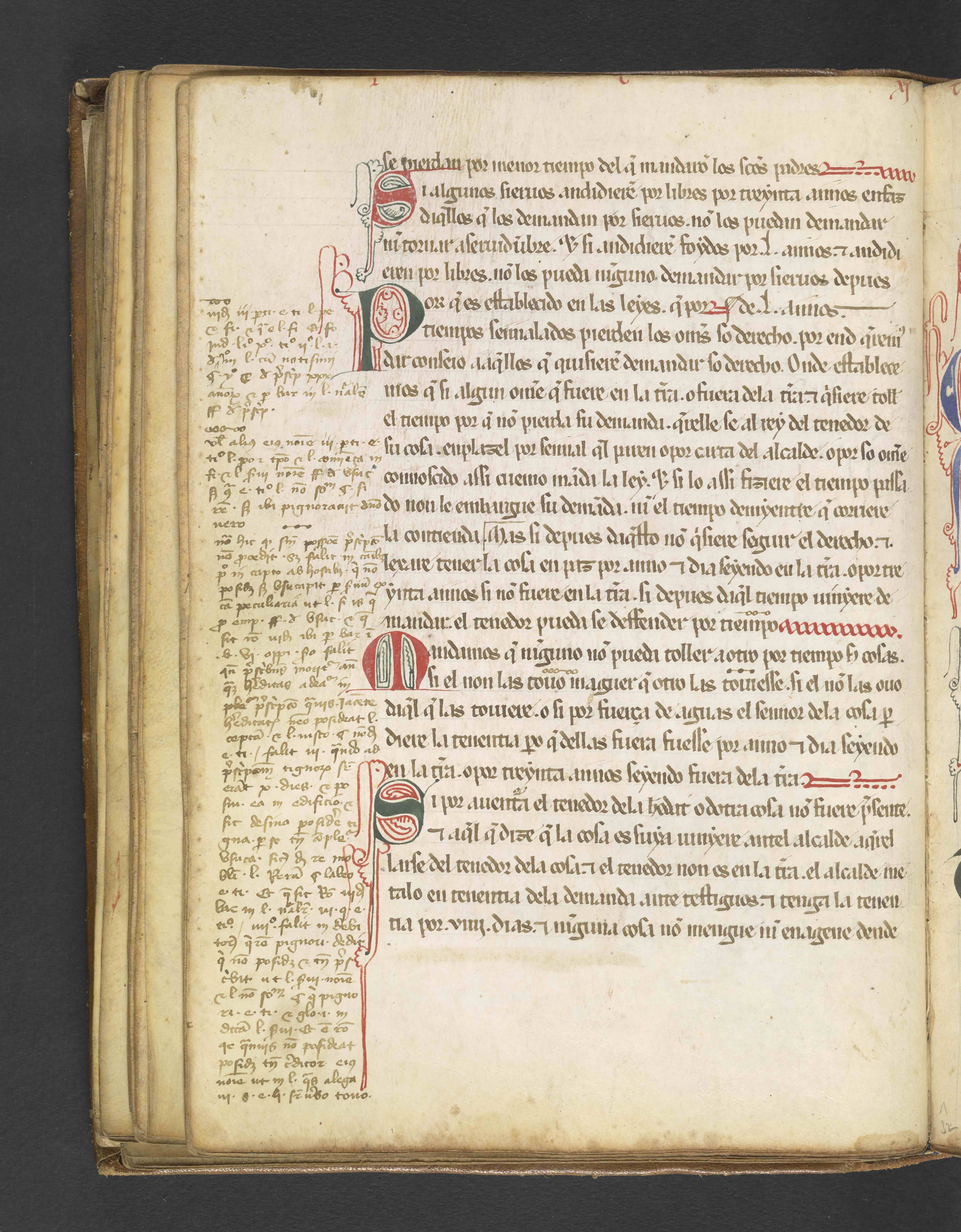}
		\caption{\small\textit{Original image}}\label{fig_FueroRealLewis67}
	\end{subfigure}
	\hfill
	\begin{subfigure}[t]{0.48\textwidth}
		\centering
		\includegraphics[width=0.8\linewidth]{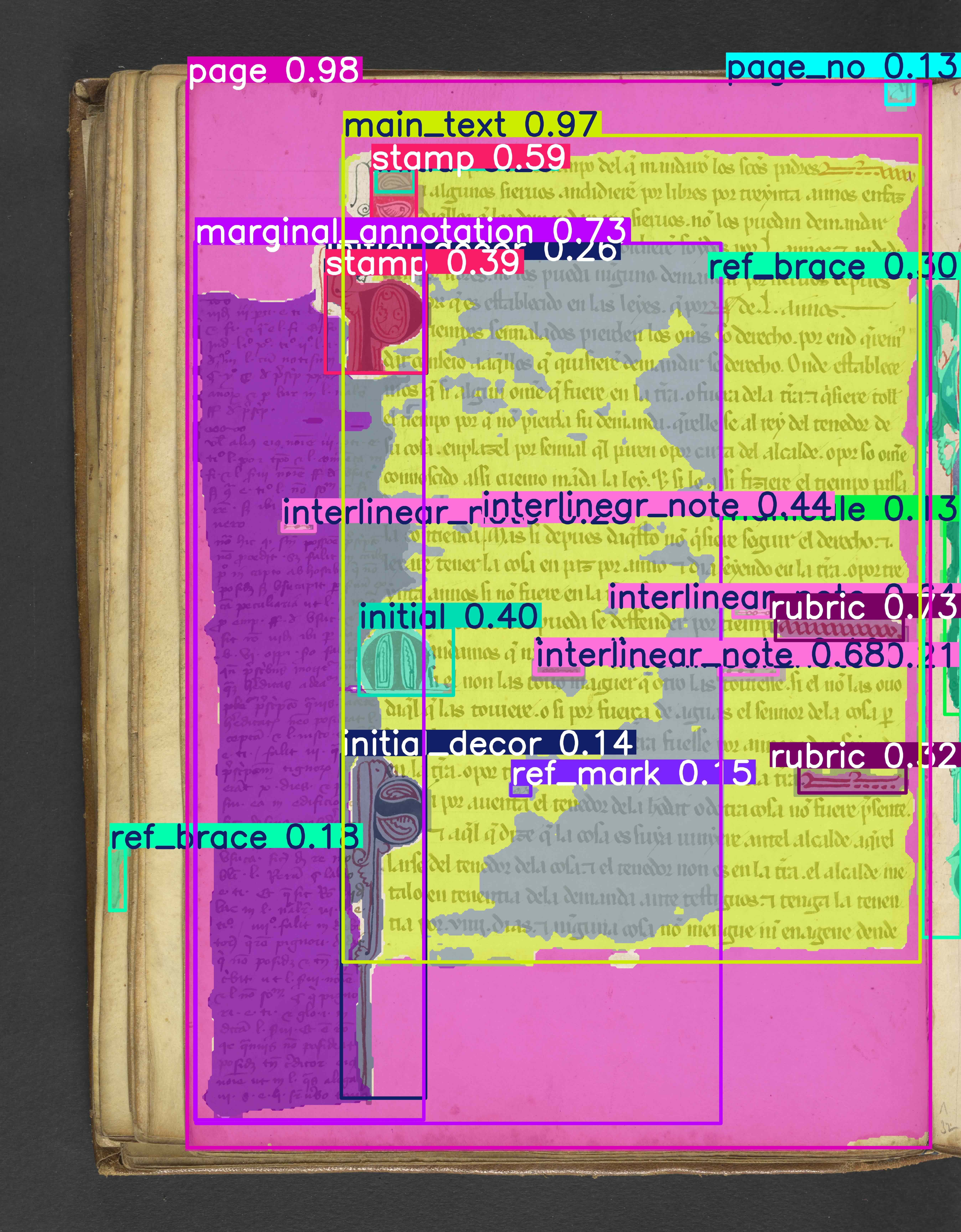}
		\caption{\small\textit{Phase III Model's annotated image}}\label{fig_FueroRealLewis67_annotated}
	\end{subfigure}
	\vspace{0.5cm}

	\begin{subfigure}[t]{0.48\textwidth}
		\centering
		\includegraphics[width=0.8\linewidth]{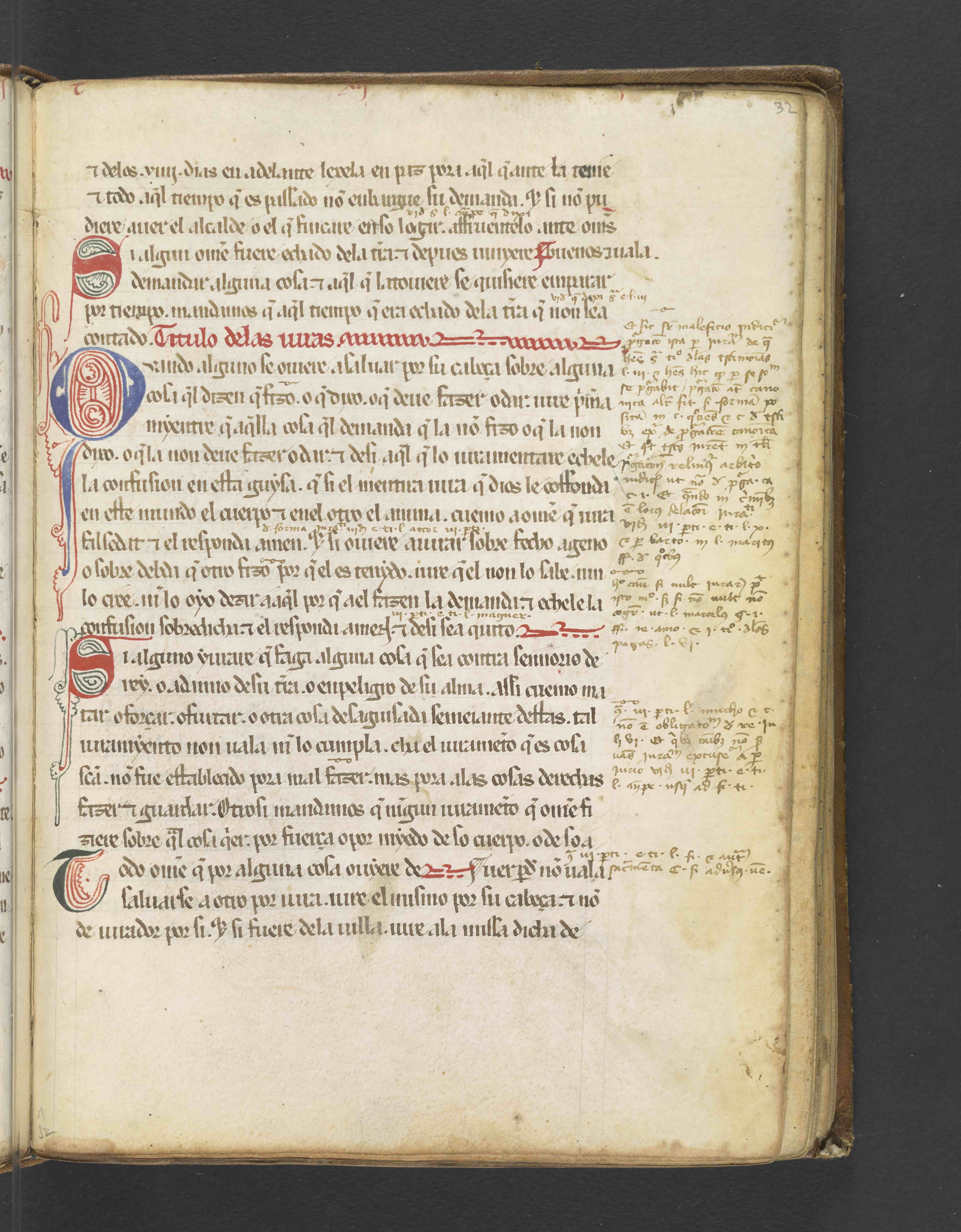}
		\caption{\small\textit{Original image}}\label{fig_FueroRealLewis68}
	\end{subfigure}
	\hfill
	\begin{subfigure}[t]{0.48\textwidth}
		\centering
		\includegraphics[width=0.8\linewidth]{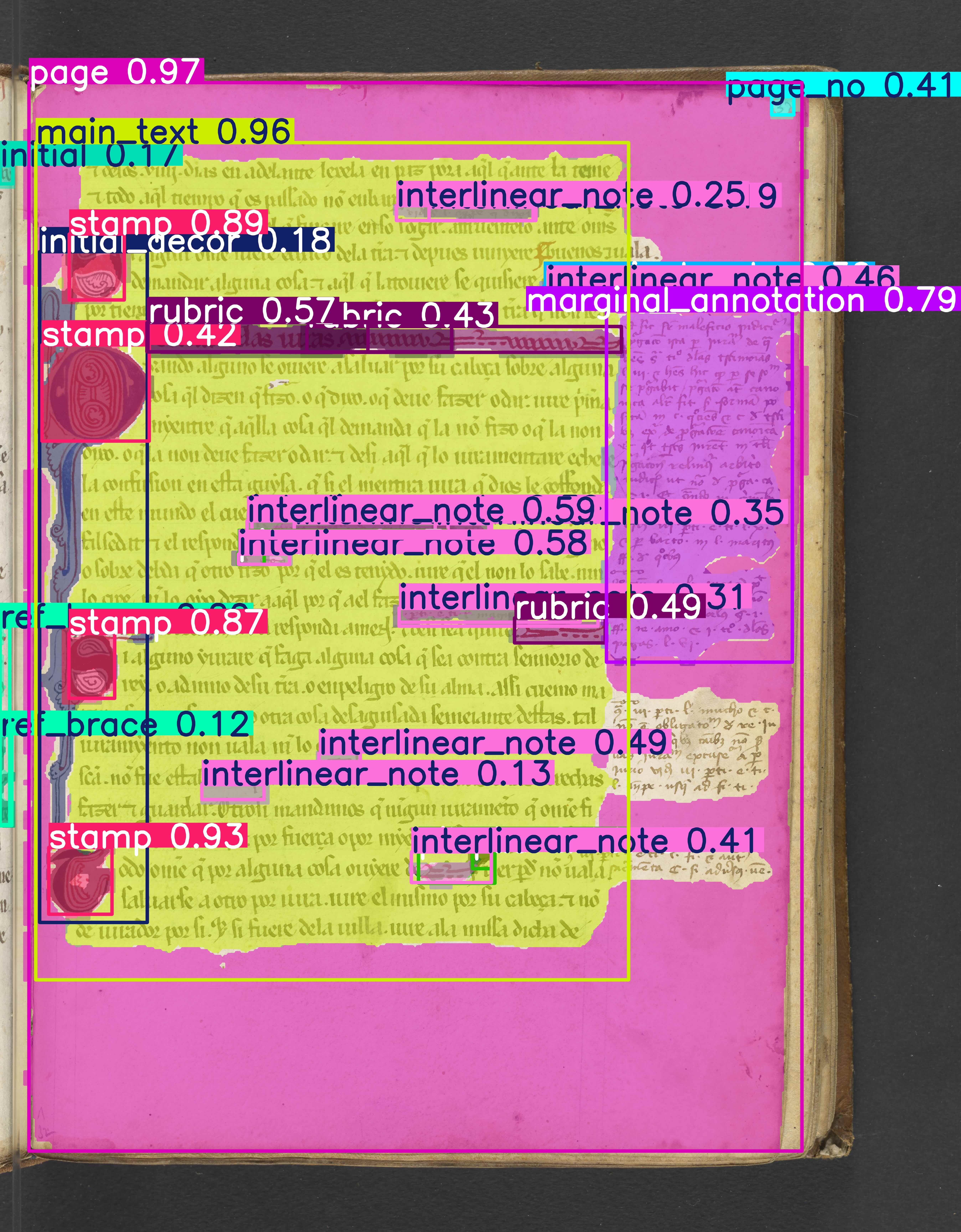}
		\caption{\small\textit{Phase III Model's annotated image}}\label{fig_FueroRealLewis68_annotated}
	\end{subfigure}

\caption{\label{fig.qualitative.first}\small\textit{On the verso image (i.e. \Cref{fig_FueroRealLewis67} and \Cref{fig_FueroRealLewis67_annotated}), the long gloss in the left margin is detected as a single \texttt{marginal\_annotation}. The mask follows the column of glosses closely and the note is correctly separated from the main text. On the recto image (i.e. \Cref{fig_FueroRealLewis68} and \Cref{fig_FueroRealLewis68_annotated}), the results are less consistent. Of the three marginal notes in the right margin, only the largest, in the upper part, is detected as \texttt{marginal\_annotation}. The two shorter ones below it, in the middle and lower margin, receive no labels and are missed.}}
\end{figure}

\begin{figure}[H]
\centering
\textbf{The \texttt{pilcrow} class}
\vspace{0.2cm}

	\begin{subfigure}[t]{0.49\textwidth}
		\centering
		\includegraphics[width=\linewidth]{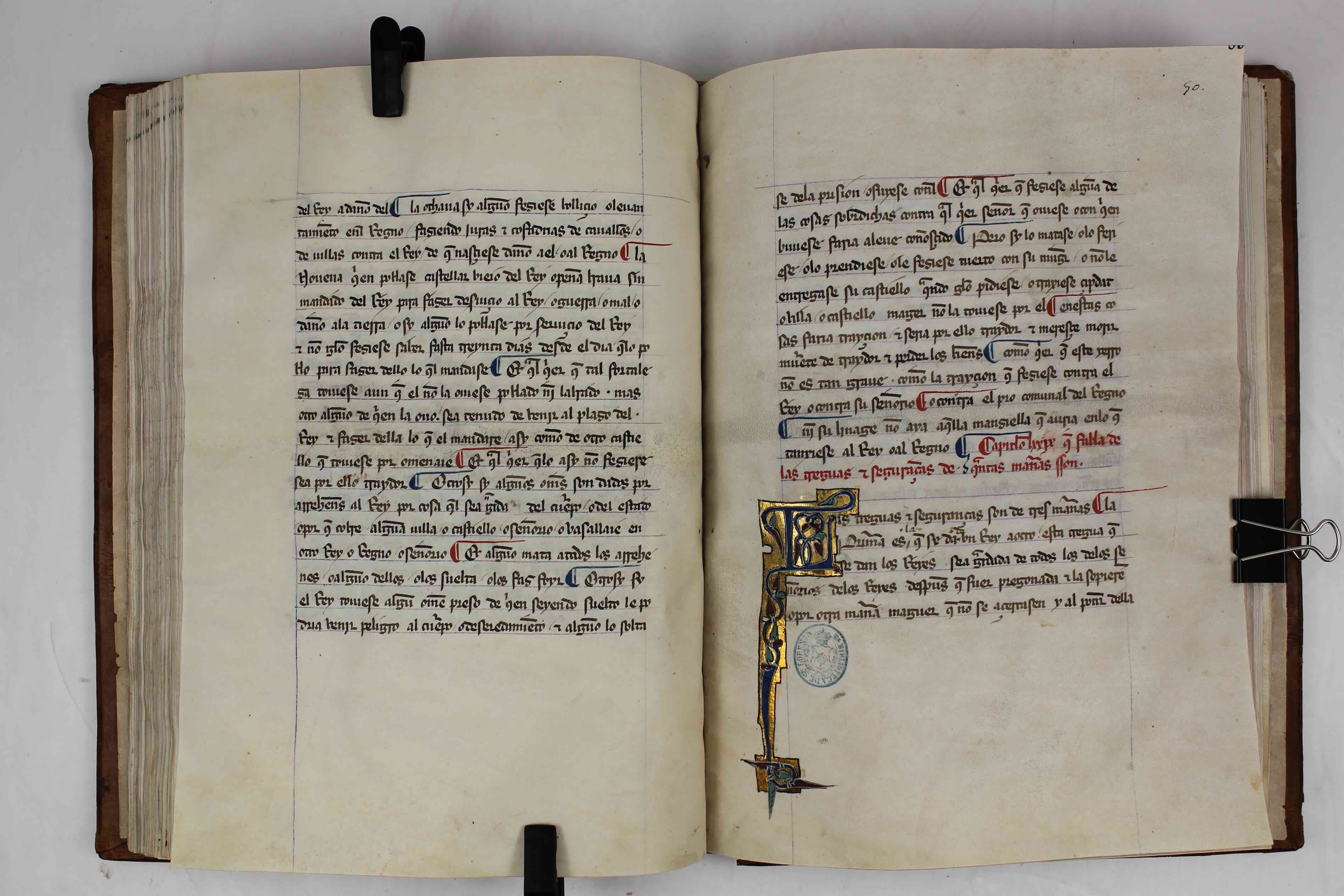}
		\caption{\small\textit{Original image}}
	\end{subfigure}
	\hfill
	\begin{subfigure}[t]{0.49\textwidth}
		\centering
		\includegraphics[width=\linewidth]{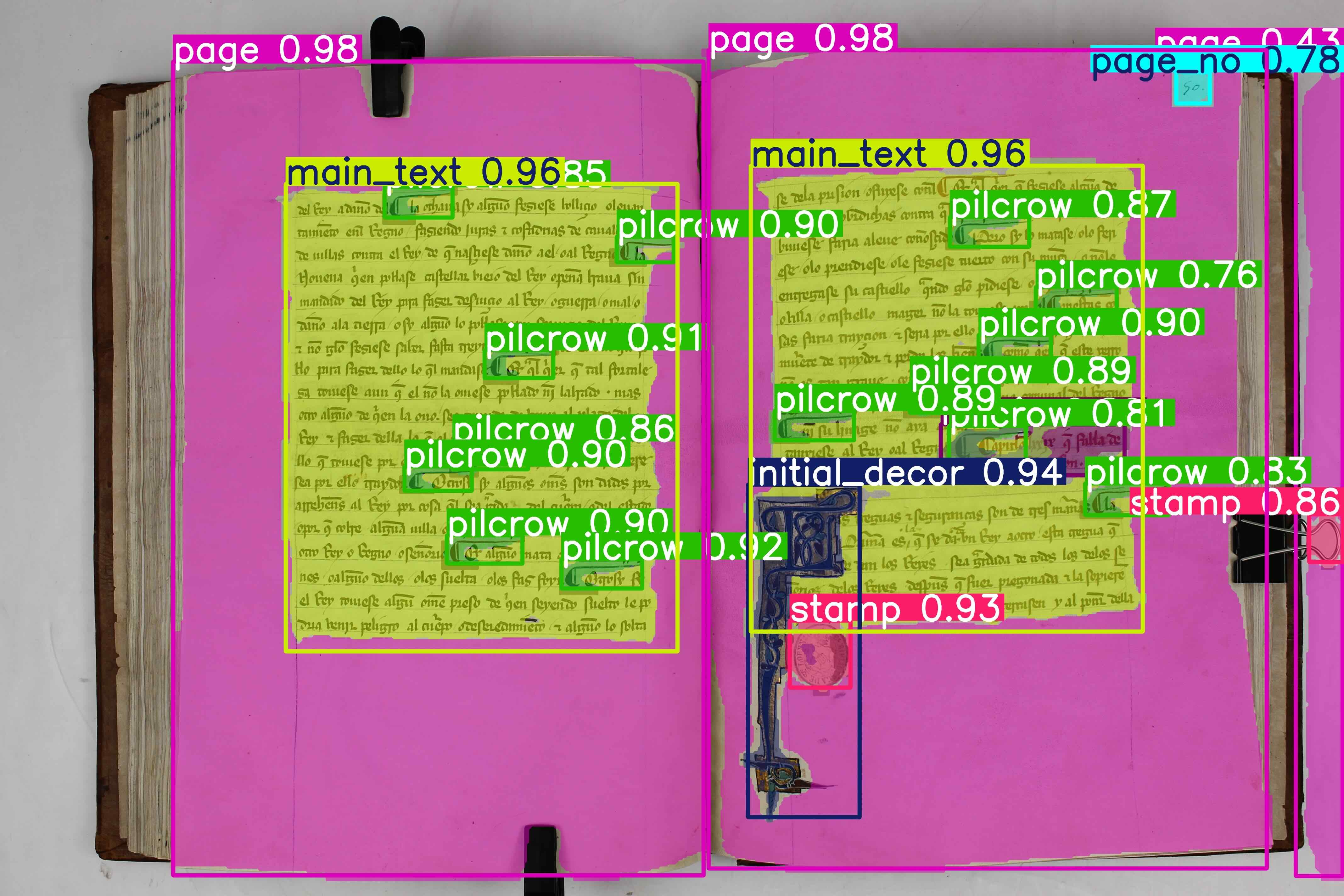}
		\caption{\small\textit{Phase III Model's annotated image}}
	\end{subfigure}
	
\caption{\label{fig.qualitative.second}\small\textit{Fourteen \texttt{pilcrow} objects are detected, with confidences between $0.76$ and $0.92$. On the left page, all seven visible pilcrows appear to be recovered. On the right page comparable results are obtained. Here, at least one pilcrow in the opening line of the right page does not seem to receive a clearly associated box. Overall, the textual articulation is largely recovered. Pilcrow detection is reliable enough for automated use.}}
\end{figure}

\begin{figure}[H]
\centering
\textbf{The \texttt{ref\_mark} class}
\vspace{0.2cm}

	\begin{subfigure}[t]{0.48\textwidth}
		\centering
		\includegraphics[width=0.8\linewidth]{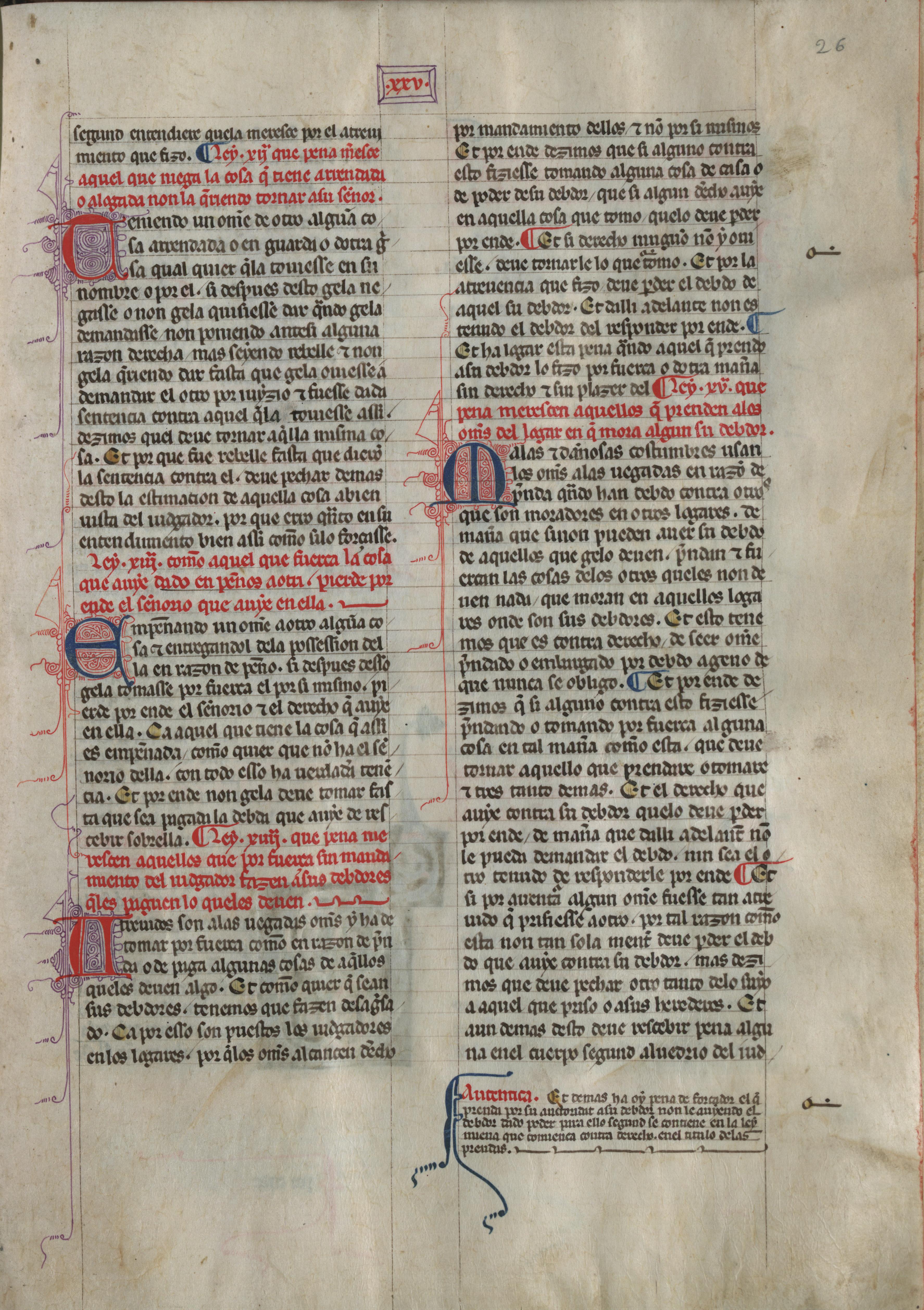}
		\caption{\small\textit{Original image}}
	\end{subfigure}
	\hfill
	\begin{subfigure}[t]{0.48\textwidth}
		\centering
		\includegraphics[width=0.8\linewidth]{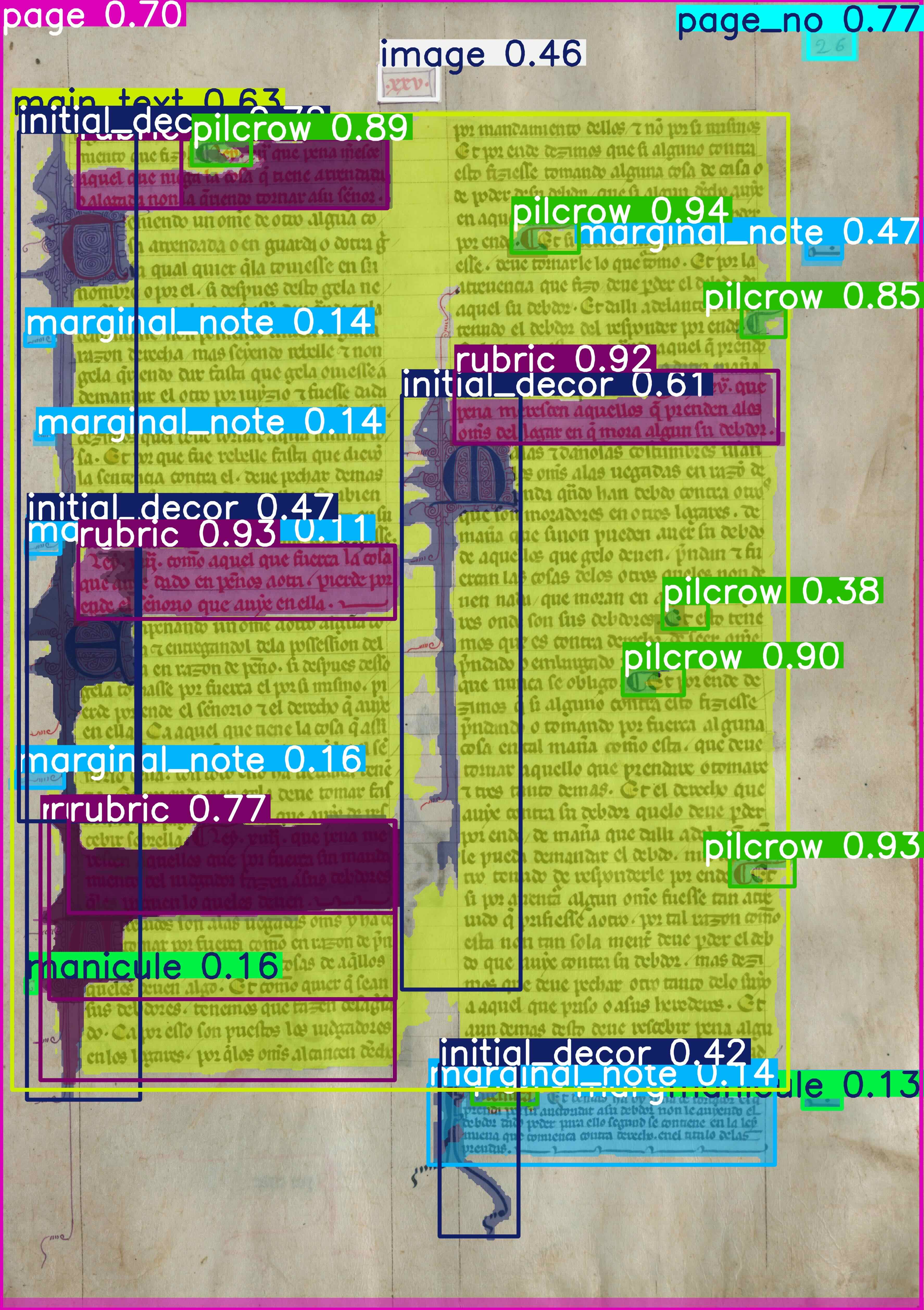}
		\caption{\small\textit{Phase III Model's annotated image}}
	\end{subfigure}

\caption{\label{fig.qualitative.third}\small\textit{The page contains two \texttt{ref\_mark} objects, both in the right margin: one beside the upper part of the right column and one near the bottom of the page. The model does not output any \texttt{ref\_mark} detection, but it does place a box on each of them under a different label. The upper mark is classified as \texttt{marginal\_note} and the lower one as \texttt{manicule}. Both boxes are well localised, so the model recognises that there is a marginal sign in these positions and fails only at the class level. The confusion is plausible: all three classes can be small with little internal structure, and the lower mark shares some visual traits with manicules. Overall, the model shows sensitivity to marginal signs but seems to encounter difficulties in separating \texttt{ref\_mark} from visually similar classes. Possible improvements include refining annotations in terms of the morphological class splitting strategy (cf \Cref{sec_ObjectTaxonomy}) or adding more \texttt{ref\_mark} examples.}}
\end{figure}

\newpage
\paragraph{Qualitative results.} Qualitative segmentation results of the final Phase III model are illustrated by Figures~\ref{fig.qualitative.first},~\ref{fig.qualitative.second}, and~\ref{fig.qualitative.third}. 
For each representative example, the left image shows the original digitized manuscript, whereas the right image presents the corresponding instance segmentation output by the proposed methodology. 
The selected examples illustrate representative paratextual elements exhibiting different levels of visual complexity and demonstrate the ability of the model to accurately localize and segment a wide variety of manuscript structures.

\paragraph{Overall model behaviour.} Beyond the representative classes highlighted above, several additional qualitative observations can be made from the segmentation results.

\begin{enumerate}[i.]
	\item Large and visually distinctive elements such as decorated initials, main texts, marginal notes, or pages are consistently detected and accurately localized, even in manuscripts exhibiting complex layouts or heterogeneous writing styles.
	
	\item Decorated initials exhibiting long ornamental extensions occasionally generate multiple detections or partial overlaps with neighbouring classes such as \texttt{ref\_brace} or \texttt{stamp}. This behaviour suggests that extremely elaborate decorations blur the visual boundary between ornamental initials and independent paratextual elements.
	
	\item Sometimes marginal annotations detection is affected by boundary problems. When a note spreads into the main text area, or its lines interlock with the main text, the model tends to treat the whole block as a single \texttt{marginal\_annotation}.

	\item Some small or poorly contrasted elements, particularly reference marks, manicules, highly degraded symbols, or interlinear notes remain undetected. These failures are consistent with the quantitative analysis presented in \Cref{sec_ModelPerformance}, where these classes achieved the lowest recall values.
	
	\item An additional aspect concerns the spatial consistency of the detections. \Cref{fig.qualitative.first} shows that some objects are detected outside the manuscript folios themselves. In preliminary experiments conducted without the \texttt{page} class, the model produced substantially more such detections, particularly when scans included areas extending beyond the pages themselves. The introduction of the \texttt{page} class therefore also provides useful structural information that helps the model better characterize the regions of interest. Furthermore, the predicted page masks can be used as spatial constraints to filter out detections falling outside the actual folios, thereby reducing false positives. A possible post-processing strategy is the following: First, page detections are assessed using geometric criteria based on their dimensions relative to the full image and on whether the scan contains a single or a double folio. Second, once unreliable page detections have been discarded\footnote{As illustrated in \Cref{fig.qualitative.second}, although three regions are initially detected as \texttt{page}, only two correspond to the actual manuscript pages, and their masks closely match the folio boundaries.}, the remaining masks can be used to filter out detections lying outside the identified pages.
\end{enumerate}

More generally, these observations indicate that the proposed segmentation model should be regarded as the first stage of a broader codicological analysis pipeline rather than as a fully automatic end-to-end solution. While the model successfully identifies the vast majority of relevant paratextual elements, certain ambiguities naturally arise from the complex spatial organization of medieval manuscripts. In practice, these situations can be addressed by subsequent post-processing procedures, such as spatial clustering, hierarchical grouping of neighbouring detections, or rule-based codicological reasoning.

\section{Conclusion and Perspectives}\label{sec_Conclusion}

This work introduces a weak-supervision framework for the visual analysis of historical documents under severe annotation constraints. Developed in the context of multi-class codicological segmentation of medieval manuscripts, the proposed methodology addresses the challenge of constructing reliable training (labeled) datasets from a very limited number of expert annotations. The experimental results demonstrate that these initial annotations can be progressively expanded into a richer and more diverse training dataset while preserving the spatial and structural information required for instance segmentation. Quantitative evaluations and qualitative applications to previously unseen manuscript pages confirm the practical potential of the approach for analysing complex historical documents.

The class-wise performance analysis shows that the resulting model achieves strong segmentation performance for most codicological categories, while the remaining difficulties are concentrated in a limited number of visually challenging classes. This suggests that further improvements should primarily focus on enriching the training data, refining annotations, and developing specialised strategies for small or morphologically complex objects, rather than solely on further tuning the training procedure.

The contribution therefore lies not in a particular segmentation architecture, but in the combination of annotation-preserving object-aware transformations, progressive and adaptive dataset construction, diversity control, and application-specific training monitoring. More precisely, the proposed framework relies on three complementary methodological components:

\begin{enumerate}[i.]
    \item \textbf{Object-aware transformations.} The IDA framework operates directly on individual annotated instances rather than applying transformations indiscriminately to entire images. Objects are extracted, transformed, and reintegrated into their document context, with their bounding boxes and polygonal annotations updated consistently. Its modular design also allows domain-specific transformations to be incorporated, providing a flexible basis for adapting the augmentation process to different types of historical documents.

    \item \textbf{Importance sampling for adaptive diversification.} Phase~II formulates dataset expansion as an importance sampling problem. By exploiting the history of object--transformation combinations, encoded in the count matrix $Q^k$, the sampling strategy favours under-represented combinations and progressively diversifies the generated training examples. Unlike active learning approaches that select informative samples for human annotation, this strategy adaptively constructs new training samples from the limited annotated data already available.

    \item \textbf{Custom early-stopping criterion.} A dedicated early-stopping criterion combines validation segmentation loss with precision and recall, allowing their relative importance to be controlled through explicit weighting parameters. In the present experiments, it achieves performance comparable to or better than the native YOLO procedure while generally requiring fewer training epochs. Its formulation also provides flexibility to adapt the training-control criterion to the requirements of a given application.
\end{enumerate}

\paragraph{Perspectives.}

Two main directions for future work can be considered:

\begin{enumerate}[a)]
    \item \textbf{Model-driven adaptive augmentation.} A natural extension would be to incorporate model performance as an additional feedback signal into Phase~II. In the current formulation, the sampling distribution is determined by the history of the augmentation process, represented by the object--transformation count matrix $Q^\ell$, and the associated diversity criteria. Future developments could also account for class-specific performance indicators. Let $\mathbf{e}^\ell=(e_1^\ell,\ldots,e_K^\ell)$ denote a vector of class-specific performance indicators, where $K$ is the number of object classes. For instance, setting $e_i^\ell=1-\mathrm{Recall}_i^\ell$ would allow the sampling distribution to favour classes that remain difficult to detect, leading schematically to $P(i,\ell+1)=P(i\mid Q^\ell,\mathbf{e}^\ell)$ (cf. \emph{Future extensions} in \Cref{appen_AdaptiveSampling}). This would introduce a feedback loop between model evaluation and data generation, extending the current diversity-driven strategy towards model-driven adaptive augmentation. Such an approach would, however, require intermediate training and evaluation steps, entailing additional computational costs.

    \item \textbf{Transfer to other domains.} A second direction is to investigate the framework in other historical-document collections and visual-analysis tasks affected by severe annotation constraints. Although individual transformations must be adapted to the visual characteristics of each domain, the modular architecture allows the transformation library to be extended or replaced while retaining the general mechanisms for progressive dataset construction, adaptive sampling, diversity control, and annotation updates. Such applications would help assess the generality of the framework and distinguish domain-specific transformations from its more transferable methodological components.
\end{enumerate}

\section*{Funding}

The results presented in this work are derived from the project “COM-IA (Medieval Codicology and Artificial Intelligence)”, coordinated by Stéphane Lamassé at the LaMOP, in partnership with the SAMM laboratory, which received funding from the French State, managed by the French National Research Agency (ANR) under the France 2030 programme, and from the European Union – NextGenerationEU, under grant agreement \href{https://doi.org/10.67599/ANR-21-EXES-0015}{No. ANR-21-EXES-0015}.

\clearpage
\appendix
\addcontentsline{toc}{section}{APPENDICES}

\thispagestyle{empty}
\vspace*{\fill}
\begin{center}
    {\huge\bfseries APPENDICES}
\end{center}
\vspace*{\fill}
\clearpage

\section{Reproducibility}

\subsection{Design and Implementation of Augmentation Transformations}\label{appen_Transformations}

\subsubsection{Local Transformations}
Local transformations modify only the pixels belonging to a selected object, while preserving the surrounding manuscript page. This object-wise augmentation strategy makes it possible to generate new object instances without altering the global document layout, thereby maintaining the structural coherence of the manuscript.

The proposed local transformations are organised into three complementary families.

\begin{enumerate}[a)]
	\item \textit{Photometric transformations.} These transformations modify the visual appearance of an object without changing its geometry.

	\begin{itemize}

	\item \emph{Colour perturbation.} The object's colours are randomly modified in the HSV colour space in order to reproduce natural variations produced by digitisation devices, illumination conditions, or parchment colour.

	\item \emph{Noise and blur simulation.} Random Gaussian, Poisson, or salt-and-pepper noise, together with blur effects, are introduced to reproduce common acquisition artefacts.
\end{itemize}

\item \textit{Geometric transformations.} These transformations alter the spatial configuration of an object while preserving its semantic meaning.

\begin{itemize}
	\item \emph{Object relocation.} The annotated object is extracted from the manuscript page, removed from its original position, and inserted at another admissible location. This transformation increases positional variability while preserving the surrounding background.

	\item \emph{Rotation and scaling.} Random rotations and scale variations reproduce the natural geometric variability observed during manuscript digitisation.
\end{itemize}

\item \textit{Codicological transformations.} Unlike conventional augmentation libraries, the proposed methodology introduces transformations specifically designed to reproduce structural phenomena commonly observed in medieval manuscripts.

\begin{itemize}
	\item \emph{Text-block deformation.} Large textual regions, such as the main text block, glosses, or extensive marginal commentaries, are reshaped into alternative geometric configurations (e.g.\ trapezoidal, triangular, diamond-shaped, circular, or zigzag layouts). The objective is to increase the geometric variability of page layouts while preserving the textual content.

	\item \emph{Interlinear annotation generation.} Additional handwritten annotations are synthetically inserted around existing text blocks in order to reproduce interlinear notes and marginal additions frequently encountered in medieval manuscripts.
\end{itemize}
\end{enumerate}

\subsubsection{Global Transformations}\label{sec_GlobTrans}

While local transformations modify individual manuscript objects, global transformations are applied to the entire image. Their objective is to improve the robustness of the segmentation model by exposing it to realistic variations affecting complete manuscript images.

Most of these transformations rely on the \texttt{Albumentations} library, which provides a wide collection of standard image perturbations. These include affine transformations (rotation, translation, scaling and shear), Gaussian noise, motion blur, brightness and contrast modifications, gamma correction, and hue and saturation adjustments. Together, these operators reproduce the variability introduced during image acquisition and digitisation.

The proposed pipeline is intentionally designed to accommodate additional domain-specific global transformations whenever the target application exhibits characteristic visual artefacts that cannot be adequately reproduced by standard augmentation libraries. In the codicological setting considered in this work, we introduce one such transformation.

\begin{itemize}
	\item \textit{Background interference simulation.} Historical manuscripts frequently exhibit artefacts such as ink bleed-through, parchment transparency, or interference between the recto and verso sides of a folio.

	We introduce an \emph{alpha-blending transformation} that selectively combines the manuscript background with another manuscript image while preserving the annotated foreground objects. Consequently, realistic background artefacts are generated without degrading either the visual appearance of the target objects or the consistency of their annotations.
\end{itemize}

\subsection{Annotation Protocol}\label{appen_AnnotProtocol}

All manuscript pages were manually annotated using the open-source platform \emph{Label Studio}. The annotation protocol was specifically designed to support instance segmentation while remaining fully compatible with the augmentation pipeline proposed in this work.

Although the augmentation framework is technically compatible with both bounding-box and polygon annotations, all objects in the annotated dataset considered in this study are represented using polygonal labels. This decision was motivated by the highly irregular geometry of many codicological elements, including decorated initials, pilcrows, marginal annotations, and other non-rectangular graphical structures. Polygonal annotations provide a significantly more faithful representation of object boundaries while remaining fully compatible with modern segmentation models.

\begin{rmk}
	Polygonal annotations require training an \emph{instance segmentation} model rather than a conventional object detector. Besides predicting the object category, segmentation models estimate the precise shape occupied by each object in the image. This additional geometric information is particularly valuable for codicological studies, where the morphology and spatial extent of manuscript elements often carry important palaeographical and layout information.
\end{rmk}

Particular care was devoted to ensuring annotation consistency throughout the dataset. Consistency is achieved through the morphology-oriented class splitting strategy introduced in \Cref{sec_ObjectTaxonomy}. Moreover, two general principles guided the annotation process.

\begin{itemize}

	\item \textbf{Overlapping annotations.} Certain objects naturally occur inside larger structural regions. For example, initials, pilcrows or rubrics frequently appear within the main text block. In such cases, both the individual object and the surrounding text region were annotated independently. It enables the segmentation model to learn each object category without sacrificing the structural representation of the page.

	\item \textbf{Text block annotation.} When the main text is organised into multiple columns, a single polygon is used to delimit the complete text block, including the inter-column space. Although this representation slightly overestimates the occupied region, it provides a coherent representation of the page layout and preserves the spatial organisation of the text block for subsequent codicological analyses.

\end{itemize}

Since the segmentation models employed in this work belong to the YOLO family, all annotations are exported using the native YOLO segmentation format. Each image is therefore associated with a text file containing one polygonal annotation for every labelled object. Each polygonal annotation is represented in YOLO format as

$$\texttt{<class\_id> <x$_1$> <y$_1$> \ldots <x$_n$> <y$_n$>},$$

where all coordinates are normalised with respect to the image dimensions.

\subsection{Training Hyperparameters Selection}\label{appen_TrainingHyperparam}

Before conducting the experiments reported in this paper, a series of preliminary tests was performed to identify a computationally efficient training configuration for the YOLO11 segmentation model. Rather than performing an exhaustive hyperparameter search, these experiments focused on the parameters expected to have the greatest impact on training efficiency while preserving stable optimisation.

The explored parameters included the input image resolution, batch size, hardware acceleration, and the number of parallel workers used for data loading. All experiments started from the pretrained \texttt{YOLO11l-seg} model provided by the Ultralytics framework.

The preliminary experiments showed that the use of GPU acceleration together with an appropriate batch size had by far the largest influence on the overall training time. In contrast, increasing the number of data-loading workers beyond the default configuration produced only marginal improvements. All subsequent experiments were carried out using the configuration reported in \Cref{tab_HyperparamSelect}.

\begin{table}[H]
\centering

\caption{\small\textit{Final training configuration adopted for all experiments. Under this configuration, the training time is 30 seconds per epoch for the Phase I dataset.}}\label{tab_HyperparamSelect}
\renewcommand{\arraystretch}{1.15}
\begin{tabular}{rrl}
\toprule

	\textbf{Parameter} & 
	\textbf{Configurations explored} & 
	\textbf{Final choice} \\
	\midrule

	Pretrained model &
	YOLO11 segmentation variants &
	YOLO11l-seg \\

	Image size &
	several values: 640, 768, 1024 &
	default (640) \\

	Batch size &
	several values: 3, 5, 8, 16 &
	3 \\

	Training device &
	CPU, MPS, NVIDIA GPU &
	NVIDIA GPU \\

	Data-loading workers &
	several values: 4, 8, 16 &
	4 \\

	Optimizer &
	Ultralytics default &
	default ('auto') \\

	Learning-rate schedule &
	Ultralytics default &
	default ($\mathrm{lr0}=0.01=\mathrm{lrf}$) \\

\bottomrule
\end{tabular}
\end{table}

Finally, the number of training epochs was not fixed a priori. Instead, training was automatically terminated using the adaptive early stopping criterion described in \Cref{sec_EarlyStopping}, allowing each model to converge according to its own optimisation dynamics while avoiding unnecessary computation.

\newpage
\section{Mathematical Aspects}

\subsection{Adaptive Weighted Sampling Strategy}
\label{appen_AdaptiveSampling}

The entropy criterion presented in \Cref{appen_EntropyDetails} quantifies the degree of diversification achieved by the augmentation process. The purpose of the present subsection is to formalize the adaptive sampling strategy used to progressively increase this diversification.

Rather than selecting images, object classes, and transformations uniformly at random, the proposed algorithm assigns higher sampling probabilities to under-represented elements. In addition to the overall frequency with which objects and transformations have been augmented, the proposed strategy explicitly accounts for the rarity of individual object--transformation pairs. Consequently, the augmentation process preferentially explores poorly represented regions of the augmentation space while preserving a stochastic behaviour.

\paragraph{Image selection.} Let $N$ denote the number of images currently available in the working dataset. At each iteration, a random proportion

$$p_{\mathrm{img}} \sim \mathcal U(0.05,0.15)$$

is sampled, and approximately $N_{\mathrm{img}} := \lfloor p_{\mathrm{img}}N\rfloor$ images are selected uniformly without replacement.

Sampling only a fraction of the available images at each iteration increases the diversity of the generated dataset while preventing an unnecessary growth of the augmentation process.

\paragraph{Augmentation matrix.} Let $K$ the number of object classes, and $T_{\mathrm{loc}}$ the number of available local transformations. Let $Q:=(q_{ij})_{\underset{j=1,\ldots, T_{\text{loc}}}{i=1,\ldots, K}}$ denote the object--transformation count matrix, where each row corresponds to one object class and each column to one admissible local transformation. The entry $q_{ij}$ records the number of times transformation $j$ has been applied to object class $i$ during the augmentation process. We denote by $Q^k:=(q^k_{ij})$ the object-transformation count matrix at iteration $k$ of \Cref{alg_phase2}.

Forbidden object--transformation pairs are represented as missing values and are excluded from all subsequent computations. Consequently, each object class possesses its own set of admissible transformations.

\paragraph{The \emph{pair-rarity} factor.} Given an object class $i$ and an admissible transformation $j$ for $i$, we define the pair-wise rarity of an object-transformation combination at iteration $k$ of \Cref{alg_phase2} as
$$\rho^k_{ij} := \frac{1}{(q^k_{ij}+1)^{\alpha}},$$
for some $\alpha > 0$, which controls the asymptotic behaviour of the function. In particular, it determines the strength of the preference for combinations that have been explored only a few times.\footnote{In our implementation, $\alpha=0.5$.}

\paragraph{Adaptive sampling of object classes.} Given an object class $i$, denote by $n_i$ the number of admissible transformations for $i$. Let

$$a^k_i := \overset{n_i}{\underset{j=1}{\sum}} q^k_{ij}$$

denote the total number of augmentations that have been applied to object class $i$ until iteration $k$ of \Cref{alg_phase2}. Instead of selecting object classes uniformly, the algorithm assigns each class a weight depending both on its individual frequency and on its object-transformation frequency through the rarity factor.

More precisely, the pair-wise rarity values are aggregated at the object level by averaging over the transformations applicable to each class:

$$\rho^k_{i} := \frac{1}{n_i}\ \overset{n_i}{\underset{j=1}{\sum}} \rho^k_{ij}.$$

The resulting object-level weight at iteration $k$ is

$$w^k_i := \frac{1}{\log(a^k_i+2)}\ \rho^k_{i}.$$

The corresponding sampling probability at iteration $k+1$ is obtained by normalization,

$$P(i, k+1) := \frac{w^k_i}{\overset{C}{\underset{l=1}{\sum}} w^k_l}.$$

This formulation combines two complementary notions of under-representation: an object class can receive a high sampling probability either because it has been augmented relatively few times overall, or because some of its applicable transformations remain poorly explored.

\begin{rmk}
	Since the function $x\longmapsto \frac1{\log(x+2)}$ is monotonically decreasing, object classes that have already undergone many augmentations progressively become less likely to be selected, whereas under-represented classes receive larger probabilities. Unlike a purely inverse weighting (e.g. $1/a^k_i$), the logarithmic decay decreases more smoothly, preventing the sampling process from concentrating almost exclusively on the least represented classes while still favouring their selection.	
\end{rmk}

\paragraph{Adaptive sampling of transformations.}

The same principle is applied to the augmentation transformations.

Given a transformation $j$, denote by $r_j$ the number of admissible objects for $j$. Let

$$t^k_j := \overset{r_j}{\underset{i=1}{\sum}} q^k_{ij}$$

denote the total number of times that transformation $j$ has already been applied until iteration $k$ of \Cref{alg_phase2}. To account for the fact that a transformation can be well represented globally while remaining rarely applied to the currently selected objects, the pair-wise rarity values are restricted to the selected object classes. Let $\mathcal{I}^k$ denote the set of object classes selected at iteration $k$. Denote $r'_j$ the number of admissible objects for $j$ within $\mathcal{I}^k$. The corresponding transformation-level rarity factor is then defined as

$$\rho^k_{j} := \frac{1}{r'_j}\ \overset{r'_j}{\underset{i=1}{\sum}} \rho^k_{ij}.$$

The resulting transformation-level weight at iteration $k$ is

$$u^k_j := \frac1{\log(t^k_j+2)}\ \rho^k_{j},$$

yielding the sampling probability at iteration $k+1$

$$P(j, k+1) := \frac{u^k_j} {\overset{r_j}{\underset{l=1}{\sum}} u^k_l}.$$

Consequently, the sampling process does not only favour transformations that are globally under-used, but also transformations that correspond to rarely explored object--transformation pairs among the objects selected in the current iteration. This promotes a more homogeneous exploration of the admissible transformation space.

\paragraph{Adaptive diversification.}

Once the images, object classes, and transformations have been sampled, the corresponding local augmentations are generated and incorporated into the working dataset. The augmentation matrix $Q$ is then updated and the diversification score $H(Q)$ recomputed (cf. \Cref{appen_EntropyDetails}).

\paragraph{Future extensions.}

The proposed weighting scheme is intentionally generic and can easily incorporate additional sources of information beyond the augmentation counts.

For instance, let $e_i$ denote a performance indicator associated with object class $i$. For example, one can take $e_i := 1-\mathrm{Recall}_i$, computed after training an intermediate detection model. The sampling weights could then be modified accordingly:

$$w^k_i := \frac{1}{\log(a^k_i+2)}\ \rho^k_{i}\ \left(1+\lambda e_i\right),\quad u^k_j := \frac{1}{\log(t^k_j+2)}\ \rho^k_{j}\ \left(1+\mu e_i\right),$$

where $\lambda, \mu\ge 0$ control the influence of the model performance.

Such a formulation would naturally steer the augmentation process towards classes exhibiting poor segmentation performance, resulting in an adaptive feedback loop between model evaluation and data augmentation. This extension illustrates that the proposed framework can readily accommodate performance-driven augmentation strategies.

\subsection{Entropy-Based Control of the Diversification Process}\label{appen_EntropyDetails}

The objective of the second augmentation phase is to generate a diversified dataset by exploring the admissible object--transformation space as uniformly as possible. While the augmentation algorithm itself is described in \Cref{sec_Phase2}, the present appendix formalizes the statistical criterion used to quantify diversification and to determine when the iterative augmentation process should terminate.

\paragraph{Augmentation matrix.} Let $K$ the number of object classes, and $T_{\mathrm{loc}}$ the number of available local transformations. Let $Q:=(q_{ij})_{\underset{j=1,\ldots, T_{\text{loc}}}{i=1,\ldots, K}}$ denote the object--transformation count matrix, where each row corresponds to one object class and each column to one admissible local transformation. The entry $q_{ij}$ records the number of times transformation $j$ has been applied to object class $i$ during the augmentation process.
Forbidden object--transformation pairs are represented as missing values and are excluded from all subsequent computations. Consequently, each object class possesses its own set of admissible transformations.

\paragraph{Object-wise diversification.} For a fixed object class $i$, let

$$\mathbf q_i=(q_{i1},\ldots,q_{in_i})$$

denote the vector containing the counts of all admissible transformations, where $n_i$ is the number of admissible transformations for class $i$. These counts naturally define the empirical probability distribution:

$$p_{ij} := \frac{q_{ij}}{\overset{n_i}{\underset{k=1}{\sum}}q_{ik}},$$

which represents the relative frequency with which transformation $j$ has been applied to object $i$. The diversification of object $i$ is then quantified by the Shannon entropy:

$$H_i := -\sum_{j=1}^{n_i}p_{ij}\log p_{ij},$$

where, as usual, terms satisfying $p_{ij}=0$ are omitted.
A low entropy indicates that only a small subset of admissible transformations has been applied repeatedly, whereas a high entropy reflects a balanced exploration of the transformation space.

\paragraph{Global diversification score.} The overall diversification achieved by the augmentation process is defined as

$$H(Q) := \overset{K}{\underset{i=1}{\sum}} H_i.$$

This quantity measures how uniformly the admissible transformations have been distributed across all object classes throughout the iterative augmentation procedure.

\paragraph{Maximum attainable entropy.} For every object class $i$, the Shannon entropy satisfies $H_i \le \log(n_i),$ with equality if and only if $p_{ij} = \frac1{n_i}$, for all $j=1,\ldots,n_i$, that is, when all admissible transformations have been applied with identical frequency. Consequently,

$$H(Q) = \overset{K}{\underset{i=1}{\sum}} H_i \le \overset{K}{\underset{i=1}{\sum}}\log(n_i),$$

and this upper bound corresponds to the maximum diversification compatible with the semantic constraints imposed by the augmentation model. We therefore define

$$H_{\mathrm{model-max}} := \overset{K}{\underset{i=1}{\sum}}\log(n_i),$$

which represents the largest entropy that $M$ can actually be achieved.

\begin{note}
	The object--transformation count matrix $Q$ together with the compatibility rules defined between objects and available transformations determine the Phase II dataset according to \Cref{alg_phase2}, hence the Phase II model. This justifies the terminology $H_{\mathrm{model-max}}$.
\end{note}

For comparison, if every transformation were admissible for every object class, the theoretical maximum entropy for $Q$ would be

$$H_{\mathrm{theoretical-max}} := K \log(T_{\mathrm{loc}}).$$

Since $n_i \le T_{\mathrm{loc}}$, for every class $i$, it immediately follows that $H_{\mathrm{model-max}} \le H_{\mathrm{theoretical-max}}$.




\paragraph{Target diversification level.}

The objective of the diversification process is not to maximize the entropy exactly. Reaching the theoretical optimum would require repeatedly generating augmentations solely to equalize the transformation frequencies, resulting in unnecessary dataset growth.

Instead, a target diversification level is defined as

\[
H_{\mathrm{target}}
=
\rho
H_{\mathrm{model-max}},
\]

where $0<\rho<1$.\footnote{Throughout this work, $\rho=0.7$.}

An additional upper diversification threshold is introduced,

$$H_{\mathrm{upper}} := H_{\mathrm{target}} + \tau \left(H_{\mathrm{model-max}} - H_{\mathrm{target}}\right),$$

where $\tau\in[0,1]$ controls the width of the satisfactory diversification region.\footnote{In our implementation, $\tau=0.65.$}

\paragraph{Stopping criterion.}

The iterative augmentation process of Phase II (cf. \Cref{alg_phase2}) terminates once the generated dataset satisfies three complementary conditions.

\begin{enumerate}
	\item First, the admissible object--transformation space must be sufficiently explored through the \emph{coverage ratio}\footnote{In our implementation, the coverage ratio is required to exceed $75\%$.}. Let $V$ denote the set of admissible entries of $Q$. The coverage ratio is defined by

	$$\mathrm{Cov}(Q) := \frac{\#\{(i,j)\in V:\,q_{ij}\ge 1\}}{|V|}.$$

	\item Second, the diversification score must satisfy

	$$H(Q) \ge H_{\mathrm{target}},$$

	while either
	\begin{enumerate}[a)]
		\item $\frac{|H(Q)_k-H(Q)_{k-1}|}{|H(Q)_{k-1}|+\varepsilon} < 0.20$\footnote{Here, $H(Q)_k$ indicates the global entropy value of $Q$ at iteration $k$ of \Cref{alg_phase2}.}, indicating that the entropy has stabilized,
		
		\item or $H(Q) \ge H_{\mathrm{upper}}$, otherwise.
	\end{enumerate}

	\item Third, an upper bound, $N_{\max}$, is imposed on the total number of generated images in order to prevent excessive dataset growth: $|\mathcal{S}_2|\ge N_{\max}$, where $\mathcal{S}_2$ is the Phase II dataset resulting from \Cref{alg_phase2}\footnote{In our implementation, $N_{\max}=4000$.}.
\end{enumerate}

Taken together, these conditions ensure that the augmentation process terminates only after the admissible transformation space has been explored in a sufficiently balanced manner, while avoiding unnecessary iterations once the diversification score approaches its maximum attainable value.

\subsection{Performance Metrics}\label{appen_PerformMetrics}

The quantitative evaluation presented throughout this work is based on the validation outputs generated by the Ultralytics YOLO framework. In order to provide a reproducible and consistent analysis across the different augmentation phases, these outputs were post-processed through a dedicated analysis pipeline that computes class-wise performance indicators and generates the statistical summaries presented in the experimental results. Let $K$ the number of object classes.

\begin{note}
	Although the experiments reported in this paper concern instance segmentation, most of the performance indicators described below are equally applicable to object detection models. Task-specific metrics are indicated when appropriate.
\end{note}

\paragraph{\textbf{Auxiliary indicators.}} Two auxiliary indicators govern the detection/segmentation algorithm of the YOLO family.

\begin{itemize}
	\item \textbf{Confidence Score}. For every predicted object, the model produces a confidence score $\texttt{conf}\in[0,1]$, which quantifies the model's confidence in the predicted detection. In the YOLO version used in this work (cf. \href{https://github.com/ultralytics/ultralytics/tree/v8.4.23}{Ultralytics-v8.4.23}), the confidence score is the highest sigmoid-transformed class score assigned to the predicted instance. More precisely, for each prediction candidate $j$, the classification head produces a logit $z_{j,c}$ for each object class $c\in\{1,\ldots,K\}$. These logits are transformed into class scores through the sigmoid function,

	$$\sigma(z_{j,c}) = \frac{1}{1+e^{-z_{j,c}}}.$$
	
	The predicted class and associated confidence score associated to the candidate $j$ are then given by
	
	\begin{equation}\label{eq_confidence_score}
		\hat{c}_j = \underset{c}{\operatorname{argmax}}\ \sigma(z_{j,c}), \qquad \texttt{conf}_j=\underset{c}{\max}\ \sigma(z_{j,c}).
	\end{equation}

	In other words, $\texttt{conf}_j = \sigma(z_{j,\hat{c}_j})$.\footnote{In particular, it is not obtained by multiplying a separate objectness probability by a class probability, as in earlier YOLO formulations (cf. \cite{YOLO_OriginalPaper}).}
	
	During inference, predictions can be filtered according to a prescribed confidence threshold, $\texttt{conf}_{\mathrm{thr}}$. Varying this threshold changes the set of retained predictions and therefore the resulting Precision--Recall trade-off.

	\begin{rmk}
		The confidence score therefore provides a ranking of the prediction candidates according to the model's classification score, but does not by itself determine whether a prediction is correct. Correctness is subsequently established by matching predictions to ground-truth instances according to the predicted class and the relevant box- or mask-$\mathrm{IoU}$ criterion.
	\end{rmk}
	
	\item \textbf{Intersection Over Union}. Given a predicted object region, $R_p$, and its corresponding ground-truth region, $R_g$, the Intersection-over-Union is defined as

	$$\mathrm{IoU}(R_p, R_g) := \frac{|R_p\cap R_g|}{|R_p\cup R_g|}.$$

	Depending on the task, $R_p$ and $R_g$ correspond either to bounding boxes (object detection) or segmentation masks (instance segmentation). The IoU quantifies the overlap between the predicted and ground-truth regions and takes values in the interval $[0,1]$, with larger values indicating more accurate predictions.
\end{itemize}

\paragraph{\textbf{Performance measures.}} For each object class, the following standard object detection and instance segmentation metrics are considered.

\begin{itemize}
	\item \textbf{Precision}. It measures the proportion of predicted instances that correspond to correct detections,
	
	$$P := \frac{TP}{TP+FP},$$

	where $TP$ and $FP$ denote the numbers of true positives and false positives, respectively.

	\item \textbf{Recall}. It measures the proportion of annotated objects that are successfully detected,

	$$R := \frac{TP}{TP+FN},$$

	where $FN$ denotes the number of false negatives.

	\item \textbf{F1-score}. The balance between both quantities is summarized by their harmonic mean

	$$F_1 := \frac{2PR}{P+R},$$

	which is known as the F1-score.
\end{itemize}

\begin{rmk}
	The matching between predicted and ground-truth instances is based on box/mask intersection-over-union at a specified $\mathrm{IoU}$ threshold. In other words, the quantities $TP$, $FP$ and $FN$ depend directly on the given value of $\mathrm{IoU}$.
\end{rmk}

In addition to the previous indicators, localization performance is evaluated through the Average Precision.

\begin{itemize}
	\item \textbf{AP}. For a fixed IoU threshold, $\mathrm{IoU}_{\mathrm{thr}}$, the Precision--Recall curve is obtained by varying the confidence threshold. The Average Precision (AP) corresponds to the area under this curve,

	$$\mathrm{AP}^{\mathrm{IoU}_{\mathrm{thr}}} := \int_0^1 P(R)\,dR,$$

	which is approximated numerically by the evaluation procedure implemented in Ultralytics.

    \item \textbf{$\mathbf{mAP}_{50}$}. It corresponds to the mean AP along the object classes computed using an IoU threshold of $\mathrm{IoU}_{\mathrm{thr}} = 0.50$:
	
	$$\mathrm{mAP}_{50} := \frac{1}{K} \overset{K}{\underset{i=1}{\sum}} \mathrm{AP}^{0.5}_i$$

	\item \textbf{$\mathbf{mAP}_{50-95}$}. It averages the AP over the IoU thresholds $Z:=\{0.50, 0.55, \ldots, 0.95\}$, thereby providing a more demanding evaluation of segmentation quality:
	
	$$\mathrm{mAP}_{50-95} := \frac{1}{|Z|K} \underset{z\in Z}{\sum}\ \overset{K}{\underset{i=1}{\sum}} \mathrm{AP}^{z}_i$$
\end{itemize}

\begin{rmk}\label[rmk]{rmk_mAP5095}
	Since $\mathrm{mAP}_{50-95}$ evaluates the model under progressively stricter IoU thresholds, it is more sensitive to localisation and mask-overlap accuracy than $\mathrm{mAP}_{50}$. The discrepancy between both metrics is therefore used as a complementary indicator of the sensitivity of the model to stricter overlap requirements, providing an indirect indication of the geometric quality of its predictions.
\end{rmk}

Finally, to relate the model performance to the composition of the dataset, an additional indicator called the \emph{instance ratio} is introduced. For each object class $i$, it is defined as

$$\mathrm{IR}_i := \frac{n_i}{\overset{K}{\underset{j=1}{\sum}}n_j},$$

where $n_i$ denotes the number of annotated instances of class $i$. This quantity represents the relative frequency of each class within the dataset and allows the relationship between class frequency and segmentation performance to be investigated..

\begin{rmk}\label[rmk]{rmk_GlobalSummUltralytics}
The Ultralytics validation procedure reports two complementary levels of performance metrics. During training, the evolution curves of Precision, Recall, $\mathrm{mAP}_{50}$ and $\mathrm{mAP}_{50-95}$ correspond to the global summary (\texttt{all}) reported by the Ultralytics validation procedure, which summarizes the performance across all object classes. These quantities provide an overall assessment of the optimization process as illustrated in \Cref{sec_TrainDynamics}. The global Precision and Recall reported by the framework are obtained by averaging the corresponding class-wise values,

$$P_{\mathrm{all}}=\frac{1}{K}\sum_{c=1}^{K}P_c, \qquad R_{\mathrm{all}}=\frac{1}{K}\sum_{c=1}^{K}R_c,$$

where each $P_c$ and $R_c$ are evaluated at the confidence threshold corresponding to the maximum mean F1-score (after smoothing the mean F1-confidence curve).

However, global averages can conceal substantial differences between individual object classes, especially in imbalanced datasets such as medieval manuscripts. For this reason, all quantitative analyses presented in \Cref{sec_ModelPerformance} are performed at the class level, where the same metrics are computed separately for each object class and subsequently related to the corresponding class frequencies.
\end{rmk}

\paragraph{\textbf{Statistical analysis protocol.}} The performance analysis follows the same procedure for every model evaluated throughout this work. Rather than relying exclusively on the default validation summaries produced by the YOLO framework, a complementary class-wise statistical analysis is performed in order to obtain a more detailed interpretation of the experimental results.

More precisely, the analysis consists of the following complementary steps:

\begin{enumerate}
    \item Monitor the evolution of the training and validation losses throughout the optimization process in order to assess convergence and identify possible overfitting phenomena.

    \item Compare the class-wise performance metrics (Precision, Recall, F1-score, $\mathrm{mAP}_{50}$ and $\mathrm{mAP}_{50-95}$) with the corresponding instance ratios, allowing the relationship between dataset composition and model performance to be evaluated.

    \item Analyse the evolution of Precision, Recall and F1-score as functions of the confidence threshold for representative object classes, thereby assessing the robustness of the detector with respect to confidence selection.

    \item Inspect the normalized confusion matrix in order to identify inter-class confusions and the distribution of unmatched predictions and ground-truth instances.
\end{enumerate}

Together, these complementary analyses provide a task-independent framework for assessing the performance of YOLO models while simultaneously identifying the strengths and weaknesses associated with individual object classes.

\newpage
\section{Additional Experimental Results}\label{appen_AdditionalExpResults}

\subsection{Representative Class-wise Analysis}\label{appen_ClassWiseAnalysis}

\begin{figure}[H]
    \centering
    \includegraphics[width=\textwidth]{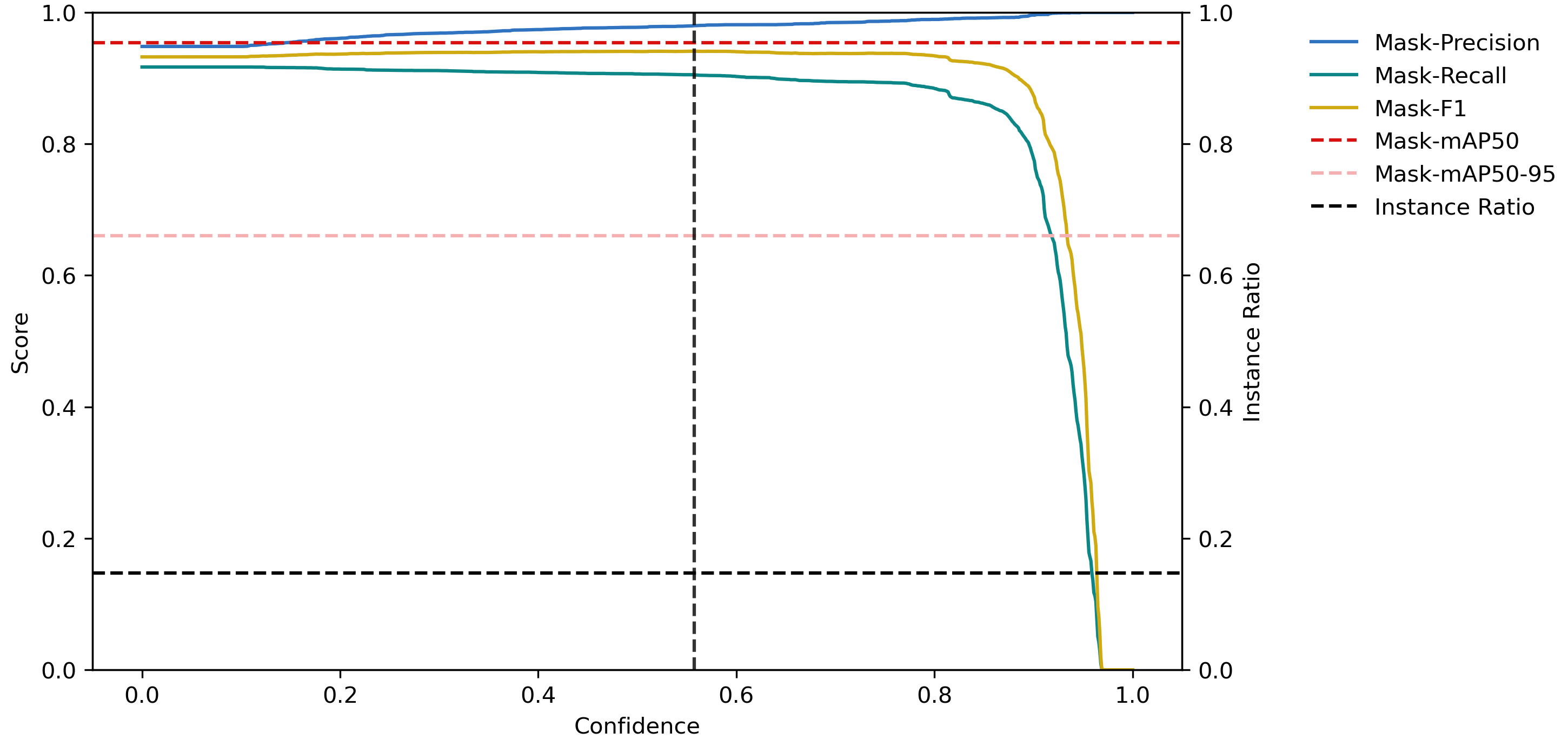}

    \caption{\small\textit{Mask precision, recall, and F1-score as a function of the confidence threshold for the class \texttt{marginal\_note}, evaluated on the validation set.}}\label{fig_SegMarginalNotePhase3}
\end{figure}

\begin{figure}[H]
    \centering
    \includegraphics[width=\textwidth]{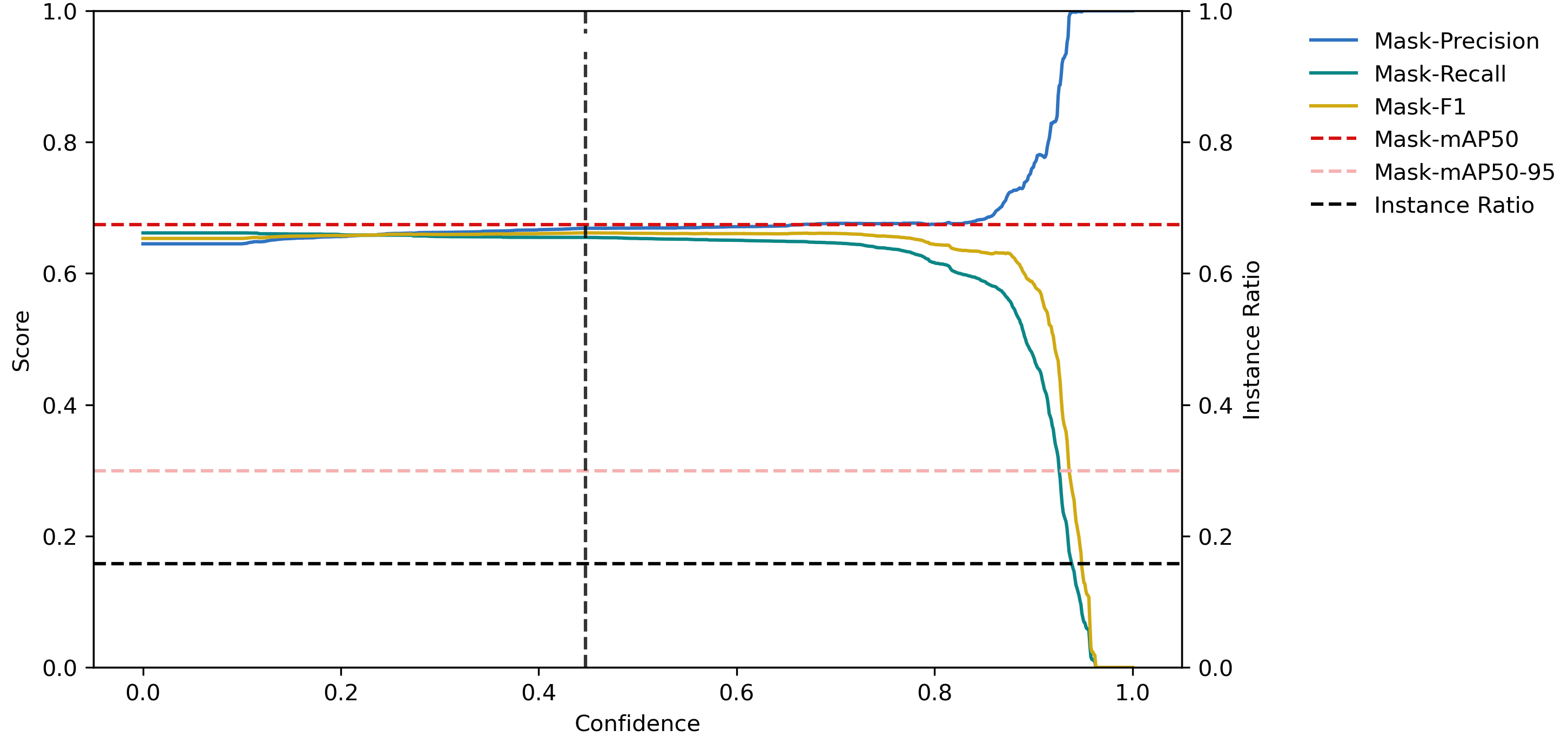}

    \caption{\small\textit{Mask precision, recall, and F1-score as a function of the confidence threshold for the class \texttt{pilcrow}, evaluated on the validation set.}}\label{fig_SegPilcrowPhase3}
\end{figure}

\begin{figure}[H]
    \centering
    \includegraphics[width=\textwidth]{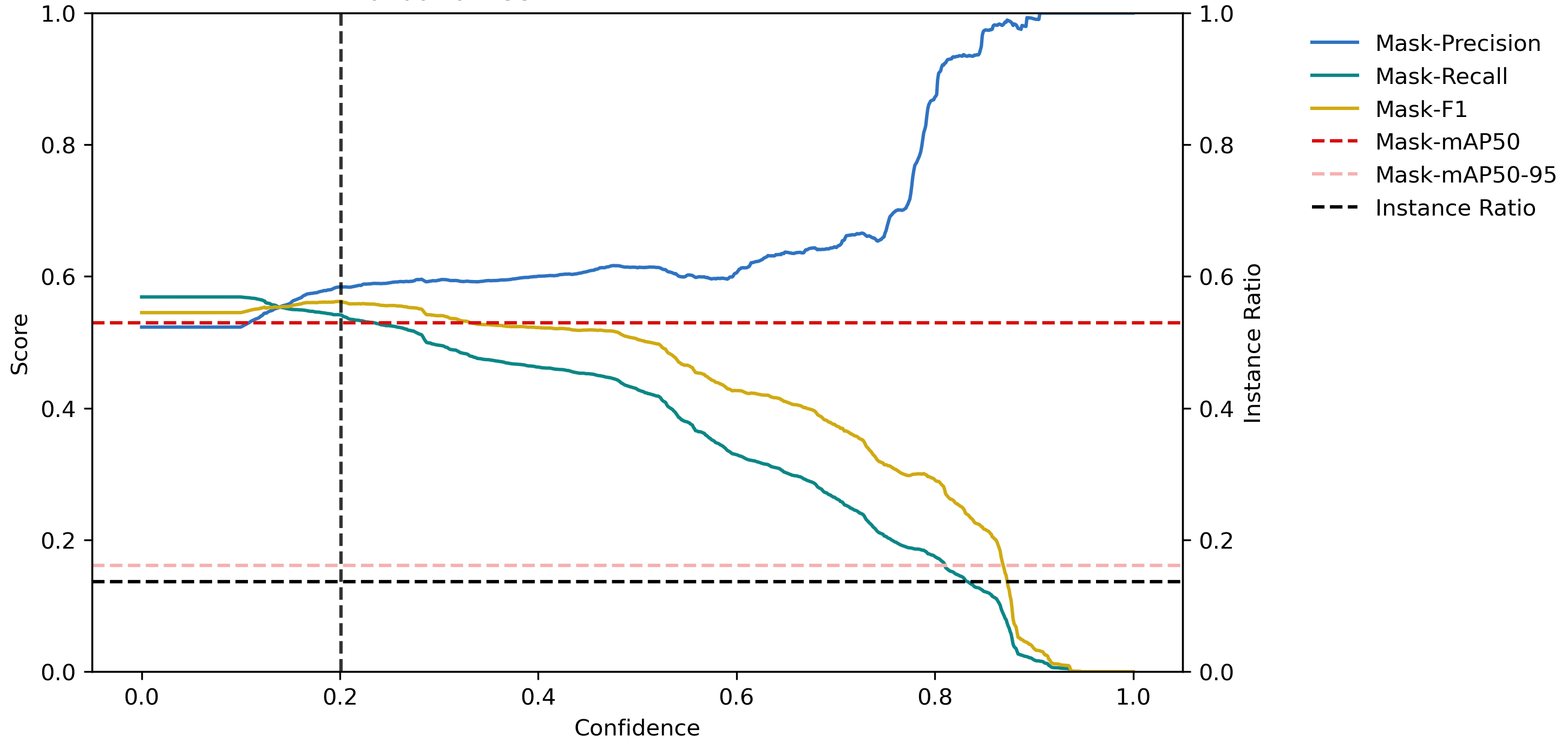}

    \caption{\small\textit{Mask precision, recall, and F1-score as a function of the confidence threshold for the class \texttt{ref\_mark}, evaluated on the validation set.}}\label{fig_SegRefMarkPhase3}
\end{figure}

While \Cref{sec_ModelPerformance} provides a global assessment of the proposed segmentation model, it does not fully illustrate the diversity of behaviours exhibited for individual object classes. 
\Cref{fig_SegMarginalNotePhase3}--\Cref{fig_SegRefMarkPhase3} present the evolution of Mask Precision, Mask Recall, and Mask F1-score as functions of the confidence threshold for three representative classes corresponding to different levels of segmentation difficulty: \texttt{marginal\_note}, \texttt{pilcrow}, and \texttt{ref\_mark}. These class-wise analyses highlight the variability in the Precision--Recall trade-offs across object categories, suggesting that selecting class-specific confidence thresholds may be more appropriate than relying on a single global threshold. Horizontal dashed lines indicate the corresponding Mask $\mathrm{mAP}_{50}$, Mask $\mathrm{mAP}_{50-95}$, and the relative frequency of each class in the dataset, while the vertical dashed line denotes the confidence threshold computed as the median of the widest stable plateau in the F1--confidence curve satisfying $F1(\texttt{conf}) \geq F1_{\max} - \varepsilon$, for some small $\varepsilon>0$.

\paragraph{The class \texttt{marginal\_note}.}

\Cref{fig_SegMarginalNotePhase3} illustrates the behaviour of a well-learned category. Precision, Recall, and F1-score remain close to one over a broad confidence interval, revealing a stable operating region in which the model produces both accurate and reliable predictions. This pattern---stable precision coupled with a recall that collapses beyond a certain threshold---is characteristic of well-learned classes, where false positives are scarce even at low confidence. The selected confidence threshold ($\approx0.58$) lies at the upper end of this plateau, providing an excellent compromise between Precision and Recall. This behaviour is consistent with the very high values obtained for both Mask $\mathrm{mAP}_{50}$ and Mask $\mathrm{mAP}_{50-95}$.

\paragraph{The class \texttt{pilcrow}.}

\Cref{fig_SegPilcrowPhase3} represents an intermediate level of difficulty. Precision gradually improves as the confidence threshold increases, whereas Recall worsens more progressively, resulting in a relatively broad F1 plateau. Although the overall detection quality remains satisfactory, the comparatively lower Mask $\mathrm{mAP}_{50}$ (and Mask $\mathrm{mAP}_{50-95}$) suggests that accurate mask delineation is more challenging for this class (probably due to its morphological variability across medieval manuscripts).

\paragraph{The class \texttt{ref\_mark}.}

\Cref{fig_SegRefMarkPhase3} represents the most challenging category. In contrast to the previous examples, no clear F1 plateau is observed. Precision and Recall exhibit a pronounced trade-off over the entire confidence range, leading to a considerably lower optimal threshold ($\approx0.20$). This pattern indicates that the model produces a non-negligible number of false positives even among its highest-confidence detections. The comparatively low values of Mask $\mathrm{mAP}_{50}$ (and Mask $\mathrm{mAP}_{50-95}$) further reflects the difficulty of accurately detecting and segmenting this class. This behaviour is consistent with the small size, heterogeneous appearance, and low visual contrast of reference marks in medieval manuscripts. 

\subsection{Evolution of Representative Classes Across Augmentation Phases}\label{appen_EvolutionRepresentativeClasses}

This section provides a class-wise analysis of the impact of the progressive augmentation strategy, which complements the one presented in \Cref{sec_ImpactAugStrategy}. It compares the evolution of the F1-confidence curves across the three training phases for three representative classes, illustrating how the benefits of successive augmentation stages may vary depending on the visual characteristics of each category.

The class-wise F1-confidence curves reveal that the effect of progressive augmentation is class-dependent. For \texttt{marginal\_note}, all three models achieve consistently high F1 scores over a broad confidence range, indicating that this class is already well captured after Phase I. In contrast, \texttt{pilcrow} shows little improvement and even a slight decrease in peak F1 for the later phases, illustrating that additional visual diversity does not uniformly benefit all classes. The most notable improvement is observed for the more challenging \texttt{ref\_mark} class, for which Phase III achieves a higher F1 score than Phase I across a substantial range of confidence thresholds.

\begin{figure}[H]
\centering
	
	\begin{subfigure}[t]{0.49\textwidth}
		\centering
		\textbf{\texttt{marginal\_note}}
		\includegraphics[width=\linewidth]{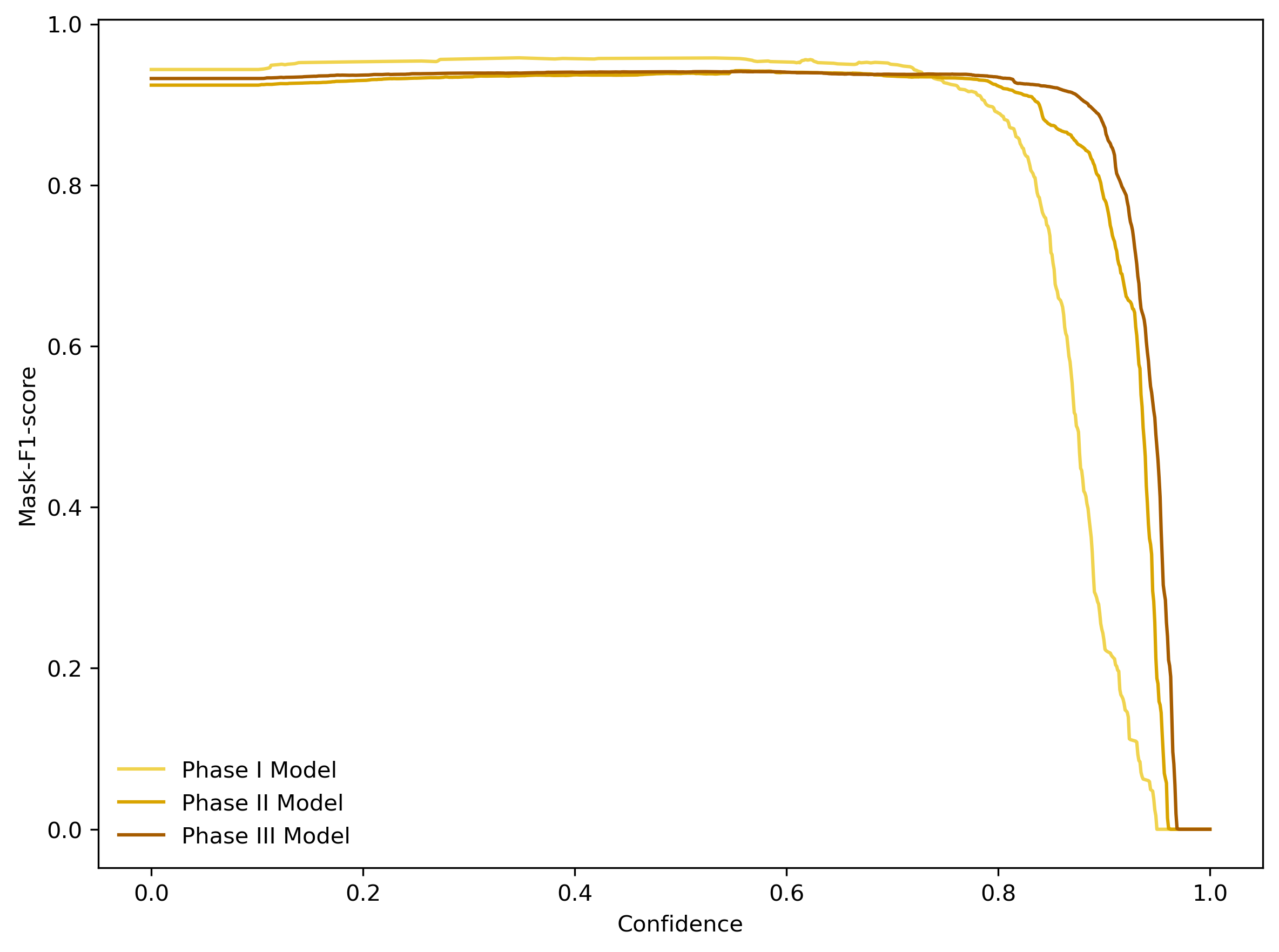}
	\end{subfigure}
	\hfill
	\begin{subfigure}[t]{0.49\textwidth}
		\centering
		\textbf{\texttt{pilcrow}}
		\includegraphics[width=\linewidth]{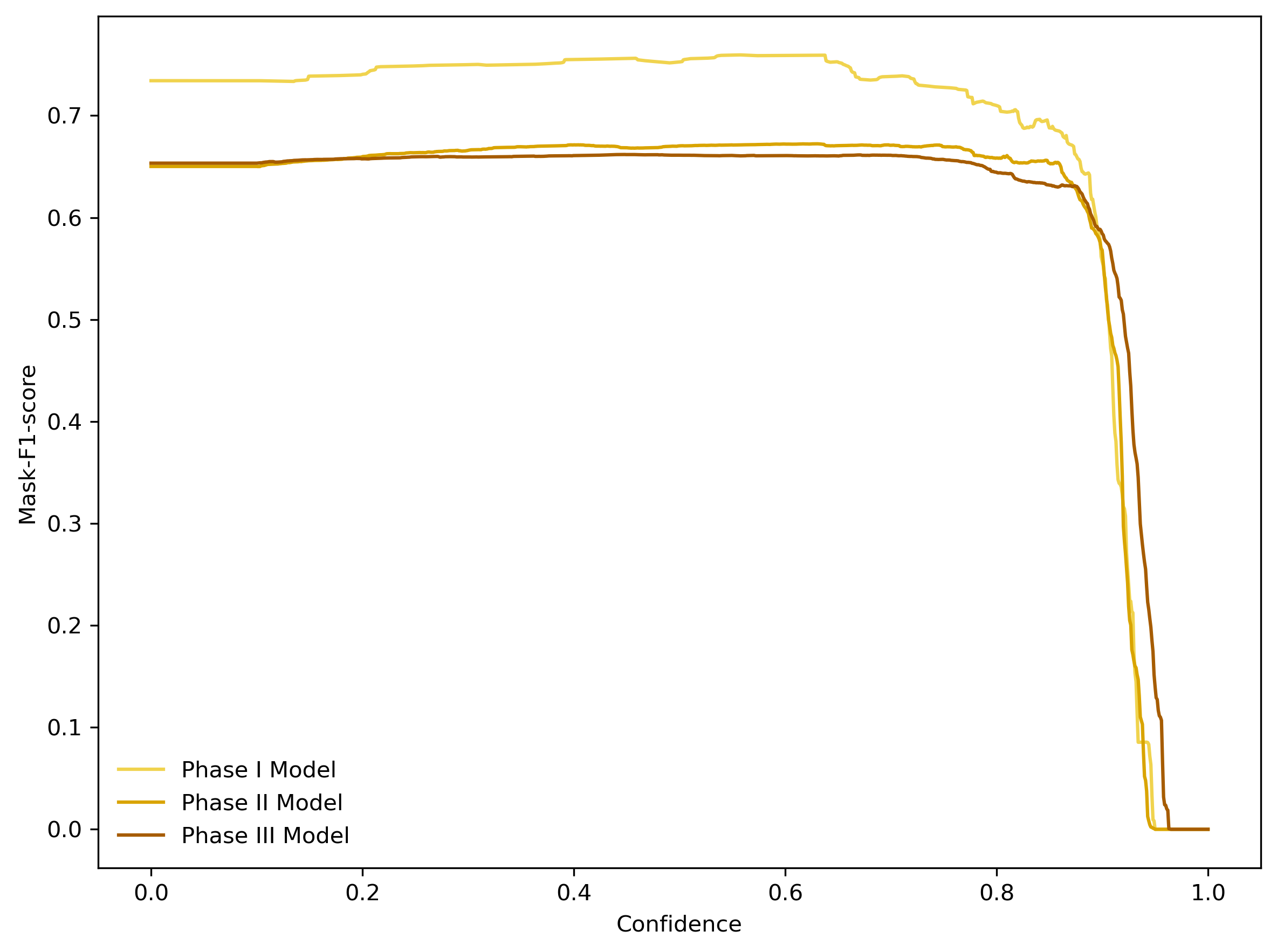}
	\end{subfigure}
	\vspace{0.5cm}
	
	\begin{subfigure}[t]{0.5\textwidth}
		\centering
		\textbf{\texttt{ref\_mark}}
		\includegraphics[width=\linewidth]{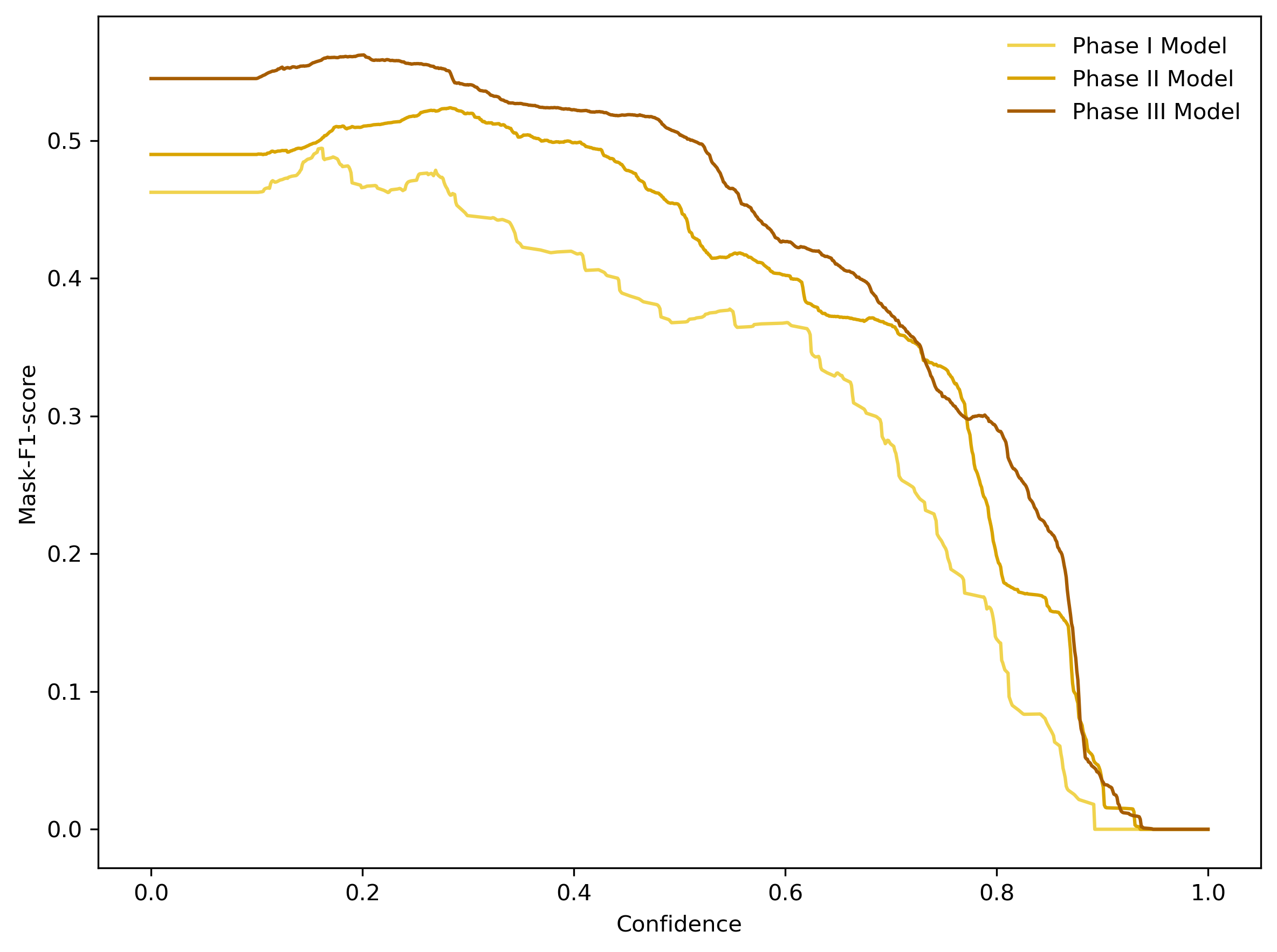}
	\end{subfigure}

\caption{\small\textit{Comparison of the segmentation F1-score (as a function of the confidence threshold) across the phases of the progressive augmentation strategy.}}
\end{figure}

\newpage
\label{mylastpage}
\cleardoublepage
\phantomsection
\pagestyle{empty}
 	\addcontentsline{toc}{section}{\textsc{Bibliography}}
 	\bibliographystyle{abbrvnat}
 	\bibliography{biblio}

@inproceedings{YOLO_OriginalPaper,
	author = {Joseph Redmon and Santosh Kumar Divvala and Ross B. Girshick and Ali Farhadi},
	booktitle = {2016 {IEEE} Conference on Computer Vision and Pattern Recognition (CVPR)},
	month = {June},
	pages = {779--788},
	publisher = {{IEEE} Computer Society},
	title = {{Y}ou {O}nly {L}ook {O}nce: Unified, Real-Time Object Detection},
	year = {2016}}

@article{marchal2026comparing,
  title={Comparing {Y}{O}{L}{O} and {U}-net deep learning algorithms in chronic wound image segmentation},
  author={Marchal, Indrani and Ali, Zhara and Ammi, Haroun and Smet, Steven and Van de Voorde, Lies and Varon, Carolina and Ngan Yamb, Michel-Antony and Yunda Sangoluisa, Jhonny Alexander and Quitin, Francois and Nonclercq, Antoine},
  journal={BMC medical imaging},
  volume={26},
  number={1},
  pages={217},
  year={2026},
  publisher={Springer}
}

@article{raza2026chronological,
  title={Chronological review and performance analysis of {Y}{O}{L}{O}-based deep learning frameworks in complex geospatial environments},
  author={Raza, Ali and Hanif, Fareeha},
  journal={Applied Artificial Intelligence},
  volume={40},
  number={1},
  pages={2626114},
  year={2026},
  publisher={Taylor \& Francis}
}

@inproceedings{al2024image,
  title={Image segmentation methods: Overview, challenges, and future directions},
  author={Al Garea, Salwa and Das, Saptarshi},
  booktitle={2024 Seventh International Women in Data Science Conference at Prince Sultan University (WiDS PSU)},
  pages={56--61},
  year={2024},
  organization={IEEE}
}

@book{lei2022image,
  title={Image segmentation: principles, techniques, and applications},
  author={Lei, Tao and Nandi, Asoke K},
  year={2022},
  publisher={John Wiley \& Sons}
}

@article{benchari2026u,
  title={The {U}-{N}et Architecture for {M}{R}{I} Brain Tumor Segmentation, Detection, and Classification: A Survey},
  author={Benchari, Mahshid and Totaro, Michael W and Bayoumi, Magdy and Mokhtari, Soraya},
  journal={Biomedical Materials \& Devices},
  pages={1--27},
  year={2026},
  publisher={Springer}
}

@book{maniaci2021trends,
  title={Trends in Statistical Codicology},
  author={Maniaci, Marilena},
  volume={19},
  year={2021},
  publisher={Walter de Gruyter GmbH \& Co KG}
}

@article{garrido2025handwritten,
  title={Handwritten text recognition: A survey},
  author={Garrido-Munoz, Carlos and Rios-Vila, Antonio and Calvo-Zaragoza, Jorge},
  journal={IEEE Transactions on Pattern Analysis and Machine Intelligence},
  year={2025},
  publisher={IEEE}
}

@article{zhang2025survey,
  title={A survey on self-supervised learning: Recent advances and open problems},
  author={Zhang, Jianping and Yang, Lei and Mohammadabadi, Seyed Mahmoud Sajjadi and Yan, Feng},
  journal={Neurocomputing},
  pages={131409},
  year={2025},
  publisher={Elsevier}
}

@article{hu2024comprehensive,
  title={A comprehensive survey on contrastive learning},
  author={Hu, Haigen and Wang, Xiaoyuan and Zhang, Yan and Chen, Qi and Guan, Qiu},
  journal={Neurocomputing},
  volume={610},
  pages={128645},
  year={2024},
  publisher={Elsevier}
}

@article{le2020contrastive,
  title={Contrastive representation learning: A framework and review},
  author={Le-Khac, Phuc H and Healy, Graham and Smeaton, Alan F},
  journal={Ieee Access},
  volume={8},
  pages={193907--193934},
  year={2020},
  publisher={IEEE}
}

@article{johnson2018training,
  title={Training deep models faster with robust, approximate importance sampling},
  author={Johnson, Tyler B and Guestrin, Carlos},
  journal={Advances in Neural Information Processing Systems},
  volume={31},
  year={2018}
}

@inproceedings{rongon2025iaug,
  title={iAug: Accelerating Augmentation with Importance Sampling in Deep Neural Network Training},
  author={Rongon, Rubayet Rahman and Zhang, Xuechen},
  booktitle={European Conference on Parallel Processing},
  pages={264--277},
  year={2025},
  organization={Springer}
}

@article{tsoumakas2007multi,
  title={Multi-label classification: An overview},
  author={Tsoumakas, Grigorios and Katakis, Ioannis},
  journal={International Journal of Data Warehousing and Mining (IJDWM)},
  volume={3},
  number={3},
  pages={1--13},
  year={2007},
  publisher={IGI Global Scientific Publishing}
}

@article{Lin1991,
  author  = {Lin, Jianhua},
  title   = {Divergence measures based on the {S}hannon entropy},
  journal = {IEEE Transactions on Information Theory},
  volume  = {37},
  number  = {1},
  pages   = {145--151},
  year    = {1991}
}

@inproceedings{Sechidis2011,
    author    = {Sechidis, Konstantinos and Tsoumakas, Grigorios and Vlahavas, Ioannis},
    title     = {On the Stratification of Multi-label Data},
    booktitle = {Machine Learning and Knowledge Discovery in Databases},
    year      = {2011},
    pages     = {145--158},
    publisher = {Springer}
}

@article{Liu2020ObjectDetectionSurvey,
    author  = {Liu, Li and Ouyang, Wanli and Wang, Xiaogang and
               Fieguth, Paul and Chen, Jie and Liu, Xinwang and
               Pietik{\"a}inen, Matti},
    title   = {Deep Learning for Generic Object Detection: A Survey},
    journal = {International Journal of Computer Vision},
    volume  = {128},
    number  = {2},
    pages   = {261--318},
    year    = {2020}
}

@inproceedings{OhnBar2014VisualSubcategories,
    author    = {Ohn-Bar, Eshed and Trivedi, Mohan M.},
    title     = {Fast and Robust Object Detection Using Visual Subcategories},
    booktitle = {Proceedings of the IEEE Conference on Computer Vision and Pattern Recognition Workshops},
    pages     = {179--184},
    year      = {2014},
}

@article{guavsneau2025representation,
  title={Representation learning with a transformer by contrastive learning for money laundering detection},
  author={Gu{\~A}{\v{S}}neau, Harold and Celisse, Alain and Delange, Pascal},
  journal={arXiv preprint arXiv:2507.08835},
  year={2025}
}

@article{omodaratan2026advances,
  title={Advances in {Y}ou {O}nly {L}ook {O}nce ({Y}{O}{L}{O}) algorithms for lane and object detection in autonomous vehicles},
  author={Omodaratan, Busuyi and Jamali, Ali and Wiley, Timothy and Al-Saadi, Ziad and Mallipeddi, Rammohan and Asadi, Ehsan and Asadi, Hoshyar and Sadeghian, Rasoul and Sareh, Sina and Khayyam, Hamid},
  journal={Engineering Applications of Artificial Intelligence},
  volume={168},
  pages={113893},
  year={2026},
  publisher={Elsevier}
}

@article{BrazilianNewspapers,
	author = {Santos J{\'u}nior, Eder Silva dos and Paix{\~a}o, Thuanne and Alvarez, Ana Beatriz},
	journal = {Applied Sciences},
	number = {6},
	title = {Comparative Performance of {Y}{O}{L}{O}v8, {Y}{O}{L}{O}v9, {Y}{O}{L}{O}v10, and {Y}{O}{L}{O}v11 for {L}ayout {A}nalysis of {H}istorical {D}ocuments {I}mages},
	volume = {15},
	year = {2025}}

@inproceedings{oliveiraseguinkaplan2018dhsegment,
	author = {Ares Oliveira, Sofia and Seguin, Benoit and Kaplan, Frederic},
	booktitle = {International Conference on Pattern Recognition Applications and Methods (ICPRAM)},
	organization = {IEEE},
	pages = {7--12},
	title = {dhSegment: A generic deep-learning approach for document segmentation},
	year = {2018}}

@inproceedings{ijcai2018p147,
	author = {Yue Xu and Fei Yin and Zhaoxiang Zhang and Cheng-Lin Liu},
	booktitle = {Proceedings of the Twenty-Seventh International Joint Conference on Artificial Intelligence, {IJCAI-18}},
	month = {7},
	pages = {1057--1063},
	publisher = {International Joint Conferences on Artificial Intelligence Organization},
	title = {Multi-task Layout Analysis for Historical Handwritten Documents Using Fully Convolutional Networks},
	year = {2018}}

@inproceedings{De_Nardin_2024_WACV,
	author = {De Nardin, Axel and Zottin, Silvia and Piciarelli, Claudio and Colombi, Emanuela and Foresti, Gian Luca},
	booktitle = {Proceedings of the IEEE/CVF Winter Conference on Applications of Computer Vision (WACV)},
	month = {January},
	pages = {8127-8136},
	title = {A One-Shot Learning Approach To Document Layout Segmentation of Ancient Arabic Manuscripts},
	year = {2024}}

\end{document}